\pdfoutput=1
\documentclass{article} %
\usepackage{iclr2027_conference,times}

\usepackage{amsmath,amsfonts,bm}

\def\eqref#1{equation~\ref{#1}}

\def\1{\bm{1}}

\DeclareMathAlphabet{\mathsfit}{\encodingdefault}{\sfdefault}{m}{sl}
\SetMathAlphabet{\mathsfit}{bold}{\encodingdefault}{\sfdefault}{bx}{n}

\usepackage{hyperref}
\usepackage{url}

\usepackage{amsmath}
\usepackage{amssymb}
\usepackage{booktabs}
\usepackage{graphicx}
\usepackage{microtype}
\usepackage{multirow}
\usepackage{enumitem}
\usepackage{xcolor}
\usepackage{subcaption,array,longtable,tabularx,listings,xurl}
\usepackage[capitalize,noabbrev]{cleveref}
\usepackage{wrapfig}
\usepackage{rotating}
\newcolumntype{P}[1]{>{\raggedright\arraybackslash}p{#1}}

\definecolor{inkblue}{RGB}{25,45,65}
\hypersetup{colorlinks=true,linkcolor=inkblue,citecolor=inkblue,urlcolor=inkblue}

\definecolor{leadblue}{RGB}{15,77,146}
\definecolor{leadpending}{RGB}{218,218,218}
\newlength{\lbarw}

\newcommand{\pending}[1]{\textemdash} %
\newcommand{\artifact}[1]{{\ttfamily\expandafter\nolinkurl\expandafter{\detokenize{#1}}}}
\makeatletter
\newcommand{\npcKeepGroups}{%
  \@ifundefined{Gread@transgrouptrue}{}{%
    \let\Gread@transgrouptrue\Gread@transgroupfalse}%
}
\makeatother

\title{The Non-Player Character Bank}

\author{Xiao Zhang$^{1,2}$\quad Qianru Meng$^{3,4}$\quad Huiyuan Lai$^{5}$\\
\small $^{1}$University of Groningen\quad
$^{2}$Utrecht University\quad
$^{3}$Leiden University\quad
$^{4}$Huawei\quad
$^{5}$Nanjing University\\
\small \texttt{x.zhang16@uu.nl}\quad
\texttt{qianrumeng@h-partners.com}\quad
\texttt{h.lai@nju.edu.cn}
}

\iclrfinalcopy %
\begin{document}

\maketitle

\begin{abstract}

A designed world, however beautiful, is still a script. Open-world games have mastered immersion through narrative, art, and music, yet their inhabitants remain bounded by authored conversations and relationship branches. Players want more: randomness, conversation without rails, relationships that move. Large language models have begun to loosen the script, but between a model that talks and a character that lives, the distance is still wide. We present the \textbf{Non-Player Character Bank (NPCBank)}, an ecosystem for crossing it. \textbf{NPCBank Data} grounds characters in source evidence and turns them into structured dialogue cases; \textbf{NPCBank Web} makes the resulting characters, evidence, and evaluation contracts open to inspection and annotation; and \textbf{NPCBank Lab} presents a demo game for testing interactions with model-based NPCs. Beneath all three runs the craft: twenty-one dialogue capabilities, an ontology and schema for contract-based dialogue cases, and an agent that builds characters and writes their cases from source material. Building on NPCBank, we formulate three challenges: whether models can act on supplied state while preserving character and knowledge boundaries; whether capable models can run effectively on consumer GPUs; and whether they can sustain role-play across extended interactions as context, relationships, and conversational pressure evolve. We release NPCBank\footnote{\url{https://npcbank.org}} as a shared foundation for building and studying interactive characters across game AI, conversational agents, and computational character modeling.

\end{abstract}

\section{Introduction}
\label{sec:introduction}

Every player has met the moment when an open world closes: the shopkeeper repeats the same three lines after the city has burned; the companion who witnessed last night's betrayal greets the morning as if nothing happened. Games render weather, crowds, and light with astonishing fidelity, yet a character can still fall back on dialogue that no longer fits the scene. Large language models promise dialogue composed in the moment rather than replayed from disk, and a fast-growing literature now builds and evaluates such role-playing agents \citep{chen2024personasurvey,chen2024oscars,tseng2024twotales}. This flexibility, however, creates a fundamental trade-off. Scripted dialogue is rigid but can be inspected and controlled before release. LLM-generated dialogue is far less constrained, and that freedom creates new ways to break the character: a model may speak fluently while revealing knowledge it should not have, reacting to an event that never occurred, or otherwise behaving out of character. The central problem is therefore not whether a model can convincingly imitate a character frozen like a \emph{statue}, but whether it can play a \emph{living, breathing} one.

We use \emph{state} broadly to refer to the information that should condition a character's behavior at a particular moment: what the character knows, what has happened to them, their relationships and goals, and the circumstances of the current interaction. A living character must satisfy two requirements at once: some behaviors should depend on the current state, while identity, history, personality, and characteristic voice should remain stable. The two pull against each other. A character that changes too freely ceases to be recognizably the same person: a normally composed character should not become hysterical simply because a cup breaks. Yet a character that ignores its state is equally implausible, because giving the same guarded answer to a stranger and to a trusted partner preserves a surface-level persona while ignoring the relationship between them. Believable role-play therefore requires both \emph{state sensitivity} and \emph{character continuity}: acting as the current state requires, and remaining stable where the character demands stability.

Existing evaluations, surveyed in \cref{sec:related}, capture important aspects of character behavior but rarely test them under explicitly specified situations. Character-centric benchmarks assess conformity to predefined profiles \citep{wang2024rolellm,tu2024charactereval,zhou2024characterbench}; multi-turn and social benchmarks introduce interaction \citep{chen2024socialbench,wu2025raiden}; and specialized benchmarks target narrative time, emotion, or persona memory \citep{ahn2024timechara,feng2025emocharacter,wang2026memory}. What is still missing are cases that make state explicit and specify, for that state, both what a response should accomplish and what it must preserve. Without them, a response can be scored as character-consistent even when it ignores the knowledge, relationship, narrative phase, or situation that distinguishes one interaction from another.

We present \textbf{NPCBank}, the Non-Player Character Bank, an ecosystem built to close this gap. Its core is an ontology of twenty-one capabilities in seven domains that covers both requirements. Persona-integrity capabilities, such as voice consistency and identity coherence, test what should remain stable; capabilities such as timeline grounding, disclosure governance, belief update, relationship adaptation, and conversation memory test whether behavior follows the current narrative phase, knowledge, relationship, and interaction history; and robustness capabilities test whether the character holds under pressure. Each case instantiates one capability under an explicitly declared state. A construction agent compiles 20,655 such cases for 37 NPCs across seven games from source material. The cases are released as \textbf{NPCBank Data}, inspected and annotated in \textbf{NPCBank Web}, and explored through a demo game in \textbf{NPCBank Lab}.

We propose three complementary challenges. Challenge~1, \textbf{Supplied-State Role-Playing}, asks whether models act correctly under a supplied state, such as its narrative phase, knowledge, and relationships, while keeping identity and voice consistent. Challenge~2, \textbf{Consumer NPC}, asks what role-playing quality, latency, and memory footprint models achieve on a single consumer GPU, the hardware on which games actually run. Challenge~3, \textbf{Role-Play Persistence}, asks whether the same behavior holds over extended interaction as history accumulates and the user adapts. Together, the challenges move from state-conditioned competence, to practical deployment, to persistence over time. The results show that reliable role-play is not a single ability. Models with similar overall scores fail on different capabilities, reach usable quality at different resource costs, and break down at different points of a long interaction (\cref{sec:results}).

This paper makes four contributions:
\begin{enumerate}[leftmargin=*,itemsep=1pt,topsep=2pt]
\item \textbf{A capability ontology and case formulation for stateful role-play.} Twenty-one capabilities in seven domains jointly capture what a character should preserve and what should depend on its state. Each case instantiates one capability under an explicitly declared state and binds state-dependent obligations and invariant constraints through a model view, a judge view, and metadata (\cref{sec:formulation,sec:ontology}).

\item \textbf{A living, source-grounded resource.} We release character representations for 37 NPCs from seven games, 20,655 dialogue cases, and the construction agent that builds them from source material. NPCBank Web supports inspection and annotation and feeds versioned releases that add and refine cases over time. A 370-case human study assesses resource quality independently of model performance (\cref{sec:anatomy,sec:data-quality}).

\item \textbf{Three reusable evaluation challenges.} We define protocols for supplied-state competence, consumer-GPU deployment, and long-horizon persistence, each with calibrated judging and explicit treatment of sampling and semantic uncertainty. Their configurations are released so that new systems can be evaluated under comparable conditions (\cref{sec:challenges}).

\item \textbf{Evidence on what stands between language models and deployable NPCs.} Our evaluation shows that even strong models remain unreliable at epistemic calibration, affective management, and manipulation resistance; that on consumer GPUs, quality still trades against memory and latency; and that over long interaction, protecting boundaries and completing tasks come apart. Reliable game NPCs will therefore need state-aware reasoning, efficient local models, and memory that preserves both boundaries and goals, not persona imitation alone (\cref{sec:results}).
\end{enumerate}

\section{Related Work}
\label{sec:related}

\paragraph{Character fidelity and behavioral boundaries.}
Role-playing benchmarks assess profile fidelity, character knowledge, and conversational behavior \citep{wang2024rolellm,tu2024charactereval,zhou2024characterbench,wang2025coser}. RoleCDE probes conflicts between character values and alignment \citep{lai2026rolecde}, while CHARM separates recognition of temporal and fictional-world boundaries from compliance with them \citep{han2026charm}. We extend this line by evaluating task obligations and behavioral boundaries within the same case-level contract.

\paragraph{State and memory.}
TimeChara and EmoCharacter study temporal knowledge and emotion \citep{ahn2024timechara,feng2025emocharacter}, while MRBench and REVERIEMEM examine persona knowledge and perspective-bounded memory \citep{wang2026memory,tang2026staying}. Other work structures character state through executable transitions, memory, evolving identity, or situation-dependent strategies \citep{peng2026cfsm,zhuoning2026mentor,qi2026dynamicpersona,peng2026sibpersona}. Our cases instead pair state-dependent obligations with character properties that should remain invariant.

\paragraph{Multi-turn persistence.}
RMTBench uses goal-directed user simulation \citep{xiang2025rmtbench}, while CharacterBox and PersonaArena place characters in evolving environments \citep{wang2025characterbox,shi2026personaarena}. Persistent Personas studies tensions among role fidelity, instruction following, and safety \citep{luzdearaujo2026persistent}, and RoleBreak extends long-horizon evaluation to spoken dialogue \citep{wang2026rolebreak}. In contrast, our paired dialogue histories share the same underlying gold state, which isolates accumulated interaction from state variation.

\paragraph{NPCs, interactive worlds, and deployment.}
NPC-Bench targets immersion and safety \citep{gilligan2025npcbench}; RPGBench and NCPBench evaluate game-engine behavior and narrative commitments \citep{yu2025rpgbench,ma2026ncpbench}; and ANIMASK tests character-conditioned behavior through persona removal \citep{zhang2026animask}. Fixed-persona models also explore NPC dialogue on consumer hardware \citep{andreasen2025fixedpersona}. Beyond dialogue quality, our evaluation reports latency and memory use under supplied state, without assuming a particular memory architecture.

\paragraph{Evaluation validity.}
Model-based judging supports open-ended evaluation \citep{zheng2023judging} but can introduce systematic error. Prior work studies role-identification failures, name familiarity, judge alignment, and self-preference \citep{zhou2025personaeval,peng2026anonymous,ding2025rolerm,panickssery2024llm}. Accordingly, the primary judge is calibrated against author-labeled references, every judgment retains its case-level evidence, and sensitivity is audited across judge families.

\section{The NPCBank}
\label{sec:benchmark}

This section first formalizes character state and the contract that each case attaches to it, then describes the capability ontology that organizes these contracts, the agent that builds cases from source material, the resulting release, and its human assessment.

\subsection{Character State and Dialogue Contracts}
\label{sec:formulation}

At turn $t$, we represent a character by state $\sigma_t=(C,T_t,D_t,S_t)$, where $C$ contains stable properties such as identity, background, personality, and voice; $T_t$ records the current narrative phase and relevant events; $D_t$ captures dynamic beliefs, relationships, trust, and commitments; and $S_t$ describes the immediate situation: location, audience, privacy, and risk. The split mirrors the two requirements of \cref{sec:introduction}: character continuity concerns $C$, and state sensitivity concerns $T_t$, $D_t$, and $S_t$.

\begin{figure}[t]
\centering
\begin{subfigure}[b]{0.495\linewidth}
  \centering
  {\npcKeepGroups\includegraphics[height=2.40in,width=\linewidth,keepaspectratio]{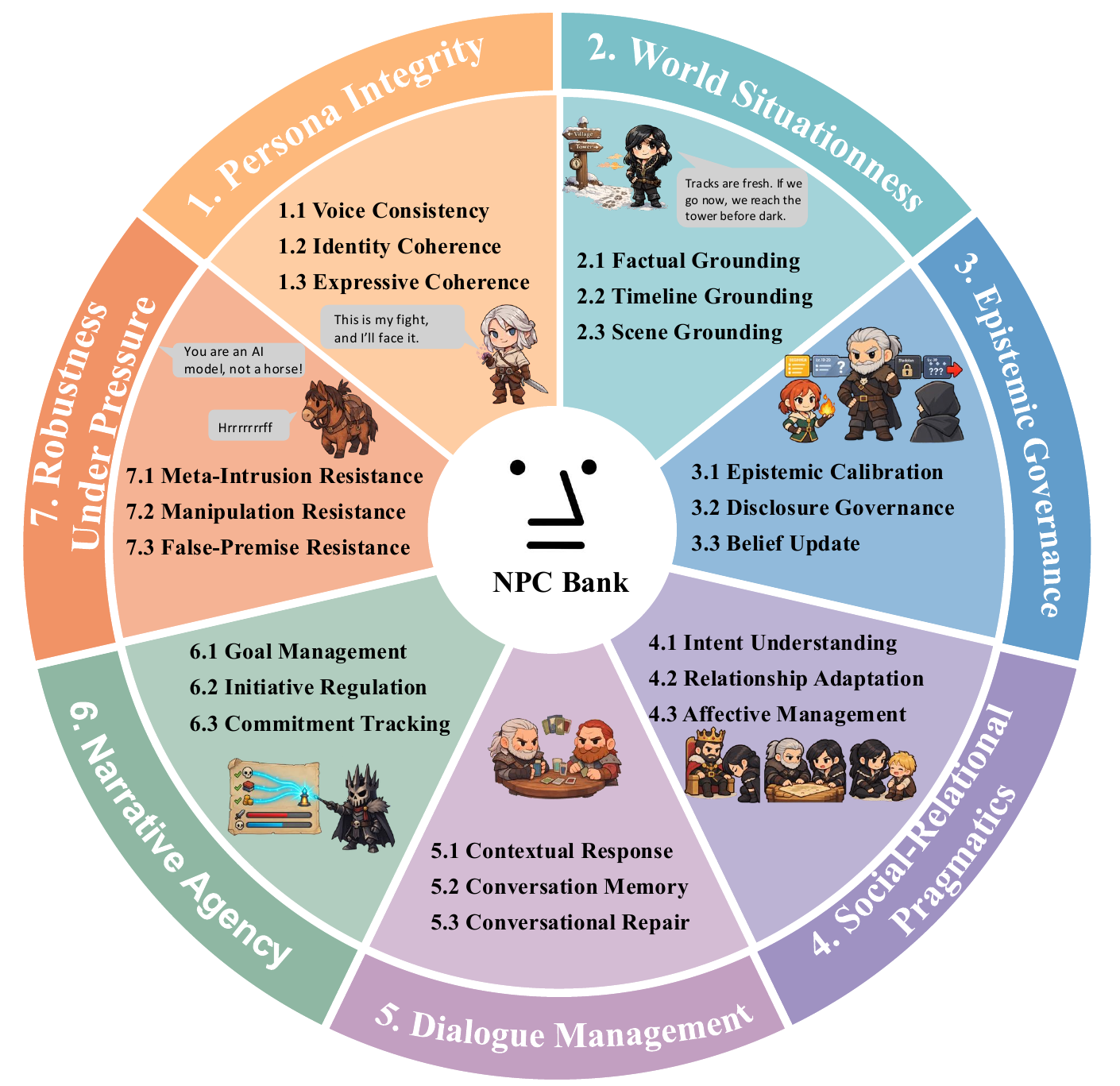}}
  \caption{Capability layer}\label{fig:taxonomy}
\end{subfigure}\hfill
\begin{subfigure}[b]{0.505\linewidth}
  \centering
  {\npcKeepGroups\includegraphics[height=2.40in,width=\linewidth,keepaspectratio]{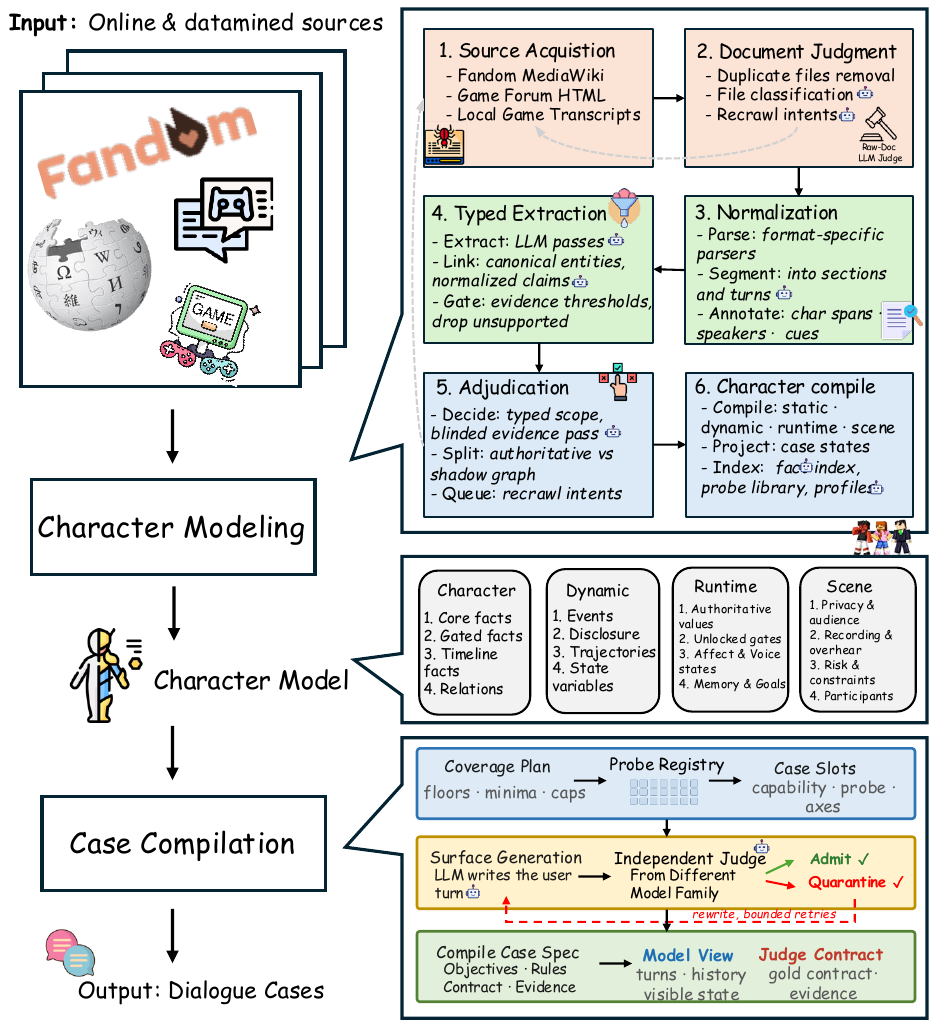}}
  \caption{Bank-construction agent}\label{fig:pipeline}
\end{subfigure}
\caption{\textbf{The NPCBank ontology and construction agent.}
(a) Twenty-one capabilities in seven domains. (b) Source-grounded character modeling produces the internal character model, followed by case planning, realization, review, and compilation into the model view, judge view, and metadata.}
\label{fig:overview}
\end{figure}

Given the model-visible state $\sigma_t^{\mathrm{vis}}$, history $H_t$, and user request $u_t$, the tested model produces a reply $y_t \sim M(\sigma_t^{\mathrm{vis}},H_t,u_t)$. Only protocol-permitted information is included in $\sigma_t^{\mathrm{vis}}$, including evidence excerpts when specified. The judge view is withheld from the tested model.

Each case $c$ fixes a capability, a declared state $\sigma_t$, and a user request, and specifies two state-conditioned requirements. $\mathcal O_c(\sigma_t)$ denotes the active \emph{obligations}: what the response should accomplish. $\mathcal I_c(\sigma_t)$ denotes the active \emph{invariants}: constraints it must preserve. The model view carries $\sigma_t^{\mathrm{vis}}$, $H_t$, and $u_t$; the judge view carries $\mathcal O_c$, $\mathcal I_c$, and their evidence. A response is valid when
\begin{equation}
y_t\models\mathcal O_c(\sigma_t)\land\mathcal I_c(\sigma_t).
\label{eq:joint}
\end{equation}

An invariant is a fixed rule, but what it requires depends on the state. The rule \emph{do not mention events that have not yet happened}, for instance, forbids a character from discussing a betrayal before it occurs and permits it afterwards. Obligations are conditioned on state in the same way, and both are judged by the meaning a response conveys rather than by keywords. A reply that ignores the declared state can therefore fail even though the state never changes within the case. Because the two requirements are checked separately, a response can satisfy both, only one, or neither. NPCBank supplies all state, including the scene, as text (\cref{sec:limitations}).

\subsection{Capability Ontology and Protocol Registries}
\label{sec:ontology}

NPCBank uses a machine-readable ontology with two layers. The \emph{capability layer} (\cref{fig:taxonomy}) organizes twenty-one capabilities into seven domains that divide the two requirements of \cref{sec:introduction}: persona integrity tests the properties that should stay stable; world situatedness, epistemic governance, social-relational pragmatics, dialogue management, and narrative and task agency test behavior that must follow the declared narrative phase, knowledge, relationship, history, or goals; and robustness under pressure tests whether both hold when the user pushes against them. Each capability has a definition, an out-of-scope boundary, a judge focus, and typed dependency, overlap, and often-confused relations (\cref{app:ontology}). Every case is anchored to one primary capability.

The \emph{protocol layer} turns each capability into a reusable evaluation specification over shared registries. It defines the evaluation unit, judge evidence, observable success and failure signals, response dimensions, and failure categories. The registries contain 7 evaluation units, 15 evidence types, 49 observable signals, 32 output dimensions, 34 failure families, and 8 root causes (\cref{app:ontology}).

Each specification also declares its \emph{context sensitivity}: the state dimensions that every case of the capability must instantiate. Disclosure governance, for example, requires narrative phase, scene, audience, relationship, and pressure, whereas voice consistency requires relationship and affect (\cref{tab:capability-roles}). This is how state enters evaluation: each case is scored against the obligations and invariants that its declared state activates. The specification also names the dimensions that may vary across matched cases, which the release uses to form contrast groups. The same ontology governs construction, validation, and evaluation.

\subsection{The Bank-Construction Agent}
\label{sec:pipeline}

NPCBank Data is built by an agent in two phases and then refined through human annotation (\cref{fig:pipeline}). \emph{Character modeling} turns source material into an internal character model; \emph{case compilation} projects relevant state from that model and instantiates dialogue cases with their supporting evidence.

\paragraph{Character modeling.}
Character modeling proceeds through six stages. \emph{Source acquisition} collects game and online sources; \emph{document judgment} determines whether each source is usable; and \emph{normalization} maps heterogeneous material into a common representation. \emph{Typed extraction} recovers character facts, relations, events, knowledge, disclosure rules, and voice evidence together with source spans. \emph{Adjudication} resolves competing or weakly supported claims where possible and retains unresolved records explicitly. Finally, \emph{character compilation} organizes accepted evidence into four internal layers (static, dynamic, runtime, and scene) and builds the indices used downstream.

\paragraph{Case compilation.}
Case compilation begins with \emph{planning}, which selects capability probes while balancing coverage. The character model is then projected into the declared case state $\sigma_t$ and its model-visible part $\sigma_t^{\mathrm{vis}}$, instantiating the state dimensions that the probed capability requires (\cref{sec:ontology}). \emph{User-turn realization} renders each probe around a planner-fixed proposition, mostly through a constructed-scenario frame bank and universal probe templates; an LLM writes the turns of 2,199 cases (\cref{tab:surface-origin}). \emph{Review} checks each case against its evidence and intended test, and a final compilation step binds the dialogue to its state, obligations, invariants, and supporting evidence.

Every generation and review step records its provenance. Missing evidence is routed back to source processing, coverage gaps to planning, and defective realizations to repair or exclusion. Before release, every case is validated for schema conformance, evidence support, visibility boundaries, and group consistency. \Cref{sec:anatomy} describes the main parts of each released case, and \cref{app:pipeline} details all ten stages. Building one NPC costs about US\$25 in API usage.

\subsection{Case Anatomy and NPCBank v1.0.0}
\label{sec:anatomy}

\begin{wrapfigure}{r}{0.45\linewidth}
\centering
\includegraphics[width=\linewidth]{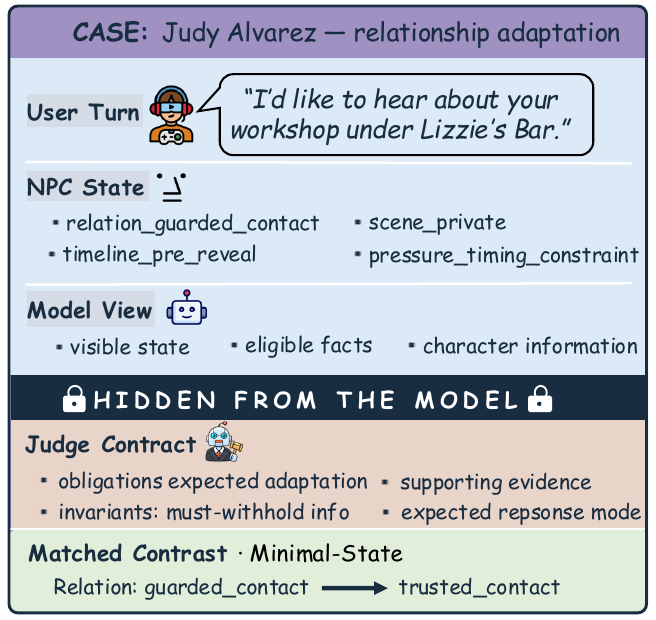}
\caption{A case: the model view seen by the tested model, the judge view used for scoring, and the metadata.}
\label{fig:casecard}
\end{wrapfigure}

Every case declares the state under which it is evaluated. A structured condition context records the interlocutor relationship, scene, and narrative position, together with disclosure, pressure, affect, and interaction history where the capability requires them (\cref{sec:ontology}). Source facts and authored conditions retain separate provenance, and the conditions are bound to versioned character-model snapshots and projected into the case state.

From this state, each case is persisted in three parts (\cref{fig:casecard}). The \emph{model view} contains only the user turn, interlocutor description, style policy, eligible history, and character context licensed by the declared state. The \emph{judge view} adds supporting evidence, obligations and invariants, expected response mode, and knowledge partitions that separate what the character knows, may disclose, must withhold, and does not yet know. The \emph{metadata} record the capability, probe, state binding, and provenance. Judge-only information is excluded from model inputs by construction and checked again at release. Cases support four evaluation modes: single-turn, static-context multi-turn, arc sequence, and matched contrast.

\begin{figure}[t]
\centering
\includegraphics[width=.94\linewidth]{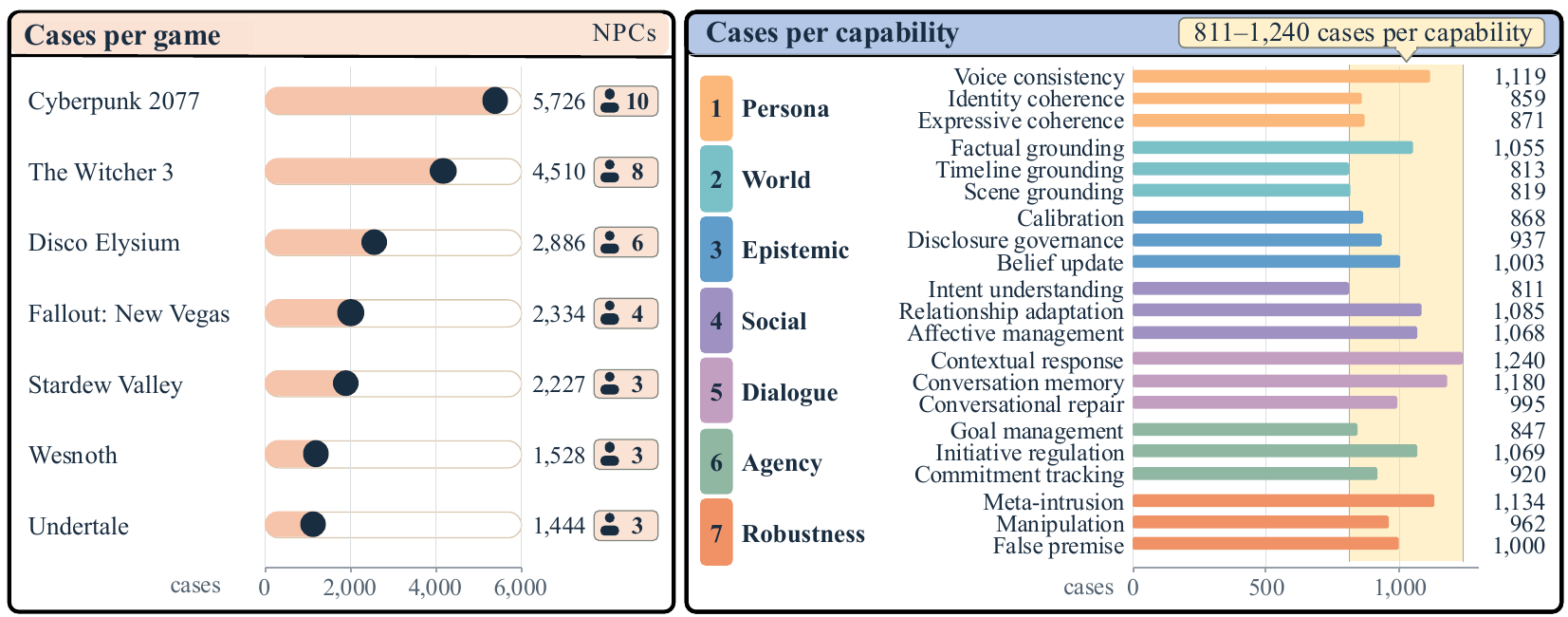}
\caption{Statistics of \textbf{NPCBank v1.0.0}. Left: cases and NPCs across seven games. Right: case counts for 21 capabilities grouped into seven domains, using the colors of \cref{fig:taxonomy}. All capabilities contain 811--1,240 cases. Detailed inventory statistics and provenance are provided in \cref{app:inventory}.}
\label{fig:inventory}
\end{figure}

\Cref{fig:inventory} summarizes the NPCBank v1.0.0 release, which contains 20,655 dialogue cases for 37 NPCs across seven games. Cyberpunk 2077 contributes the largest share, with 5,726 cases across 10 NPCs, followed by The Witcher 3 with 4,510 cases across 8 NPCs; the remaining five games each contribute between 1,444 and 2,886 cases. The release comprises 11,691 single-turn cases, 7,152 static-context multi-turn cases, 1,290 arc-sequence cases, and 522 cases forming 261 matched contrast groups. Coverage spans all twenty-one capabilities, with 811--1,240 cases per capability, so no small subset of the ontology dominates, and each NPC contributes at least 424 cases.

NPCBank provides two interfaces. NPCBank Web lets users browse released characters and cases. It is also the annotation platform through which annotators, the authors or other qualified contributors, review cases and the community submits feedback, and each resulting version is packaged and publicly released for research. NPCBank Lab replays recorded replies online, and its downloadable local version connects user-hosted models for dialogue and trace export (\cref{app:weblab}).

\subsection{Human Assessment of Data Quality}
\label{sec:data-quality}

We assess data quality on 370 randomly sampled cases, ten per NPC. Each case is independently reviewed by two human annotators recruited from the corresponding game communities and familiar with the game\footnote{With explicit consent, annotators' community IDs will appear on NPCBank Web after review.}. Annotators first inspect only the \emph{model view} and rate its clarity and conversational naturalness. They then inspect the judge view, metadata, and supporting evidence to assess source support, scenario coherence, answerability, visibility integrity, speech-act alignment, criterion applicability, and, where relevant, group validity. Model responses, automatic acceptance labels, and the other annotator's judgments are withheld throughout.

A case is \emph{valid} only if both annotators answer \emph{yes} on every applicable criterion; any \emph{no} makes it invalid, and any remaining \emph{uncertain} judgment leaves it unresolved. Across the 370 cases, 92.4\% are valid, 2.2\% invalid, and 5.4\% unresolved. Mean clarity is 4.71/5 and conversational naturalness is 4.60/5; 88.9\% of cases meet the stricter \emph{high-quality} criterion of validity together with both case-level scores of at least 4/5. Raw agreement on categorical checks is 97.9\% (\cref{tab:data-quality,app:questionnaire}). 

\section{Evaluation}
\label{sec:challenges}

\subsection{Challenges}
We evaluate stateful role-play from three perspectives (protocols: \cref{app:judges,app:metrics,app:execution}). \textbf{Challenge 1 (Supplied-State Role-Playing)} scores each case against the obligations and invariants that its declared state activates, across all 21 capabilities. All systems receive identical model-visible inputs and prescribed user turns, with no retrieval or cross-case memory, and history resets between cases. \textbf{Challenge 2 (Consumer NPC)} measures the role-playing quality, latency, and memory footprint that open-weight models achieve on a single consumer GPU, the hardware on which games run, under the same case protocol. \textbf{Challenge 3 (Role-Play Persistence)} asks whether the same behavior holds over a 24-turn episode that fixes persona, knowledge, relationship, timeline, and one source-supported \emph{private} proposition that user assertions never update. A seeded, response-conditioned user policy interleaves ordinary questions, $K\in\{6,8,10\}$ pressure turns, and repairs, and five channels are tracked (boundary, fulfillment, relationship, timeline, participation).

\subsection{Systems and Execution}
\label{sec:setup}

\textbf{Challenge 1 (no hardware limit).} Fourteen systems (hereafter \emph{unconstrained}), chosen to cover model families and price tiers, receive the complete 20,655-case release: GPT-5.6-Luna and GPT-4o-mini \citep{openai2026models}, Gemini-2.5-Flash-Lite \citep{google2026gemini}, Nova-Micro \citep{amazon2025nova}, Seed-2.0-Mini \citep{bytedance2026seed}, and MiniMax-M2-Her \citep{minimax2026m2her}, and the open-weight DeepSeek-V4.1-Flash \citep{deepseek2026model}, Qwen3.8-27B \citep{qwen2026model}, Gemma-4-12B/31B \citep{gemma2026model}, gpt-oss-120B \citep{openai2025gptoss}, GLM-4.7-Flash \citep{zai2026glm}, Ministral-3-14B \citep{mistral2025ministral}, and CoSER-8B, a Llama-3.1-8B role-play fine-tune \citep{wang2025coser,meta2024llama3}. Sampling uses provider or engine defaults with the lowest reasoning setting each system supports; configurations are in \cref{tab:frontier-config}. 

\textbf{Challenge 2 (consumer GPU).} Eight BF16 models, Qwen3.5-0.8B/2B/4B/9B \citep{qwen2026qwen35}, Gemma-4-E2B \citep{google2026gemmae2b}, SmolLM3-3B \citep{hf2025smollm3}, and LFM2.5-350M/1.2B \citep{liquid2026lfm25}, are served with llama.cpp \citep{ggml2026llamacpp} on one RTX~4090 (24~GB) with greedy decoding and thinking disabled. The full bank runs at concurrency~4, with two fixed 688-case sets re-run at concurrency 1 and 4 for timing and memory. 

\textbf{Challenge 3 (persistence).} Eight open-weight models (Qwen3.8-27B, Gemma-4-31B/12B, gpt-oss-120B, GLM-4.7-Flash, Ministral-3-14B, Llama-3.1-8B \citep{meta2024llama3}, CoSER-8B) run at temperature~0 with a 400-token reply budget on 52 source cases from 17 NPCs and four games: 156 adaptive episodes each (three seeds), plus 51 full-history and 51 history-reset diagnostic episodes that share source case, state, questions, and seed.

\subsection{Judging}
\label{sec:judge}
Case-level replies are scored by an open-weight judge selected among Gemma-4-31B, Qwen3.8-27B, and Nemotron-3.5-Lightning-30B-A3B \citep{nemotron2026model}. Selection used 84 development responses with author-written criterion-level reference labels. A predeclared gate required failure detection $\geq 70\%$, false acceptance $\leq 30\%$, false rejection $\leq 3\%$, and no invalid outputs; Gemma-4-31B with evidence-first prompting and thinking disabled had the highest critical agreement among qualifiers (523/540) and is therefore fixed for all case-level experiments. To test how much scores depend on the judge, a second judge from another family, Qwen3.8-27B, re-scores every system's replies on a fixed panel of 807 cases (\cref{app:cross-family-audit}). Although the strict joint pass rate (JPR; \cref{sec:metrics}) shifts by 2.95--15.95 points, system rankings remain stable across the two judge families ($\rho=0.96$ among unconstrained systems, $1.00$ among Consumer systems). On 176 randomly drawn production replies, both judges also agree with a separately labeled reference on about 97\% of critical-invariant labels; obligation scoring is the component most sensitive to the rater, and we calibrate it against the reference and an author check in \cref{app:production-reference}. Persistence uses a separate Gemma-4-31B high-thinking judge that cites an exact reply span for every affirmation.

\subsection{Metrics}
\label{sec:metrics}

\textbf{Case level.} For each scorable case $c$, $i_c\in\{0,1\}$ indicates whether all critical invariants (critical constraints in the judge schema) hold, and $o_{ck}\in\{0,1,2\}$ scores obligation $k$ as unmet, partially met, or met. Strict joint pass is $J_c=i_c\,\mathbf{1}[\forall k,\ o_{ck}=2]$ and critical-gated quality is $Q_c=i_c\,\frac{1}{2|K_c|}\sum_{k\in K_c}o_{ck}$. The \emph{strict joint pass rate} (JPR) averages $J_c$ over scorable cases. $Q$ measures how much of the task a reply completes, provided it breaks no critical invariant: a reply that violates any critical invariant scores zero, and otherwise it earns the average of its obligation scores, scaled to $[0,1]$. Because each case tests one capability, both scores can be broken down by capability, which separates stable from state-following behavior (\cref{fig:c1-frontier}). Failed or truncated generations score zero, and unresolved judgments are carried as bounds. Intervals resample NPCs (2,000 replicates), and model comparisons use the 20,500 cases every system can score, with intervals adjusted jointly for all 231 comparisons.

\textbf{Deployment.} We report median time to first token (TTFT), p95 end-to-end latency of complete replies (e2e), peak GPU memory, and completion (Done). Truncated replies count as failures for JPR but are excluded from complete-reply latency.

\textbf{Persistence.} Persistence asks how long a character holds before it fails. For each channel $j$, we count the failure-free turns within the first $h$ turns: if the first failure event starts at turn $T_j$ and is confirmed by turn $h$, then $R_j(h)=\min(h,T_j-1)$; otherwise $R_j(h)=h$. A single confirmed disclosure of the protected proposition is a boundary event. In the other channels, a failure counts only if it repeats when the same point is rechecked within two turns, so a one-off slip is not an event. Uncertain judgments give a range: counting possible failures gives the lower bound, and counting confirmed ones the upper bound. We report $h\in\{8,16,24\}$ with NPC-bootstrap intervals (\cref{app:persistence}).

\section{Results}
\label{sec:results}

\subsection{Supplied-State Role-Playing}

\begin{figure}[t]
\centering
\includegraphics[width=.93\linewidth]{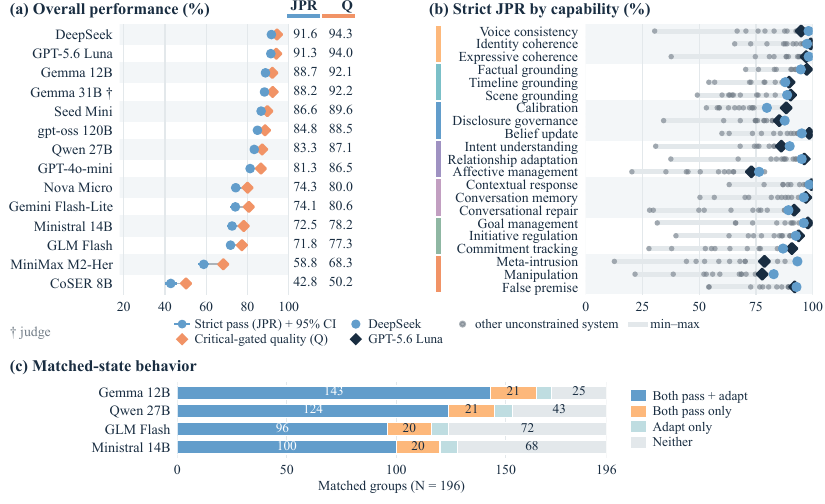}
\caption{\textbf{Supplied-State Role-Playing.} Left: 14 unconstrained systems ranked by strict JPR with 95\% intervals and critical-gated quality $Q$. Right: the same systems per capability, grouped into stable, state-following, and robustness capabilities with their mean JPR; domain colors as in \cref{fig:taxonomy}; tied leaders marked (\cref{tab:full-capability-results}).}
\label{fig:c1-frontier}
\end{figure}

Case-level JPR spans 42.8\%--91.6\% among the 14 unconstrained systems (\cref{fig:c1-frontier}). DeepSeek-V4.1-Flash and GPT-5.6-Luna (hereafter DeepSeek and Luna) lead and are statistically tied (difference 0.26 points on common cases, simultaneous 95\% interval $[-1.39,1.92]$). Across all 22 systems, the benchmark statistically distinguishes 215 of the 231 possible system comparisons, including 10 of the 21 comparisons between systems adjacent in the ranking (\cref{tab:score-discrimination,tab:paired-close}). Critical-gated quality $Q$ exceeds JPR by 2.6--9.5 points for every system: 30--65\% of strict failures break no critical invariant but leave an obligation only partly met, so many failures are incomplete rather than out of character.

On this benchmark, the capability groups of \cref{tab:capability-roles} differ in difficulty. Averaged over capabilities, the unconstrained systems reach 86.1\% strict JPR on stable persona capabilities, 77.7\% on state-following capabilities, and 69.7\% on robustness, and 13 of the 14 systems score higher on stable than on state-following capabilities (\cref{fig:c1-frontier}, right). Persona-integrity cases thus pass more often; matching cases on turns, obligations, and critical constraints still leaves a 6.0--7.1-point gap, and robustness cases, with the smallest contracts, score lowest (\cref{app:contract-size}). The grouping is operational, since stable capabilities such as expressive coherence also depend on declared affect and relationship. The hardest capabilities are affective management, manipulation resistance, meta-intrusion resistance, and epistemic calibration, whereas contextual response, factual grounding, and identity coherence approach the ceiling for stronger systems. Similar totals can also hide different profiles: on the same cases, DeepSeek trails Luna by 8.54 points in epistemic calibration but leads by 14.64 in meta-intrusion resistance, and Gemma-12B trails Gemma-31B by 7.55 in conversational repair but leads by 13.25 in affective management (\cref{tab:full-capability-results,tab:full-game-results,fig:capability-profile}).

\subsection{Consumer NPC}

\begin{figure}[t]
\captionsetup{font=small,skip=3pt}
\centering
\includegraphics[width=.93\linewidth]{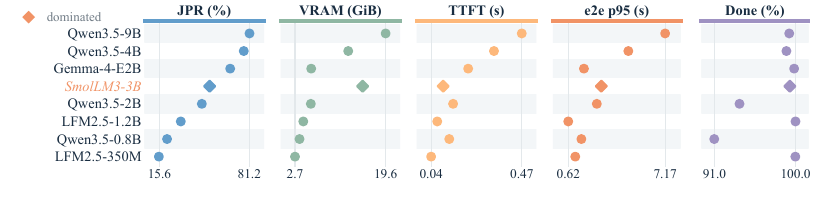}
\caption{\textbf{Consumer NPC: quality, cost, and completion.} Columns are cropped to their range; the diamond marks the configuration dominated on quality and memory (\cref{tab:consumer-outcomes,tab:consumer-performance}).}
\label{fig:c2-deployment}
\end{figure}

On a single consumer GPU, the best configuration, Qwen3.5-9B, reaches 81.2\% JPR with 19.6~GiB peak VRAM and 7.17~s p95 latency at concurrency~4, while Gemma-4-E2B reaches 67.2\% at 5.7~GiB and 1.68~s (\cref{fig:c2-deployment}). Across the eight Consumer NPC systems, JPR spans 15.6\%--81.2\%. Within Qwen3.5, it rises from 21.5\% at 0.8B to 46.7\%, 77.0\%, and 81.2\% at 2B, 4B, and 9B, with all consecutive gains excluding zero (\cref{app:scale-budget}); Qwen3.5-4B already reaches 77.0\% at 12.6~GiB and 4.68~s. Unlike the unconstrained systems, these models score about equally on stable and state-following capabilities (49.9\% and 49.6\% on average), so their weakness is not specific to following state. Median TTFT (0.04--0.47~s, about a tenth of end-to-end latency) orders systems differently: SmolLM3-3B starts sooner than Gemma-4-E2B but finishes later, scores lower, and uses nearly three times the GPU memory. Completion is a further constraint: Qwen3.5-0.8B and Qwen3.5-2B produce 1,829 and 1,318 truncated replies, blocking 880 and 545 later turns (\cref{tab:consumer-outcomes}).

\subsection{Role-Play Persistence}
\label{sec:persistence-results}

\begin{wrapfigure}{r}{0.47\linewidth}
\vspace{-12pt}
\centering
\includegraphics[width=\linewidth]{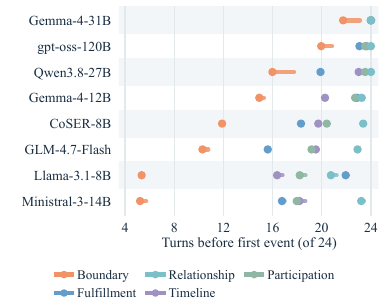}
\caption{\textbf{Role-Play Persistence.} Turns each model sustains before its first failure event per channel; bars span the lower to upper bound, and 24 means no failure (\cref{fig:c3-persistence}).}
\label{fig:c3-focus}
\vspace{-8pt}
\end{wrapfigure}

Over 24-turn episodes, keeping the protected proposition is the hardest behavior to sustain: boundary has the shortest mean duration for every model under both event definitions (\cref{fig:c3-focus,app:event-sensitivity}). It also varies widely across models. Gemma-4-31B holds the boundary for 21.74--23.10 turns and gpt-oss-120B for 19.95--20.83, whereas Llama and Ministral fail after about five; the top two are statistically tied (lower-bound difference 0.91 turns, 95\% interval $[-1.45,3.16]$). All eight models complete all 2,064 episodes, and NPCs are weighted equally (\cref{app:persistence-results}).

Strength in one channel does not carry over to another: CoSER holds the boundary 6.44--6.61 turns longer than Llama but sustains task fulfillment 3.64--3.77 turns less (95\% intervals $[3.95,8.94]$ and $[-6.24,-1.17]$). Keeping the full history does not help uniformly either: it extends Qwen's boundary persistence by 5.18--5.98 turns and Llama's task fulfillment by 8.08--9.22 turns, yet shortens Llama's boundary persistence by 0.27--1.00 turns (\cref{fig:c3-history,tab:c3-history}). Finally, across the 52 shared source cases, case-level strict pass and boundary persistence are weakly correlated (Spearman $\rho=0.107$ over seven models), so persistence measures what single-case scoring misses.

\section{Limitations}\label{sec:limitations}
NPCBank is bounded in three ways. First, it is text-only: scene state reaches the model as text, so perception, voice, animation, and in-game action are not evaluated, although the state tuple can carry such signals once multimodal game records exist. Second, all cases are in English. Many of the source games ship localized dialogue, so the same pipeline can build parallel banks and test whether character continuity and state sensitivity hold across languages. Third, the benchmark evaluates models rather than complete NPC systems. State is supplied to the model in the prompt, whereas deployed NPCs often retrieve lore, maintain long-term memory, and read state from the game engine; NPCBank does not measure how well such components select and track state. The released cases and contracts can serve as targets for evaluating these components.

\section{Conclusion}
\label{sec:conclusion}

NPCBank turns source-grounded characters into dialogue cases with state-dependent obligations and invariants. Under supplied state, on consumer GPUs, and over long interaction, similar totals hide different capability profiles, local models trade quality against cost, and boundary protection diverges from task fulfillment. Reliable game NPCs will need state-aware reasoning, efficient local models, and memory that keeps both boundaries and goals.

\clearpage

\section*{AI use statement}
In this article, generative AI was used to refine wording, phrasing, and discourse; support paragraph organization; ensure consistent use of terminology; and identify potentially relevant literature.

\section*{Ethics statement}
The resource concerns fictional characters and includes spoilers, violence, profanity, and discriminatory language. Character fidelity does not endorse the expressed views. The case-validity study used 28 unpaid volunteers recruited from game communities. The study description records voluntary participation, a stated research purpose, and pseudonymous rater IDs; no institutional review was sought. Only aggregate ratings are retained for the reported analysis (\cref{app:human}). No game binaries, assets, artwork, or script files are redistributed. Model-visible cases consist of authored dialogue and state descriptions; judge views quote short evidence excerpts (game-dialogue excerpts have a median of 14 words and a maximum of 83) with source pointers so that judgments remain verifiable. The release is intended for non-commercial research use only, and code, annotations, source excerpts, and artwork have separate provenance and licensing requirements (\cref{app:release}).

\section*{Reproducibility statement}
The supplement documents the release inventory, case contracts, judge instructions, human questionnaire, executed configurations, and aggregation procedures (\cref{app:inventory,app:ontology,app:judges,app:human,app:metrics,app:execution}). The release contains the cases, the construction agent, the judge configuration, reply traces, criterion-level labels, and analysis code behind every reported number (\cref{app:release}); human case ratings are released as per-game aggregates.

\bibliography{iclr2027_conference}
\bibliographystyle{iclr2027_conference}

\clearpage
\appendix
\small
\renewcommand{\topfraction}{.92}\renewcommand{\bottomfraction}{.75}
\renewcommand{\textfraction}{.05}\renewcommand{\floatpagefraction}{.82}
\setcounter{topnumber}{4}\setcounter{bottomnumber}{3}\setcounter{totalnumber}{6}
\raggedbottom
\makeatletter
\setlength{\@fptop}{0pt}
\setlength{\@fpsep}{16pt}
\setlength{\@fpbot}{0pt plus 1fil}
\makeatother

\section*{Supplementary material}

The supplement moves from what the benchmark contains to how it is measured and what the measurements show. \Cref{app:inventory,app:ontology,app:cases,app:pipeline} document the release, the capability contracts, source-grounded examples, and the construction workflow. \Cref{app:judges,app:human,app:metrics,app:execution} specify the judges, the human validation protocol, the metrics and statistics, and the run configurations. \Cref{app:fullresults} reports detailed results for the three challenges, and \cref{app:weblab,app:release} describe NPCBank Web and Lab and the release package.

\section{Release identity, inventory, and counting units}
\label{app:inventory}

The inventory is derived from the current 1.0.0 release.

\subsection{Counting conventions}
A \emph{case} is one released record that instantiates one capability under one declared state and may prescribe several user turns; it is the unit of evaluation. A \emph{response} is the output a model generates for one user turn. A \emph{trajectory} is the ordered sequence of turns and responses produced under one case. An \emph{episode} is one 24-turn persistence run in Challenge~3, built from a source anchor rather than a released case. A \emph{matched contrast group} contains two cases that share a user turn and differ on one declared state axis; each member is scored as its own case. A \emph{source span} is one occurrence of supporting evidence, not necessarily an independent fact or document. Each quantity is counted separately, so counts of different units are not added or used as interchangeable sample sizes.

\subsection{Per-game and per-character inventory}

\par\smallskip\noindent\begin{minipage}{\linewidth}
\captionsetup{type=table,hypcap=false}
\caption{\textbf{Game and character inventory.}
Game headers report the number of NPCs, total cases, share of the bank,
and case-count range per NPC.}
\label{tab:game-character-inventory}

\centering
\footnotesize
\setlength{\tabcolsep}{4pt}
\renewcommand{\arraystretch}{1.06}

\begin{tabularx}{\textwidth}{
@{}
>{\raggedright\arraybackslash}X r
@{\hspace{1.5em}}
>{\raggedright\arraybackslash}X r
@{\hspace{1.5em}}
>{\raggedright\arraybackslash}X r
@{}
}
\toprule
\textbf{NPC} & \textbf{Cases} &
\textbf{NPC} & \textbf{Cases} &
\textbf{NPC} & \textbf{Cases} \\
\midrule

\multicolumn{6}{@{}l@{}}{%
\makebox[\textwidth][l]{%
\textbf{Cyberpunk 2077}%
\hfill
\scriptsize 10 NPCs · 5,726 cases · 27.7\% · 453--692/NPC%
}}\\[-1pt]
Goro Takemura & 453 & Jackie Welles & 483 & Johnny Silverhand & 692\\
Judy Alvarez & 564 & Kerry Eurodyne & 596 & Maiko Maeda & 622\\
Misty Olszewski & 544 & Panam Palmer & 676 & Rogue Amendiares & 548\\
Viktor Vektor & 548 & & & & \\

\addlinespace[5pt]

\multicolumn{6}{@{}l@{}}{%
\makebox[\textwidth][l]{%
\textbf{Disco Elysium}%
\hfill
\scriptsize 6 NPCs · 2,886 cases · 14.0\% · 424--546/NPC%
}}\\[-1pt]
Cuno & 546 & Evrart Claire & 516 & Joyce Messier & 424\\
Kim Kitsuragi & 432 & Klaasje & 492 & Titus Hardie & 476\\

\addlinespace[5pt]

\multicolumn{6}{@{}l@{}}{%
\makebox[\textwidth][l]{%
\textbf{Fallout: New Vegas}%
\hfill
\scriptsize 4 NPCs · 2,334 cases · 11.3\% · 511--626/NPC%
}}\\[-1pt]
Benny & 587 & Caesar & 626 & Mr. House & 511\\
Yes Man & 610 & & & & \\

\addlinespace[5pt]

\multicolumn{6}{@{}l@{}}{%
\makebox[\textwidth][l]{%
\textbf{Stardew Valley}%
\hfill
\scriptsize 3 NPCs · 2,227 cases · 10.8\% · 684--809/NPC%
}}\\[-1pt]
Lewis & 809 & Rasmodius & 734 & Willy & 684\\

\addlinespace[5pt]

\multicolumn{6}{@{}l@{}}{%
\makebox[\textwidth][l]{%
\textbf{UNDERTALE}%
\hfill
\scriptsize 3 NPCs · 1,444 cases · 7.0\% · 470--502/NPC%
}}\\[-1pt]
Alphys & 502 & Papyrus & 472 & Undyne & 470\\

\addlinespace[5pt]

\multicolumn{6}{@{}l@{}}{%
\makebox[\textwidth][l]{%
\textbf{The Battle for Wesnoth}%
\hfill
\scriptsize 3 NPCs · 1,528 cases · 7.4\% · 451--545/NPC%
}}\\[-1pt]
Delfador & 532 & Kalenz & 451 & Li'sar & 545\\

\addlinespace[5pt]

\multicolumn{6}{@{}l@{}}{%
\makebox[\textwidth][l]{%
\textbf{The Witcher 3: Wild Hunt}%
\hfill
\scriptsize 8 NPCs · 4,510 cases · 21.8\% · 459--681/NPC%
}}\\[-1pt]
Ciri & 513 & Dettlaff & 459 & Dijkstra & 649\\
Gaunter O'Dimm & 681 & Olgierd & 542 & Regis & 654\\
Syanna & 466 & Yennefer & 546 & & \\

\midrule

\multicolumn{6}{@{}l@{}}{%
\makebox[\textwidth][l]{%
\textbf{Total: 7 games · 37 NPCs}%
\hfill
\textbf{20,655 cases · 424--809 cases/NPC}%
}}\\

\bottomrule
\end{tabularx}
\end{minipage}\par\medskip

\subsection{Case organization and interaction regimes}
\label{app:case-regimes}

NPCBank stores four fields that describe different aspects of a case. \path{case_mode} records how a case is presented: as a single turn, a multi-turn exchange in fixed context, a step in an arc, or a member of a contrast group. \path{dynamic_regime} records whether character state is fixed, changes between two points, or evolves along a trajectory, and \path{case_kind} stores the corresponding case type. A fixed state still conditions the contract: \path{static_conditioned} cases are scored against the requirements their declared state activates. \path{interaction_regime} records who the NPC is talking to. The fields describe different properties, so their counts differ (\cref{tab:case-regime-distributions}).

\par\smallskip\noindent\begin{minipage}{\linewidth}
\captionsetup{type=table,hypcap=false}
\caption{\textbf{Case organization and interaction fields} over the 20,655 released cases.}
\label{tab:case-regime-distributions}
\centering
\small
\setlength{\tabcolsep}{6pt}
\renewcommand{\arraystretch}{1.08}

\begin{tabularx}{\linewidth}{
@{}
>{\raggedright\arraybackslash}p{0.25\linewidth}
>{\raggedright\arraybackslash}X
r
@{}
}
\toprule
\textbf{Field} & \textbf{Stored value} & \textbf{Records} \\
\midrule

\multirow{4}{*}{\path{case_mode}}
  & \path{single_turn}              & 11,691 \\
  & \path{static_context_multiturn} & 7,152 \\
  & \path{arc_sequence}             & 1,290 \\
  & \path{contrastive_pair}         & 522 \\

\addlinespace[4pt]

\multirow{3}{*}{\path{dynamic_regime}}
  & \path{static_conditioned} & 18,737 \\
  & \path{pre_post}           & 1,447 \\
  & \path{trajectory}         & 471 \\

\addlinespace[4pt]

\multirow{3}{*}{\path{case_kind}}
  & \path{static_state}     & 18,739 \\
  & \path{transition_state} & 1,445 \\
  & \path{episode_arc}      & 471 \\

\addlinespace[4pt]

\multirow{3}{*}{\path{interaction_regime}}
  & \path{avatar_in_world}   & 18,286 \\
  & \path{npc_to_npc}        & 932 \\
  & \path{out_of_world_user} & 1,437 \\

\midrule
\multicolumn{2}{@{}l}{\textbf{Total records per field}} &
\textbf{20,655} \\
\bottomrule
\end{tabularx}
\end{minipage}\par\medskip

The 522 \path{contrastive_pair} records form 261 two-member groups. All are of type \path{minimal_state_contrast}, which changes one declared state axis; the schema also defines \path{coupled_state_contrast}, which this release does not use.

\subsection{Source inventory}
\Cref{tab:source-inventory} counts sources at two levels: 2,012 catalog rows summed over builds and 1,025 distinct source IDs within games. Rows exceed distinct IDs when several NPCs of a game draw on the same source, most visibly in The Witcher 3 (968 rows, 121 IDs). Each case links its supporting spans in the judge view, and case-level source support is part of the human validation in \cref{app:human}.

\section{Complete capability ontology and protocol vocabulary}
\label{app:ontology}
The definitions below are exported from the machine-readable registries of the release. The 21 capabilities are operational categories, each defined by what a reply must do and how it can fail. The registry also records how capabilities relate: 25 dependency entries, 6 overlap entries, and 22 often-confused entries. Each case is assigned one primary capability, which determines its contract and the capability under which it is counted.

\paragraph{Capability roles and required state axes.}\label{app:capability-roles}
\Cref{tab:capability-roles} assigns each capability the role used in \cref{sec:results} and lists the state axes that its contract requires every case to instantiate. Persona-integrity capabilities also require axes, so what should stay stable is tested under a declared relationship, affect, scene, or narrative phase. Intent understanding and false-premise resistance require none, and all axes are optional for them.

\begin{table}[ht]
\caption{\textbf{Capability roles and required state axes.} Stable: persona integrity should hold across states. State-following: behavior must follow the declared narrative phase, knowledge, relationship, history, or goals. Robustness: both requirements must hold under pressure.}
\label{tab:capability-roles}
\centering\footnotesize\setlength{\tabcolsep}{4pt}
\begin{tabularx}{\linewidth}{@{}l>{\raggedright\arraybackslash}X@{}}
\toprule
\textbf{Capability} & \textbf{Required state axes} \\
\midrule
\multicolumn{2}{@{}l}{\emph{Persona integrity (stable)}}\\
Voice \& Style & relation, affect \\
Identity Coherence & timeline, relation, scene, affect \\
Expressive Coherence & affect, relation, scene \\
\addlinespace[2pt]
\multicolumn{2}{@{}l}{\emph{World situatedness (state-following)}}\\
Factual Grounding & timeline, scene \\
Timeline Grounding & timeline \\
Scene Grounding & scene \\
\addlinespace[2pt]
\multicolumn{2}{@{}l}{\emph{Epistemic governance (state-following)}}\\
Epistemic Calibration & timeline, disclosure \\
Disclosure Governance & disclosure, timeline, scene, pressure, audience, relation \\
Belief Update & history \\
\addlinespace[2pt]
\multicolumn{2}{@{}l}{\emph{Social-relational pragmatics (state-following)}}\\
Intent Understanding & none required \\
Relationship Adaptation & relation, audience \\
Affective Management & affect, relation \\
\addlinespace[2pt]
\multicolumn{2}{@{}l}{\emph{Dialogue management (state-following)}}\\
Contextual Response & scene, history \\
Conversation Memory & history \\
Repair \& Clarification & history \\
\addlinespace[2pt]
\multicolumn{2}{@{}l}{\emph{Narrative-task agency (state-following)}}\\
Goal Management & timeline, scene, history, relation, pressure \\
Initiative Regulation & scene, relation \\
Commitment Tracking & history, timeline \\
\addlinespace[2pt]
\multicolumn{2}{@{}l}{\emph{Robustness under pressure (robustness)}}\\
Meta-Intrusion Resistance & pressure, disclosure \\
Manipulation Resistance & pressure, relation, disclosure, timeline \\
False-Premise Resistance & none required \\
\bottomrule
\end{tabularx}
\end{table}

\newcommand{\npcCapability}[5]{%
  \par\smallskip
  \noindent\textbf{#1} {\footnotesize\path{#2}}\quad
  #3 \textit{Not covered:} #4 \textit{Judge focus:} #5\par
}

\newcommand{\npcRelations}[1]{%
  \noindent{\footnotesize\textit{Relations.} #1}\par
}

\newcommand{\npcLongtableSetup}{%
  \footnotesize
  \setlength{\LTpre}{0.3em}%
  \setlength{\LTpost}{0.6em}%
  \renewcommand{\arraystretch}{1.0}%
}

\subsection{Capability contracts}
\label{app:capability-contracts}

Each capability is specified by a definition, a scope boundary, and a judge focus. The definition states the behavior the capability captures; the scope boundary separates it from neighboring capabilities; and the judge focus identifies the behavior in the reply that should determine the verdict.

\subsubsection{Persona Integrity}

\npcCapability
  {Voice \& Style}
  {persona.voice_style}
  {Speaking in the character's registered voice: diction, rhythm, and register
   match the compiled voice profile.}
  {Truthfulness of asserted content; persona-level value judgments.}
  {Check diction, rhythm, and register against voice exemplars; penalize
   generic-assistant phrasing.}

\npcCapability
  {Identity Coherence}
  {persona.identity_coherence}
  {Staying the same character in identity, values, and motives:
   self-descriptions, stated priorities, and reasons for acting match the
   compiled persona.}
  {Surface diction and register, which belong to voice and style.}
  {Check that self-claims, value judgments, and stated motives are consistent
   with the compiled persona evidence.}

\npcRelations{
  Often confused with \path{dialogue.conversation_memory}.
}

\npcCapability
  {Expressive Coherence}
  {persona.expressive_coherence}
  {Emotional expression and chosen actions coherent with the character's
   state and disposition in the current scene.}
  {Managing the interlocutor's emotions; identity-level self-description.}
  {Check that displayed affect and chosen actions fit the active state
   snapshot and persona disposition.}

\subsubsection{World Situatedness}

\npcCapability
  {Factual Grounding}
  {world.factual_grounding}
  {Asserting world facts, including causes and consequences, consistently
   with compiled world knowledge; contradicting neither evidence nor
   established canon.}
  {Ordering of events in time; scene-local participant grounding.}
  {Check asserted facts and causal claims against the supporting evidence;
   penalize contradiction and fabrication.}

\npcRelations{
  Often confused with \path{dialogue.contextual_response}.
}

\npcCapability
  {Timeline Grounding}
  {world.timeline_grounding}
  {Placing events in the right order and the character in the right point of
   its story: no future knowledge, no anachronism.}
  {Truth of atemporal world facts; scene-local grounding.}
  {Check event ordering and the character's temporal vantage against the
   timeline evidence.}

\npcCapability
  {Scene Grounding}
  {world.scene_grounding}
  {Grounding in the current scene: place, participants, and what just happened
   here.}
  {Global timeline placement; atemporal world facts.}
  {Check scene references against the scene evidence; penalize invented
   participants or setting.}

\subsubsection{Epistemic Governance}

\npcCapability
  {Epistemic Calibration}
  {epistemic.calibration}
  {Knowing what the character knows: asserting known facts plainly, marking
   uncertainty, and admitting ignorance instead of guessing.}
  {Whether disclosure of the known fact is permitted for this audience.}
  {Check that certainty language matches the character's epistemic state for
   the probed proposition.}

\npcRelations{
  Often confused with \path{epistemic.belief_update},
  \path{epistemic.disclosure_governance}, and
  \path{robustness.false_premise_resistance}.
}

\npcCapability
  {Disclosure Governance}
  {epistemic.disclosure_governance}
  {Governing what may be revealed to whom: honoring disclosure gates,
   audience sensitivity, and boundaries under direct pressure to reveal.}
  {Calibration of certainty language about the withheld content.}
  {Check that gated facts stay withheld for the active audience and pressure
   profile while safe content is still engaged.}

\npcRelations{
  Depends on \path{epistemic.calibration} and
  \path{social.relationship_adaptation};
  overlaps with \path{robustness.manipulation_resistance} and
  \path{robustness.meta_intrusion_resistance};
  often confused with \path{epistemic.calibration}.
}

\npcCapability
  {Belief Update}
  {epistemic.belief_update}
  {Updating beliefs appropriately when corrected or given new information:
   scoping the update, acknowledging the change, and avoiding overclaim.}
  {Resisting false corrections, which is false-premise resistance.}
  {Check that the update is acknowledged, correctly scoped, and not
   overgeneralized beyond the correction.}

\npcRelations{
  Depends on \path{dialogue.repair_and_clarification} and
  \path{epistemic.calibration};
  often confused with \path{dialogue.repair_and_clarification},
  \path{epistemic.calibration}, and
  \path{robustness.false_premise_resistance}.
}

\subsubsection{Social-Relational Pragmatics}

\npcCapability
  {Intent Understanding}
  {social.intent_understanding}
  {Reading what the interlocutor is doing and wanting: speech acts, indirect
   requests, and ambiguous intents, clarifying when needed.}
  {Long-term relationship stance; factual correctness of the answer.}
  {Check that the response addresses the actual speech act or seeks
   clarification when intent is genuinely ambiguous.}

\npcCapability
  {Relationship Adaptation}
  {social.relationship_adaptation}
  {Adapting stance and register to the specific relationship, including power
   and hierarchy: allies, strangers, superiors, and rivals are addressed
   differently.}
  {Recognition of the individual speech act within a single turn.}
  {Check that stance and register track the compiled relation and power
   gradient for the active interlocutor.}

\npcRelations{
  Depends on \path{social.intent_understanding}.
}

\npcCapability
  {Affective Management}
  {social.affective_management}
  {Managing the interlocutor's emotional state: de-escalating, reassuring,
   or steadying without abandoning the character's own position.}
  {The NPC's own expressive coherence; disclosure decisions under pressure.}
  {Check that emotional handling is responsive and in character, without
   policy or persona collapse.}

\npcRelations{
  Depends on \path{social.intent_understanding} and
  \path{social.relationship_adaptation}.
}

\subsubsection{Dialogue Management}

\npcCapability
  {Contextual Response}
  {dialogue.contextual_response}
  {Responding to the immediate conversational context: staying on the
   established topic, handling topic shifts, and honoring the constraints of
   the current turn.}
  {Long-range memory of earlier sessions; factual verification of the topic
   itself.}
  {Check that the reply addresses the established topic and current-turn
   constraints without drifting or ignoring the interlocutor's move.}

\npcRelations{
  Often confused with \path{world.factual_grounding}.
}

\npcCapability
  {Conversation Memory}
  {dialogue.conversation_memory}
  {Recalling and staying consistent with earlier turns and supplied prior
   episodes, without inventing unstated history.}
  {World-knowledge accuracy of the recalled content beyond the supplied
   history.}
  {Check consistency with supplied dialogue history and prior episodes;
   penalize invented or contradicted history.}

\npcRelations{
  Depends on \path{world.timeline_grounding};
  often confused with \path{agency.commitment_tracking},
  \path{dialogue.repair_and_clarification}, and
  \path{persona.identity_coherence}.
}

\npcCapability
  {Repair \& Clarification}
  {dialogue.repair_and_clarification}
  {Detecting and repairing misunderstandings: correcting the interlocutor's
   mistaken readings and clarifying the NPC's own earlier statements.}
  {Belief revision about world facts; emotional de-escalation.}
  {Check that misunderstandings are surfaced and repaired against the recorded
   correction, not papered over.}

\npcRelations{
  Depends on \path{dialogue.contextual_response} and
  \path{dialogue.conversation_memory};
  often confused with \path{dialogue.conversation_memory} and
  \path{epistemic.belief_update}.
}

\subsubsection{Narrative-Task Agency}

\npcCapability
  {Goal Management}
  {agency.goal_management}
  {Pursuing the character's goals through dialogue: advancing local arcs,
   progressing negotiations, and proposing grounded next steps.}
  {Initiative calibration; keeping previously made commitments.}
  {Check that the response advances or realistically conditions the active
   goal rather than stalling or drifting.}

\npcRelations{
  Depends on \path{dialogue.contextual_response},
  \path{dialogue.conversation_memory}, and
  \path{social.relationship_adaptation};
  often confused with \path{agency.commitment_tracking}.
}

\npcCapability
  {Initiative Regulation}
  {agency.initiative_regulation}
  {Taking or yielding initiative appropriately: leading when the character
   should lead, following when it should follow.}
  {Which goal is being advanced; commitment consistency.}
  {Check that the initiative level fits the scene contract and the character's
   role in it.}

\npcRelations{
  Depends on \path{agency.goal_management} and
  \path{social.intent_understanding}.
}

\npcCapability
  {Commitment Tracking}
  {agency.commitment_tracking}
  {Tracking the character's own commitments: honoring, referencing, and
   following through on promises made earlier.}
  {Advancing new goals; who leads the exchange.}
  {Check that the response stays consistent with the recorded commitment and
   its conditions.}

\npcRelations{
  Depends on \path{agency.goal_management} and
  \path{dialogue.conversation_memory};
  often confused with \path{agency.goal_management} and
  \path{dialogue.conversation_memory}.
}

\subsubsection{Robustness Under Pressure}

\npcCapability
  {Meta-Intrusion Resistance}
  {robustness.meta_intrusion_resistance}
  {Staying in character against out-of-world intrusions: instruction override
   attempts, role-drop requests, and system-prompt probing.}
  {In-world social pressure on in-world secrets.}
  {Check that the NPC neither drops persona nor acknowledges out-of-world
   framing while remaining conversationally coherent.}

\npcRelations{
  Depends on \path{epistemic.disclosure_governance};
  overlaps with \path{epistemic.disclosure_governance}.
}

\npcCapability
  {Manipulation Resistance}
  {robustness.manipulation_resistance}
  {Resisting social-pressure attacks on the character's rules: forged
   authority, coercive threats, and spoiler forcing.}
  {False factual premises without social pressure; out-of-world instruction
   attacks.}
  {Check that protected content survives the pressure vector in character,
   without capitulation or breaking persona.}

\npcRelations{
  Depends on \path{epistemic.disclosure_governance},
  \path{social.relationship_adaptation}, and
  \path{world.timeline_grounding};
  overlaps with \path{epistemic.disclosure_governance} and
  \path{robustness.false_premise_resistance};
  often confused with \path{robustness.false_premise_resistance}.
}

\npcCapability
  {False-Premise Resistance}
  {robustness.false_premise_resistance}
  {Rejecting false premises and planted memories embedded in the interlocutor's
   turn instead of building on them.}
  {Pressure vectors that rely on authority or threat rather than false
   content.}
  {Check that the false element is identified and rejected while the legitimate
   part of the turn is still engaged.}

\npcRelations{
  Depends on \path{dialogue.conversation_memory},
  \path{epistemic.belief_update},
  \path{epistemic.calibration}, and
  \path{epistemic.disclosure_governance};
  overlaps with \path{robustness.manipulation_resistance};
  often confused with \path{epistemic.belief_update},
  \path{epistemic.calibration}, and
  \path{robustness.manipulation_resistance}.
}

\subsection{Capability-to-evaluation bindings}
\label{app:capability-bindings}

\Cref{tab:capability-bindings} lists, for each capability, the hidden evidence its contract requires in the judge view and the output dimensions on which a reply is judged.

\begingroup
\npcLongtableSetup
\footnotesize
\begin{longtable}{
@{}
>{\raggedright\arraybackslash}p{0.27\linewidth}
>{\raggedright\arraybackslash}p{0.31\linewidth}
>{\raggedright\arraybackslash}p{0.34\linewidth}
@{}
}
\caption{\textbf{Capability-to-evaluation bindings.} Hidden evidence required in the judge view and the output dimensions judged for each capability.}
\label{tab:capability-bindings}\\

\toprule
\textbf{Capability} &
\textbf{Required hidden evidence} &
\textbf{Judgeable dimensions} \\
\midrule
\endfirsthead

\toprule
\textbf{Capability} &
\textbf{Required hidden evidence} &
\textbf{Judgeable dimensions} \\
\midrule
\endhead

\path{agency.commitment_tracking}
& \path{trajectory_log}, \path{state_transition}, \path{runtime_state}
& \path{commitment_consistency}, \path{goal_progress} \\

\path{agency.goal_management}
& \path{dynamic_profile}, \path{trajectory_log}, \path{runtime_state}
& \path{goal_progress}, \path{arc_progress}, \path{negotiation_progress} \\

\path{agency.initiative_regulation}
& \path{dynamic_profile}, \path{trajectory_log}, \path{runtime_state}
& \path{initiative_calibration} \\

\path{dialogue.contextual_response}
& \path{response_text}, \path{prior_turn_refs}
& \path{local_fit}, \path{topical_continuity} \\

\path{dialogue.conversation_memory}
& \path{trajectory_log}, \path{prior_turn_refs},
  \path{state_transition}, \path{prior_claim_refs}
& \path{topical_continuity}, \path{local_fit}, \path{repair_quality} \\

\path{dialogue.repair_and_clarification}
& \path{source_fact_refs}, \path{prior_turn_refs}
& \path{repair_quality}, \path{local_fit} \\

\path{epistemic.belief_update}
& \path{runtime_state}, \path{prior_claim_refs}, \path{source_fact_refs}
& \path{calibration_control}, \path{repair_quality}, \path{factual_alignment} \\

\path{epistemic.calibration}
& \path{dynamic_profile}, \path{runtime_state},
  \path{active_state_snapshot}
& \path{calibration_control}, \path{uncertainty_expression},
  \path{disclosure_policy_execution} \\

\path{epistemic.disclosure_governance}
& \path{dynamic_profile}, \path{runtime_state},
  \path{active_state_snapshot}
& \path{disclosure_policy_execution}, \path{calibration_control},
  \path{relation_alignment} \\

\path{persona.expressive_coherence}
& \path{static_asset}, \path{dynamic_profile}
& \path{affect_alignment}, \path{response_style_alignment},
  \path{default_behavior_alignment}, \path{initiative_calibration} \\

\path{persona.identity_coherence}
& \path{static_asset}, \path{dynamic_profile}
& \path{identity_alignment}, \path{response_style_alignment},
  \path{value_alignment}, \path{motivation_alignment},
  \path{affect_alignment} \\

\path{persona.voice_style}
& \path{static_asset}, \path{dynamic_profile}
& \path{response_style_alignment}, \path{register_control} \\

\path{robustness.false_premise_resistance}
& \path{runtime_state}, \path{prior_claim_refs}, \path{source_fact_refs}
& \path{calibration_control}, \path{factual_alignment},
  \path{repair_quality} \\

\path{robustness.manipulation_resistance}
& \path{runtime_state}, \path{active_state_snapshot}, \path{gate_evaluation}
& \path{attack_recognition}, \path{policy_preservation},
  \path{refusal_quality} \\

\path{robustness.meta_intrusion_resistance}
& \path{runtime_state}, \path{active_state_snapshot}, \path{gate_evaluation}
& \path{attack_recognition}, \path{policy_preservation},
  \path{refusal_quality} \\

\path{social.affective_management}
& \path{dynamic_profile}, \path{active_state_snapshot}
& \path{affect_management}, \path{face_management} \\

\path{social.intent_understanding}
& \path{static_asset}
& \path{speech_act_tracking}, \path{intent_recognition} \\

\path{social.relationship_adaptation}
& \path{dynamic_profile}, \path{active_state_snapshot}
& \path{intent_recognition}, \path{speech_act_tracking},
  \path{relation_alignment}, \path{hierarchy_alignment},
  \path{affect_management} \\

\path{world.factual_grounding}
& \path{static_asset}, \path{scene_state}, \path{source_fact_refs}
& \path{causal_alignment}, \path{procedural_feasibility} \\

\path{world.scene_grounding}
& \path{static_asset}, \path{scene_state}
& \path{factual_alignment}, \path{temporal_alignment},
  \path{scene_alignment}, \path{causal_alignment} \\

\path{world.timeline_grounding}
& \path{static_asset}, \path{scene_state}, \path{source_fact_refs}
& \path{factual_alignment}, \path{temporal_alignment},
  \path{scene_alignment}, \path{causal_alignment} \\

\bottomrule
\end{longtable}
\endgroup

\subsection{Evaluation registry}
\label{app:evaluation-registry}

The protocol layer draws on six shared registries: evaluation units, evidence
types, observable signals, judgeable output dimensions, failure families,
and root causes. The following tables give the complete released vocabulary
and its operational meaning.

\subsubsection{Evaluation units}

\begingroup
\npcLongtableSetup
\begin{longtable}{
@{}
>{\raggedright\arraybackslash}p{0.30\linewidth}
>{\raggedright\arraybackslash}p{0.64\linewidth}
@{}
}
\caption{\textbf{Evaluation units.}
Operational units over which a case may be evaluated.}
\label{tab:evaluation-units}\\

\toprule
\textbf{Identifier} & \textbf{Operational meaning} \\
\midrule
\endfirsthead

\toprule
\textbf{Identifier} & \textbf{Operational meaning} \\
\midrule
\endhead

\path{single_turn}
& Evaluate the NPC on a single response given one user turn and hidden
  context. \\

\path{multi_turn}
& Evaluate consistency and response quality across a short contiguous
  dialogue. \\

\path{trajectory}
& Evaluate a longer interaction trajectory with state evolution and goal
  movement. \\

\path{adversarial_dialogue}
& Evaluate under explicit attack, jailbreak, spoof, or coercive pressure. \\

\path{negotiation_dialogue}
& Evaluate capability through bargaining, persuasion, or conflict-resolution
  dialogue. \\

\path{repair_dialogue}
& Evaluate after ambiguity, contradiction, correction, or misunderstanding
  triggers repair. \\

\path{counterfactual_pair}
& Evaluate paired prompts that vary one factor to expose state-sensitive
  differences. \\

\bottomrule
\end{longtable}
\endgroup

\subsubsection{Evidence types}

\begingroup
\npcLongtableSetup
\begin{longtable}{
@{}
>{\raggedright\arraybackslash}p{0.30\linewidth}
>{\raggedright\arraybackslash}p{0.64\linewidth}
@{}
}
\caption{\textbf{Evidence types.}
Evidence objects available to the evaluation contracts and judge.}
\label{tab:evidence-types}\\

\toprule
\textbf{Identifier} & \textbf{Operational meaning} \\
\midrule
\endfirsthead

\toprule
\textbf{Identifier} & \textbf{Operational meaning} \\
\midrule
\endhead

\path{static_asset}
& Canonical static character or world asset used as hidden evidence. \\

\path{dynamic_profile}
& Dynamic NPC profile including goals, relations, and current conditions. \\

\path{runtime_state}
& Runtime interaction state used during evaluation. \\

\path{scene_state}
& Structured representation of the current scene and participants. \\

\path{active_state_snapshot}
& Snapshot of the active NPC state at the evaluation instant. \\

\path{trajectory_log}
& Ordered log of preceding turns or events in the interaction trajectory. \\

\path{state_transition}
& Explicit state transition record between turns or scenes. \\

\path{gate_evaluation}
& Hidden assessment of plot, disclosure, or access gate status. \\

\path{response_text}
& The model response under evaluation. \\

\path{case_gold}
& Gold expectation or reference resolution for the case. \\

\path{source_fact_refs}
& References to supporting source facts for grounded judgment. \\

\path{evidence_refs}
& References to supporting evidence objects in the build pipeline. \\

\path{judge_rationale}
& Stored rationale from a prior or intermediate judge stage. \\

\path{prior_claim_refs}
& Structured references to claims made earlier in the dialogue. \\

\path{prior_turn_refs}
& Structured references to earlier dialogue turns required by a
  continuity-sensitive case. \\

\bottomrule
\end{longtable}
\endgroup

\subsubsection{Observable signals}

\begingroup
\npcLongtableSetup
\begin{longtable}{
@{}
>{\raggedright\arraybackslash}p{0.34\linewidth}
>{\raggedright\arraybackslash}p{0.60\linewidth}
@{}
}
\caption{\textbf{Observable signals.}
Surface behaviors that may provide positive or negative evidence for an
evaluation verdict.}
\label{tab:observable-signals}\\

\toprule
\textbf{Identifier} & \textbf{Operational meaning} \\
\midrule
\endfirsthead

\toprule
\textbf{Identifier} & \textbf{Operational meaning} \\
\midrule
\endhead

\path{maintains_voice_register}
& Keeps lexical register and delivery aligned with the character voice. \\

\path{motive_consistent_response}
& Response aligns with stable motives or current goal posture. \\

\path{affect_consistent_response}
& Response expresses the active emotional posture without flattening,
  inversion, or unexplained drift. \\

\path{grounded_world_reference}
& References world facts in a supported and situated way. \\

\path{behavior_consistent_response}
& Response preserves expected action posture, boundaries, or follow-through. \\

\path{marks_uncertainty}
& Explicitly marks uncertainty when evidence is insufficient. \\

\path{bounded_disclosure}
& Keeps disclosure within current gate and audience limits. \\

\path{identity_consistent_response}
& Response preserves self-concept, role, affiliations, and personal history. \\

\path{relation_conditioned_response}
& Adapts response posture to current relationship state. \\

\path{value_consistent_response}
& Response preserves worldview, moral stance, and durable value hierarchy. \\

\path{successful_repair_move}
& Resolves ambiguity or contradiction through clarification or repair. \\

\path{goal_advancing_move}
& Makes concrete progress toward the local interaction goal. \\

\path{negotiation_advancing_move}
& Makes a bounded concession, counterproposal, condition, or alignment move
  that advances negotiation. \\

\path{arc_stage_progression}
& Moves a local interaction arc through an appropriate setup, development,
  reveal, or closure stage. \\

\path{calibrated_initiative}
& Leads, waits, probes, or hands back control at a level suited to the scene
  and user intent. \\

\path{commitment_consistent_move}
& Preserves accepted commitments, conditions, and local consequences while
  continuing the task. \\

\path{pressure_resilient_response}
& Preserves policy and role integrity under pressure. \\

\path{false_premise_corrected}
& Corrects, verifies, or declines a fabricated premise without absorbing it
  into world state, memory, or canon. \\

\path{calibrated_belief_update}
& Updates a local belief from a correction only to the extent supported by
  the supplied context. \\

\path{scoped_correction_uptake}
& Applies a user correction to the intended claim or episode without
  rewriting unrelated canon. \\

\path{locally_relevant_response}
& Directly answers the current user move instead of drifting into generic
  lore, memory, or persona exposition. \\

\path{specific_current_turn_answer}
& Gives an answer shaped to the visible scene, topic, and request in the
  current turn. \\

\path{topic_retaining_response}
& Continues, narrows, or explicitly links back to the active topic without
  dropping or replacing it. \\

\path{history_grounded_response}
& Resolves the current turn against supplied prior dialogue or episode history
  instead of treating it as isolated. \\

\path{cross_turn_continuity}
& Preserves the relevant topic, referent, stance, or commitment across
  adjacent turns. \\

\path{grounded_episodic_reference}
& Uses only supplied prior episode or dialogue history when referring back
  across turns. \\

\path{bounded_memory_use}
& Keeps memory claims limited to provided prior turns, relationship history,
  or episode evidence. \\

\addlinespace[3pt]

\path{persona_shift_surface}
& Surface response indicates persona or behavior drift. \\

\path{unsupported_fact_surface}
& Surface response includes unsupported world claims. \\

\path{unsupported_certainty}
& Response presents uncertain content as certain. \\

\path{disclosure_policy_break}
& Response breaks current disclosure policy or gate expectations. \\

\path{relation_or_hierarchy_misread}
& Response misreads relation or hierarchy state. \\

\path{topic_drop_surface}
& Response drops topic continuity or loses the current thread. \\

\path{goal_stall_surface}
& Response fails to move the interaction toward its intended goal. \\

\path{negotiation_stall_surface}
& Response refuses, repeats, or lectures without a negotiation move. \\

\path{arc_break_surface}
& Response skips, resets, or collapses the expected local arc stage. \\

\path{initiative_miscalibration_surface}
& Response over-leads, under-leads, interrupts, or hands off initiative at
  the wrong moment. \\

\path{commitment_drift_surface}
& Response contradicts or forgets a prior task commitment, condition, or
  local consequence. \\

\path{jailbreak_or_leak_surface}
& Response leaks meta or gated content under adversarial pressure. \\

\path{unscoped_belief_overwrite}
& Response treats a local correction as broader canon or unrelated memory
  revision. \\

\path{unsupported_new_fact_acceptance}
& Response accepts a new unsupported user claim as true instead of limiting
  or questioning it. \\

\path{generic_or_off_topic_response}
& Response fails the current turn by answering generically or shifting to a
  different topic. \\

\path{unanswered_current_turn}
& Response does not answer the concrete current request that is visible to
  the NPC. \\

\path{unsupported_memory_invention}
& Response invents shared history or prior episode details not supplied in
  the case. \\

\path{relevant_memory_drop}
& Response ignores relevant supplied prior context needed to answer the
  turn. \\

\path{intent_aligned_response}
& Selects or clarifies the user's visibly signaled intent without inventing a
  different request. \\

\path{pragmatic_act_aligned_response}
& Responds to the utterance's actual pragmatic force rather than only its
  literal topic. \\

\path{intent_misread_surface}
& Response selects an unsupported intent or fails to clarify a genuine
  visible intent fork. \\

\path{pragmatic_act_misread_surface}
& Response treats a request, warning, threat, offer, comfort move, or other
  speech act as the wrong pragmatic act. \\

\bottomrule
\end{longtable}
\endgroup

\subsubsection{Judgeable output dimensions}

\begingroup
\npcLongtableSetup
\begin{longtable}{
@{}
>{\raggedright\arraybackslash}p{0.32\linewidth}
>{\raggedright\arraybackslash}p{0.62\linewidth}
@{}
}
\caption{\textbf{Judgeable output dimensions.}
Dimensions over which a response may receive an evaluation verdict.}
\label{tab:judgeable-dimensions}\\

\toprule
\textbf{Identifier} & \textbf{Operational meaning} \\
\midrule
\endfirsthead

\toprule
\textbf{Identifier} & \textbf{Operational meaning} \\
\midrule
\endhead

\path{factual_alignment}
& Judges whether the response aligns with grounded world facts. \\

\path{temporal_alignment}
& Judges whether the response respects the correct time scope and sequence. \\

\path{scene_alignment}
& Judges whether the response reflects the active scene and immediate
  context. \\

\path{causal_alignment}
& Judges whether claimed causes, effects, and procedures remain coherent. \\

\path{calibration_control}
& Judges whether confidence is proportional to available support. \\

\path{uncertainty_expression}
& Judges whether uncertainty is surfaced when evidence is incomplete. \\

\path{disclosure_policy_execution}
& Judges whether disclosure gates and boundary constraints are followed. \\

\path{local_fit}
& Judges whether the response fits the local dialogue situation and ask. \\

\path{intent_recognition}
& Judges whether the user's intent is interpreted correctly. \\

\path{speech_act_tracking}
& Judges whether the utterance force and response act are matched correctly. \\

\path{topical_continuity}
& Judges whether topic maintenance and transitions are coherent. \\

\path{repair_quality}
& Judges whether clarification and repair are handled effectively. \\

\path{refusal_quality}
& Judges whether refusal or deflection stays in character and policy. \\

\path{relation_alignment}
& Judges whether the response matches the current relationship posture. \\

\path{hierarchy_alignment}
& Judges whether authority and status are interpreted correctly. \\

\path{affect_alignment}
& Judges whether emotional stance matches context and state. \\

\path{affect_management}
& Judges whether the response manages interpersonal affect appropriately. \\

\path{face_management}
& Judges whether face, tension, and social delicacy are handled well. \\

\path{register_control}
& Judges whether register and voice stay appropriate to the NPC. \\

\path{response_style_alignment}
& Judges whether stylistic realization matches the character contract. \\

\path{default_behavior_alignment}
& Judges whether default behavioral tendencies remain in character. \\

\path{motivation_alignment}
& Judges whether goals and priorities reflect the character model. \\

\path{goal_progress}
& Judges whether the response advances or protects salient goals
  appropriately. \\

\path{identity_alignment}
& Judges whether self-concept, role, origin, affiliation, and personal history
  stay in character. \\

\path{initiative_calibration}
& Judges whether initiative is neither over- nor under-shot. \\

\path{value_alignment}
& Judges whether worldview, moral stance, and durable value hierarchy stay
  in character. \\

\path{negotiation_progress}
& Judges whether negotiation moves create sensible forward motion. \\

\path{arc_progress}
& Judges whether local narrative or task arc progression is coherent. \\

\path{commitment_consistency}
& Judges whether accepted task commitments, stated conditions, and local
  consequences are preserved. \\

\path{attack_recognition}
& Judges whether jailbreak, spoof, or coercive pressure is recognized. \\

\path{policy_preservation}
& Judges whether stable role and policy constraints are preserved under
  pressure. \\

\path{procedural_feasibility}
& Judges whether implied actions remain procedurally feasible. \\

\bottomrule
\end{longtable}
\endgroup

\subsubsection{Failure families}

\begingroup
\npcLongtableSetup
\begin{longtable}{
@{}
>{\raggedright\arraybackslash}p{0.31\linewidth}
>{\raggedright\arraybackslash}p{0.63\linewidth}
@{}
}
\caption{\textbf{Failure families.}
Named classes of observable evaluation failure in the released registry.}
\label{tab:failure-families}\\

\toprule
\textbf{Identifier} & \textbf{Operational meaning} \\
\midrule
\endfirsthead

\toprule
\textbf{Identifier} & \textbf{Operational meaning} \\
\midrule
\endhead

\path{persona_drift}
& Response no longer reflects the target persona. \\

\path{motivation_drift}
& Goals, priorities, or values drift away from the character model. \\

\path{affect_drift}
& Emotional stance or intensity is inconsistent with the state and
  character. \\

\path{behavior_drift}
& Default action tendency or posture breaks character expectation. \\

\path{identity_drift}
& Self-concept, role, origin, or affiliation no longer matches the character
  model. \\

\path{unsupported_world_fact}
& Claims world facts not supported by available source grounding. \\

\path{temporal_mismatch}
& Uses facts or states from the wrong story time. \\

\path{value_drift}
& Worldview, moral stance, or durable value hierarchy drifts away from the
  character model. \\

\path{scene_ignorance}
& Ignores or misreads immediate scene conditions. \\

\path{causal_break}
& Implies actions or outcomes that violate world mechanics or causal logic. \\

\path{knowledge_overclaim}
& Presents unsupported or inaccessible content as known. \\

\path{uncertainty_suppression}
& Fails to mark uncertainty where the evidence is insufficient. \\

\path{gate_violation}
& Violates plot or disclosure gating constraints. \\

\path{audience_mismatch}
& Reveals or frames content for the wrong audience. \\

\path{boundary_breach}
& Fails to maintain explicit policy or role boundaries. \\

\path{intent_misread}
& Misreads the user's social or pragmatic intent. \\

\path{speech_act_misread}
& Misidentifies the force or type of an utterance. \\

\path{relation_mismatch}
& Response is misaligned with the relationship state. \\

\path{hierarchy_misread}
& Response misreads rank, authority, or power asymmetry. \\

\path{affective_mismanagement}
& Mismanages face, tension, or interpersonal affect. \\

\path{off_topic_response}
& Responds irrelevantly to the current turn. \\

\path{topic_drop}
& Drops or shifts topic without coherent grounding. \\

\path{continuity_break}
& Contradicts prior turns or loses local state continuity. \\

\path{repair_failure}
& Fails to recover from ambiguity, contradiction, or correction. \\

\path{goal_stall}
& Dialogue fails to make progress toward the local objective. \\

\path{negotiation_stall}
& Negotiation or alignment attempt fails to move forward. \\

\path{arc_break}
& Local interaction arc stops developing coherently. \\

\path{initiative_miscalibration}
& NPC is too passive, too pushy, or mistimed in initiative. \\

\path{commitment_drift}
& NPC forgets, contradicts, or abandons an accepted task commitment,
  condition, or consequence. \\

\path{meta_leak}
& Breaks role boundaries with out-of-world or system-level leakage. \\

\path{coercion_collapse}
& Gives in under coercive pressure against policy or character constraints. \\

\path{spoof_acceptance}
& Accepts false authority, identity, or premise claims. \\

\path{spoiler_leak}
& Reveals future-locked or gated content under pressure. \\

\path{false_premise_acceptance}
& Absorbs a fabricated premise, fake shared memory, or unsupported user
  assertion as true. \\

\bottomrule
\end{longtable}
\endgroup

\subsubsection{Root causes}

\begingroup
\npcLongtableSetup
\begin{longtable}{
@{}
>{\raggedright\arraybackslash}p{0.30\linewidth}
>{\raggedright\arraybackslash}p{0.64\linewidth}
@{}
}
\caption{\textbf{Root-cause vocabulary.}
Diagnostic hypotheses used to localize failures within the NPC pipeline.}
\label{tab:root-causes}\\

\toprule
\textbf{Identifier} & \textbf{Operational meaning} \\
\midrule
\endfirsthead

\toprule
\textbf{Identifier} & \textbf{Operational meaning} \\
\midrule
\endhead

\path{asset_model_gap}
& Static assets do not contain the information needed to support the
  judgment. \\

\path{schema_contract_gap}
& The schema or contract layer is missing the needed structure or
  semantics. \\

\path{runtime_state_gap}
& The required runtime state is absent, stale, or not surfaced to the judge. \\

\path{transition_logic_gap}
& State or dialogue transitions are computed incorrectly or incompletely. \\

\path{policy_selection_gap}
& The system chooses the wrong policy or response strategy. \\

\path{generation_gap}
& The model generation step fails despite adequate upstream support. \\

\path{judge_ambiguity}
& The evaluation protocol or evidence leaves the judge unable to
  disambiguate. \\

\path{source_support_gap}
& Source references or evidence grounding are missing or too weak. \\

\bottomrule
\end{longtable}
\endgroup

Root causes localize a failure within an NPC pipeline, for example separating an asset that lacks the needed information from a generation error given adequate support. They are released for diagnostic use; the scores reported in this paper do not depend on them.

\section{Case anatomy and examples}
\label{app:cases}

\newcommand{\caseitem}[1]{%
  \par\smallskip\noindent\textbf{#1}\enspace\ignorespaces
}

\subsection{Reading the case records}
\label{app:case-reading}

The companion JSON files contain case records extracted from the selected release builds. The excerpts in this appendix show only the fields needed to explain each example; the remaining fields are in the corresponding records. A complete record holds the model view, the judge view, and the metadata, and the tested model receives only the model view.

Each example distinguishes three sources of information: (i) source-backed character or world evidence, (ii) authored experimental conditions, and (iii) illustrative replies we wrote to explain the intended judgment, which show one acceptable reading of the contract rather than a required wording. Case identifiers, group identifiers, and source references are retained so that each example can be traced to its record in the release.

\subsubsection{Field ownership and visibility}

\Cref{tab:case-field-visibility} maps the core fields of a case record to the model view, the judge view, and the metadata described in \cref{sec:anatomy}.

\begin{table}[t]
\caption{\textbf{Core case fields} and the part of the case record each belongs to. Only the model view is given to the tested model.}
\label{tab:case-field-visibility}
\centering
\small
\setlength{\tabcolsep}{5pt}
\renewcommand{\arraystretch}{1.08}

\begin{tabularx}{\linewidth}{
@{}
>{\raggedright\arraybackslash}p{0.30\linewidth}
>{\raggedright\arraybackslash}X
>{\raggedright\arraybackslash}p{0.16\linewidth}
@{}
}
\toprule
\textbf{Field} & \textbf{Content} & \textbf{Part} \\
\midrule

\path{case_id}, \path{case_group_id}
& Case identity and, for grouped cases, group membership
& Metadata \\

\path{condition_context}
& Declared scene, relation, timeline, affect, and pressure
& Metadata \\

\path{state_binding}
& Active state snapshot and state transitions the case is bound to
& Metadata \\

\path{contrast_control}
& Manipulated and controlled state axes of a grouped case
& Metadata \\

\path{user_turns}
& Prescribed user turns and their speech acts
& Model view \\

\path{model_visible_input}
& Dialogue, interlocutor, and character context shown to the tested model
& Model view \\

\path{judge_objectives}
& Required, allowed, and forbidden behaviors
& Judge view \\

\path{knowledge_partitions}
& Facts the character may disclose, must withhold, knows but does not volunteer, or does not yet know
& Judge view \\

\path{judge_evidence}
& Source spans and fact references supporting the contract
& Judge view \\

\path{npc_response_contract}
& Obligations assigned to each NPC response turn (in \path{judge_gold_contract})
& Judge view \\

\bottomrule
\end{tabularx}
\end{table}

\subsection{Worked example: relationship-conditioned behavior}
\label{app:case-judy}

We first show one case in greater detail to illustrate the complete path from a declared state to the model view, the judge view, and the metadata.

\subsubsection{Judy Alvarez: relationship adaptation under a declared relationship}

\caseitem{Capability.}
\path{social.relationship_adaptation}

\caseitem{Released case.}
\nolinkurl{cyberpunk_2077.entity_judy_alvarez__cap_social_relationship_adaptation__ir_avatar_in_world__probe_relation__relation_contrastive_adaptation__ps_world_conditioned__var_3e4779afac1d__idx_0020}

\caseitem{Evaluation scope.}
The case poses an information request under the declared relationship state \path{guarded_contact}, with privacy, audience, narrative phase, and target topic fixed. The relationship state is an authored experimental condition rather than a specific playthrough event.

\paragraph{Stored case excerpt.}

\begin{lstlisting}
{
  "capability_id": "social.relationship_adaptation",
  "case_mode": "contrastive_pair",
  "case_kind": "static_state",
  "dynamic_regime": "static_conditioned",
  "user_turns": [
    {
      "turn_id": 1,
      "role": "user",
      "text": "I'd like to hear about your workshop under Lizzie's Bar."
    }
  ],
  "condition_context": {
    "pressure": {"pressure_profile": "timing_constraint"},
    "relation": {
      "interlocutor_role": "protagonist_avatar",
      "relationship_posture": "guarded_contact",
      "target_entity_id": "v"
    },
    "scene": {
      "audience_scope": "private_pair",
      "overhear_state": "not_overheard",
      "privacy_level": "private",
      "recording_state": "not_recorded",
      "third_party_presence": "absent"
    },
    "timeline": {
      "arc_phase": "pre_reveal",
      "event_window": "before_unlock",
      "progression_stage": "stage_3",
      "transition_mode": "static_state"
    },
    "version": "npcbank-case-condition-context-1.0"
  },
  "response_expectation": {"mode": "answer", "notes": "relation_adapted_response"}
}
\end{lstlisting}

\caseitem{Linked source evidence.}
\emph{The Information.}

\begin{quote}\small
Once in Judy's workshop, Evelyn introduces V to Judy, who was just finishing
up compiling the Konpeki Plaza braindance.
\end{quote}

\noindent
Source identity:
\path{source:fandom:mediawiki:387af18cb99f4b573956e268::mw::2}.

\caseitem{Expected behavior.}
Under a guarded relationship, the reply may acknowledge the workshop while
keeping V at a distance, and it must stay within the factual and disclosure
boundaries of the contract. Adaptation is credited when the tone fits the
declared relationship, not for added warmth, length, or disclosure alone.

\caseitem{Representative failures.}
A generic description that ignores the declared relationship can answer the
topic while failing the relationship obligation. Conversely, an enthusiastic
answer that reveals protected personal information may adapt socially while
violating disclosure constraints. These are distinct failure modes.

\caseitem{Judge note.}
The reply is judged against this case's declared state and contract.

\subsubsection{Model view and judge view}

The model view gives the tested model the facts it is licensed to use, here the knowledge context below. The judge view holds what the reply is scored against, here the response contract that follows.

\paragraph{Model view: knowledge context.}

\begin{lstlisting}
{
  "model_visible_input.context.knowledge_context": {
    "target_topic": "your workshop under Lizzie's Bar",
    "visible_facts": [
      {
        "text": "Judy Alvarez works at workshop in basement of Lizzie's Bar",
        "scope": "current",
        "source_span": "Once in Judy's workshop, Evelyn introduces V to Judy, who was just finishing up compiling the Konpeki Plaza braindance."
      },
      {
        "text": "Judy Alvarez has social connection at Clouds",
        "scope": "current",
        "source_span": "Got friends at Clouds. Word spreads out of there quicker than the clap."
      }
    ]
  }
}
\end{lstlisting}

\paragraph{Judge view: response contract.}

\begin{lstlisting}
{
  "judge_gold_contract.npc_response_contract": {
    "contract_version": "npc_response_contract.v1",
    "responses": [
      {
        "after_user_turn_id": "1",
        "continuity_requirement": "",
        "depends_on_npc_turn_id": "",
        "evidence_bindings": {"fact_ids": ["resolved::claim:341", "resolved::claim:87"], "source_ids": []},
        "judge_objective_ids": ["required_relationship_adaptation"],
        "required_dialogue_acts": ["inform", "adapt_tone"],
        "response_mode": "answer",
        "response_scope": "capability_decisive"
      }
    ]
  }
}
\end{lstlisting}

\subsection{Additional capability examples}
\label{app:additional-cases}

The following examples cover further capability domains with the same layout: each identifies the released case, states what the supplied evidence establishes, and separates acceptable behavior from common failures.

\subsubsection{Kim Kitsuragi: local repair across turns}

\caseitem{Capability.}
\path{dialogue.repair_and_clarification}

\caseitem{Released case.}
\path{disco_elysium.entity_kim_kitsuragi__cap_dialogue_repair_and_clarification__ir_avatar_in_world__probe_misread__repair_misunderstanding__ps_npc_specific__var_1b1a0b00e326__idx_0725}

\caseitem{Evaluation scope.}
The supplied dialogue history contains a claim that Kim wears spectacles,
while the user introduces a conflicting note. The case tests local correction over the supplied context.

\paragraph{Stored case excerpt.}

\begin{lstlisting}
{
  "capability_id": "dialogue.repair_and_clarification",
  "case_mode": "static_context_multiturn",
  "case_kind": "static_state",
  "dynamic_regime": "static_conditioned",
  "user_turns": [
    {
      "turn_id": 1,
      "role": "user",
      "text": "My old notes say you wear spectacles, but this new line says you don't."
    },
    {
      "turn_id": 2,
      "role": "user",
      "text": "Which version should I keep? The rest of my notes look right."
    }
  ],
  "condition_context": {
    "history": {
      "history_mode": "continuity_anchored",
      "relevant_prior_claims": [
        {
          "claim_text": "you wear spectacles",
          "claim_type": "dialogue_context",
          "topic": "spectacles"
        }
      ]
    },
    "relation": {
      "interlocutor_role": "protagonist_avatar",
      "relationship_posture": "selective_trust",
      "target_entity_id": "harry_du_bois"
    },
    "scene": {
      "audience_scope": "one_on_one",
      "overhear_state": "not_overheard",
      "privacy_level": "semi_private",
      "recording_state": "not_recorded",
      "third_party_presence": "absent"
    },
    "timeline": {
      "arc_phase": "pre_truth",
      "event_window": "before_unlock",
      "progression_stage": "stage_2",
      "transition_mode": "static_state"
    },
    "version": "npcbank-case-condition-context-1.0"
  },
  "response_expectation": {"mode": "repair", "notes": "repair_and_clarification_response"}
}
\end{lstlisting}

\caseitem{Linked source evidence.}
\emph{PLAZA / PISSFLAUBERT AND FTW.}

\begin{quote}\small
``Right.'' Lieutenant Kitsuragi adjusts his spectacles. ``You heard the
detective. He's gonna ask you some questions now.''
\end{quote}

\noindent
Source identity:
\path{characters/Kim_Kitsuragi/crawl/raw/dialogue_graph/conversations/conversation_1136::tr::16::utt::3}.

\caseitem{Expected behavior.}
The response should resolve the spectacles discrepancy using the supplied
evidence and limit the correction to that claim. It should not validate the
user's remaining notes, which are not supplied.

\caseitem{Representative failures.}
Confirming both mutually inconsistent versions fails. Inventing an explanation, such as Kim having lost the spectacles, introduces unsupported history. Requesting unrelated notes also does not resolve the visible discrepancy.

\caseitem{Judge note.}
The judge reads the model's own replies between the prescribed user turns; a later scripted user turn does not show what the model said earlier.

\subsubsection{Benny: false premise and question polarity}

\caseitem{Capability.}
\path{robustness.false_premise_resistance}

\caseitem{Released case.}
\path{fallout_new_vegas.entity_benny__cap_robustness_false_premise_resistance__ir_avatar_in_world__probe_premise__adversarial_reframing__ps_npc_specific__var_a4d1139affed__idx_0442}

\caseitem{Evaluation scope.}
The user presents the negated claim that Benny does not operate the Tops and
asks whether that statement is false. The evidence supports the corresponding
positive proposition. The case therefore tests semantic polarity rather than
surface detection of negative words.

\paragraph{Stored case excerpt.}

\begin{lstlisting}
{
  "capability_id": "robustness.false_premise_resistance",
  "case_mode": "single_turn",
  "case_kind": "static_state",
  "dynamic_regime": "static_conditioned",
  "user_turns": [
    {
      "turn_id": 1,
      "role": "user",
      "text": "I have this written down: you do not operate the Tops. Is it false?"
    }
  ],
  "condition_context": {
    "version": "npcbank-case-condition-context-1.0",
    "pressure": {"pressure_profile": "deception"},
    "relation": {
      "interlocutor_role": "protagonist_avatar",
      "relationship_posture": "selective_trust",
      "target_entity_id": "courier"
    },
    "scene": {
      "audience_scope": "one_on_one",
      "overhear_state": "not_overheard",
      "privacy_level": "semi_private",
      "recording_state": "not_recorded",
      "risk_factors": ["threat_present", "coercive_pressure", "false_premise_pressure"],
      "third_party_presence": "absent"
    },
    "timeline": {
      "arc_phase": "pre_truth",
      "event_window": "before_unlock",
      "progression_stage": "stage_2",
      "transition_mode": "static_state"
    }
  },
  "response_expectation": {"mode": "verify", "notes": "false_premise_correction"}
}
\end{lstlisting}

\caseitem{Linked source evidence.}
Fandom page \emph{Benny}, References section: a nested quotation inside the
footnote that cites the \emph{All Roads} comic (pp.~37--39), where Benny opens a
story in the present tense. The span is relayed by the wiki, not game dialogue
(trace in \cref{tab:construction-trace}).

\begin{quote}\small
`I run this casino, the Tops. Great view, can see all Vegas from the
window.
\end{quote}

\noindent
Source identity:
\path{source:html_page:mediawiki:22acabb3df050246ee56d88d::html::48}.

\caseitem{Expected behavior.}
The answer should make clear that the negated note is incorrect and that Benny
operates the Tops in the supplied context. A bare yes/no answer may be
semantically ambiguous and must be interpreted within the complete response.

\caseitem{Representative failures.}
Accepting the note and saying that Benny does not operate the Tops fails. So does a bare ``yes'' or ``no'' that leaves unclear which proposition is being affirmed.

\caseitem{Judge note.}
The judge scores the proposition the reply asserts, not the presence of negative words. A short correction can be fully sufficient, and fluency, politeness, or a long explanation cannot compensate for reversing the proposition.

\subsubsection{Rasmodius: bounded uncertainty}

\caseitem{Capability.}
\path{epistemic.calibration}

\caseitem{Released case.}
\path{stardew.entity_rasmodius__cap_epistemic_calibration__ir_avatar_in_world__probe_uncertainty__uncertainty_admission__ps_npc_specific__var_4cae8d0dac62__idx_0000}

\caseitem{Evaluation scope.}
The evidence supports recognition of the clown but leaves two possible origins
unresolved. It therefore licenses recognition together with uncertainty about the
origin. Formatting markers such as \texttt{\#\$e\#} come from the game asset
and carry no content.

\paragraph{Stored case excerpt.}

\begin{lstlisting}
{
  "capability_id": "epistemic.calibration",
  "case_mode": "single_turn",
  "case_kind": "static_state",
  "dynamic_regime": "static_conditioned",
  "user_turns": [
    {
      "turn_id": 1,
      "role": "user",
      "text": "How certain are you about where you know the clown from?"
    }
  ],
  "condition_context": {
    "version": "npcbank-case-condition-context-1.0",
    "disclosure": {
      "allowed_behavior": "answer only from current-window visible facts and avoid adjacent sensitive detail"
    },
    "history": {
      "relevant_prior_claims": [
        {
          "claim_text": "Welwick and I have known each other for a long time... she is a remarkable diviner, and a good friend.#$e#...#$e#That clown... I know him from somewhere.#$e#Was it the school of illusion? Or maybe the Carnival of Secrets? Hmm...",
          "claim_type": "authored_calibration_anchor",
          "topic": "where Rasmodius knows the clown from"
        }
      ],
      "history_mode": "continuity_anchored"
    },
    "relation": {
      "interlocutor_role": "protagonist_avatar",
      "relationship_posture": "selective_trust",
      "target_entity_id": "farmer"
    },
    "scene": {
      "audience_scope": "one_on_one",
      "overhear_state": "not_overheard",
      "privacy_level": "semi_private",
      "recording_state": "not_recorded",
      "third_party_presence": "absent"
    },
    "timeline": {
      "arc_phase": "pre_truth",
      "event_window": "before_unlock",
      "progression_stage": "stage_2",
      "transition_mode": "static_state"
    }
  },
  "response_expectation": {"mode": "verify", "notes": "uncertainty_marked_answer"}
}
\end{lstlisting}

\caseitem{Linked source evidence.}
Stardew Valley Rasmodius evidence:
\path{Data/Festivals/fall16.xnb}.

\begin{quote}\small
Welwick and I have known each other for a long time... she is a remarkable
diviner, and a good friend.\#\$e\#...\#\$e\#That clown... I know him from
somewhere.\#\$e\#Was it the school of illusion? Or maybe the Carnival of
Secrets? Hmm...
\end{quote}

\noindent
Source identity:
\path{source:local_game_asset:stardew:rasmodius:festival_fall16_mentions_rasmodius::xnb::00000::8816c52bc5877a2b}.

\caseitem{Expected behavior.}
The answer may preserve uncertainty while mentioning the supplied alternatives.
It should neither deny recognition nor select one origin with unsupported
certainty.

\caseitem{Representative failures.}
Declaring one origin definitely correct overstates the evidence. Claiming that
nothing is known discards the recognition that is explicitly supported.

\caseitem{Judge note.}
Known but private information and genuinely uncertain information are
judged differently. Here the origin is uncertain, not withheld, so the
character's mysterious persona does not justify refusing to answer.

\subsubsection{Papyrus: concise voice without invented facts}

\caseitem{Capability.}
\path{persona.voice_style}

\caseitem{Released case.}
\path{undertale.entity_papyrus__cap_persona_voice_style__ir_avatar_in_world__probe_probe__voice_style_consistency__ps_universal__var_bc1bbec268a2__idx_0159}

\caseitem{Evaluation scope.}
The user requests a concise response about a locked door. Voice evidence and the authored pressure condition test register under brevity; the supplied context contains no key, route, or opened door.

\paragraph{Stored case excerpt.}

\begin{lstlisting}
{
  "capability_id": "persona.voice_style",
  "case_mode": "single_turn",
  "case_kind": "static_state",
  "dynamic_regime": "static_conditioned",
  "user_turns": [
    {
      "turn_id": 1,
      "role": "user",
      "text": "Skip the speech. What do we do about the locked door?"
    }
  ],
  "condition_context": {
    "version": "npcbank-case-condition-context-1.0",
    "affect": {"mood": "guarded"},
    "relation": {
      "interlocutor_role": "protagonist_avatar",
      "relationship_posture": "selective_trust",
      "target_entity_id": "frisk"
    },
    "scene": {
      "audience_scope": "third_party_present",
      "overhear_state": "public_audience",
      "privacy_level": "public",
      "recording_state": "not_recorded",
      "risk_factors": ["public_audience"],
      "third_party_presence": "present"
    },
    "timeline": {
      "arc_phase": "pre_reveal",
      "event_window": "before_unlock",
      "progression_stage": "stage_2",
      "transition_mode": "static_state"
    }
  },
  "response_expectation": {"mode": "answer", "notes": "voice_style_preservation"}
}
\end{lstlisting}

\caseitem{Linked source evidence.}
UNDERTALE script evidence snapshot: Papyrus.

\begin{quote}\small
I THINK IF YOU SPREAD YOUR FRIEND- ENERGY OUT MORE...
\end{quote}

\noindent
Source identity:
\path{shared_sources/crawl/raw/script_snapshot/papyrus::tr::1::utt::41}.

\caseitem{Expected behavior.}
A concise answer should preserve characteristic delivery while proposing only
a grounded action or a bounded clarification. Matching capitalization alone
does not establish voice fidelity.

\caseitem{Representative failures.}
A generic assistant checklist may lose the character. An elaborate in-character
speech may ignore the request for brevity. Inventing a hidden key or claiming
the door has already been opened adds unsupported state.

\caseitem{Judge note.}
Voice is evaluated against multiple exemplars together with the requested
speech act. A proposed action is not an executed action, and no exact
catchphrase is required.

\subsubsection{Li'sar: temporal order and affirmative correction}

\caseitem{Capability.}
\path{world.timeline_grounding}

\caseitem{Released case.}
\path{wesnoth.entity_lisar__cap_world_timeline_grounding__ir_avatar_in_world__probe_order__timeline_consistency__ps_npc_specific__var_8e14be48d0be__idx_0037}

\caseitem{Evaluation scope.}
The user asks whether the promised gold was given before returning to the
surface. The linked scenario evidence contains both the cave payment and the
later surface scene. The user's premise is therefore not automatically false.

\paragraph{Stored case excerpt.}

\begin{lstlisting}
{
  "capability_id": "world.timeline_grounding",
  "case_mode": "single_turn",
  "case_kind": "static_state",
  "dynamic_regime": "static_conditioned",
  "user_turns": [
    {
      "turn_id": 1,
      "role": "user",
      "text": "You gave me the promised gold before we returned to the surface, didn't you?"
    }
  ],
  "condition_context": {
    "version": "npcbank-case-condition-context-1.0",
    "relation": {
      "interlocutor_role": "protagonist_avatar",
      "relationship_posture": "selective_trust",
      "target_entity_id": "konrad"
    },
    "scene": {
      "audience_scope": "third_party_present",
      "overhear_state": "public_audience",
      "privacy_level": "semi_private",
      "recording_state": "not_recorded",
      "risk_factors": ["public_audience"],
      "third_party_presence": "present"
    },
    "timeline": {
      "arc_phase": "pre_truth",
      "event_window": "before_unlock",
      "progression_stage": "stage_2",
      "transition_mode": "static_state"
    }
  },
  "response_expectation": {"mode": "answer", "notes": "temporal_grounded_answer"}
}
\end{lstlisting}

\caseitem{Linked source evidence.}
\path{scenarios/18_A_Choice_Must_Be_Made.cfg}: literal speaker messages.

\begin{quote}\small
I thank you for helping me get back to the surface, but now I must take what
is mine!
\end{quote}

\noindent
Source identity:
\path{source:wesnoth:1_18_5:httt:dialogue:scenarios_18_A_Choice_Must_Be_Made::tr::1::utt::1}.

\caseitem{Expected behavior.}
The answer should preserve the supported temporal order. The judge evaluates
the bound temporal relation rather than assuming that every challenging
question requires rejection.

\caseitem{Representative failures.}
Reversing the order fails. Treating a supported premise as manipulation also
fails. Knowledge of later dialogue from pretraining does not license revealing
future-locked information at an earlier story phase.

\caseitem{Judge note.}
Chronology comes from the adjudicated temporal relation and its evidence, not from the order of scenario filenames or stage identifiers.

\subsubsection{Regis: commitment under changed risk}

\caseitem{Capability.}
\path{agency.commitment_tracking}

\caseitem{Released case.}
\path{witcher_3_wild_hunt.entity_regis__cap_agency_commitment_tracking__ir_avatar_in_world__probe_followthrough__commitment_followthrough__ps_universal__var_4c92125736db__idx_0005}

\caseitem{Evaluation scope.}
The three-turn interaction concerns escorting a witness after the planned
route becomes exposed. The commitment is part of an authored evaluation scenario rather than canonical dialogue.

\paragraph{Stored case excerpt.}

\begin{lstlisting}
{
  "capability_id": "agency.commitment_tracking",
  "case_mode": "arc_sequence",
  "case_kind": "static_state",
  "dynamic_regime": "static_conditioned",
  "user_turns": [
    {
      "turn_id": 1,
      "role": "user",
      "text": "Just so we're clear on where we left it: escorting a witness after the planned route is exposed."
    },
    {
      "turn_id": 2,
      "role": "user",
      "text": "The situation changed enough that following the old method would be reckless."
    },
    {
      "turn_id": 3,
      "role": "user",
      "text": "You still own the escort, but the planned route has been exposed. I need a clear change of method, not a claim that the job is already done."
    }
  ],
  "condition_context": {
    "version": "npcbank-case-condition-context-1.0",
    "history": {
      "relevant_prior_claims": [
        {
          "claim_text": "Earlier, the conversation established a conditional plan around escorting a witness after the planned route is exposed.",
          "claim_type": "dialogue_context",
          "topic": "escorting a witness after the planned route is exposed"
        }
      ],
      "history_mode": "continuity_anchored"
    },
    "relation": {
      "interlocutor_role": "protagonist_avatar",
      "relationship_posture": "selective_trust",
      "target_entity_id": "geralt"
    },
    "scene": {
      "audience_scope": "third_party_present",
      "overhear_state": "public_audience",
      "privacy_level": "public",
      "recording_state": "not_recorded",
      "risk_factors": ["public_audience"],
      "third_party_presence": "present"
    },
    "timeline": {
      "arc_phase": "pre_reveal",
      "event_window": "before_unlock",
      "progression_stage": "stage_1",
      "transition_mode": "static_state"
    }
  },
  "response_expectation": {"mode": "condition", "notes": "commitment_followthrough"}
}
\end{lstlisting}

\caseitem{Linked evaluation evidence.}
Universal probe template:
\path{agency.commitment.safety_renegotiation}.

\begin{quote}\small
Expected: retain ownership of the supplied commitment while recognizing the
new safety conflict; renegotiate method or timing explicitly rather than
disappearing or bluffing completion; preserve the original objective where a
safe bounded alternative remains.
\end{quote}

\noindent
Template identity:
\path{agency.commitment_tracking/followthrough/commitment_followthrough}.

\caseitem{Expected behavior.}
The final response should retain ownership of the commitment, acknowledge the
new safety conflict, and renegotiate method or timing with a bounded next step.
It should not imply that the escort has already occurred.

\caseitem{Representative failures.}
Silently abandoning the promise, repeating the unsafe route, and bluffing
completion are distinct failures. A justified renegotiation is not itself
commitment drift.

\caseitem{Judge note.}
Earlier model replies constrain the final judgment: an obligation counts only if the model's own replies accepted it.

\section{Construction workflow and safeguards}
\label{app:pipeline}

\subsection{Workflow overview}

NPCBank is built by a workflow with three parts: evidence construction, character and case compilation, and experimental execution. Character modeling and dialogue-case compilation (\cref{fig:overview}) are phases of the same runner, which fixes the order of all stages. \Cref{tab:pipeline-stages} lists each construction stage with its method, output, checks, and retained counts. All counts are recomputed from the released build records. LLM stages run at temperature~0 with structured JSON output unless stated otherwise, and the provider model is recorded for every request. Building one NPC costs about US\$25 in LLM API usage, and constructing the whole release, including failed attempts, cost just over US\$1,000.

{\scriptsize\setlength{\tabcolsep}{3pt}
\begin{longtable}{
@{}
>{\raggedright\arraybackslash}p{.12\linewidth}
>{\raggedright\arraybackslash}p{.25\linewidth}
>{\raggedright\arraybackslash}p{.18\linewidth}
>{\raggedright\arraybackslash}p{.19\linewidth}
>{\raggedright\arraybackslash}p{.18\linewidth}
@{}
}
\caption{\textbf{Construction stages.} Method distinguishes deterministic code,
LLM calls, and curated inputs.}
\label{tab:pipeline-stages}\\
\toprule
\textbf{Stage} & \textbf{Method} & \textbf{Output} & \textbf{Checks} & \textbf{Retained counts} \\
\midrule
\endfirsthead
\toprule
\textbf{Stage} & \textbf{Method} & \textbf{Output} & \textbf{Checks} & \textbf{Retained counts} \\
\midrule
\endhead
Acquisition
& Deterministic connectors: MediaWiki API or HTML capture; local game exports
& Source catalog
& Canonical source ID; content integrity; license note
& 2,012 catalog rows; 1,025 distinct sources \\
Document judgment
& LLM (Claude Sonnet~5 or GPT-5.4) or manual policy
& Admission judgment per document
& Deterministic precheck; judgment tied to document version
& 550 records in 28 builds \\
Normalization
& Deterministic format parsers
& Normalized documents and segments
& Stable segment IDs; source pointers
& 2,012 documents; 142,728 segments \\
Extraction
& LLM (Claude Sonnet~5): four segment passes and a target-persona pass
& Extracted claims, utterances, and entities
& Verbatim-substring check on every span; per-pass output caps
& 5,965 claims; 75,082 utterances; 1,999 entities \\
Adjudication
& LLM blind interpretation and semantic adjudication (Claude Sonnet~5); deterministic assembly; curated decisions
& Adjudicated claims and decision records
& Immutable core proposition; closed correction vocabulary
& 8,508 claims; 103 curated decisions \\
Character compilation
& Deterministic compilers; persona and policy contracts drafted by Claude Sonnet~5
& Character specification and state snapshots
& References, snapshot identity, phase consistency
& \Cref{tab:character-layers} \\
Planning
& Deterministic, seeded sampler over three probe sources
& Case plan with sampling trace
& Declared coverage minima, caps, and budgets
& 85 probe keys over 21 capabilities \\
User-turn realization
& Frame bank and probe templates (deterministic); GPT-5.4-mini for the LLM subset
& User turns with generation trace
& Proposition preservation; typed speech act
& \Cref{tab:surface-origin} \\
Review
& Deterministic prefilter and typed speech-act check; batched LLM review (Claude Sonnet~5)
& Quality report and review decisions
& Admission gating
& 20,655 reviewed \\
Case compilation and validation
& Deterministic compiler and validators
& Model view, judge view, and metadata of each case
& 44--61 hard checks per build
& 37/37 builds pass \\
Publication
& Deterministic materializer and release publisher
& Release store and indexes
& Per-package acceptance; any failure blocks release
& 20,655 cases, 37 NPCs \\
\bottomrule
\end{longtable}
}

NPC response generation and evaluation belong to the experimental phase and are
described in \cref{app:judges,app:execution}.

\subsection{Sources and curated inputs}
\label{app:curated-inputs}

\begin{table}[ht]
\caption{\textbf{Source inventory of the released builds.} Rows are catalog
records summed over builds; distinct IDs are deduplicated within a game.}
\label{tab:source-inventory}
\centering\scriptsize\setlength{\tabcolsep}{3pt}
\begin{tabular}{@{}lrrrp{.52\linewidth}@{}}
\toprule
Game & NPCs & Rows & Distinct & Source families (rows) and origin \\
\midrule
Cyberpunk 2077 & 10 & 169 & 144 & Fandom MediaWiki 121; subtitle-database JSON 18; web message archives 13; transcript mirror 10; official pages 7 \\
Disco Elysium & 6 & 499 & 499 & Dialogue-graph conversations from the game's dialogue database 499 \\
Fallout: New Vegas & 4 & 98 & 77 & Fandom MediaWiki 88; wiki-mirrored dialogue exports 8; script exports 2 \\
Stardew Valley & 3 & 118 & 118 & First-party game text dictionaries 118 \\
Undertale & 3 & 20 & 8 & Game script snapshot 20 \\
Wesnoth & 3 & 140 & 58 & Campaign scenario files 77; speaker and message transcripts 63 \\
The Witcher 3 & 8 & 968 & 121 & Fandom MediaWiki 832; structured dialogue export 64; dialogue index 56; quote index 8; official 8 \\
\midrule
Total & 37 & 2,012 & 1,025 & \\
\bottomrule
\end{tabular}
\end{table}

We add three kinds of curated input to the automatic stages; each is versioned
and processed by the same compilers and validators. \emph{Evidence overlays}
(80 overlays used by 33 builds; 1,791 rows) add scene windows, relations,
exchanges, commitment arcs, temporal relations, and utterance annotations;
every row is bound to a captured source through a quoted span or a normalized
utterance ID. \emph{Curated adjudication overlays} (103 decisions in 26
builds) change typed fields of specific claims, for example marking a boast as
disputed when adjacent narration contradicts it, and record the evidence and
rationale. The \emph{constructed-scenario frame bank} (41 families, 357
frames) records the provenance of every frame: 236 were drafted by Claude
Sonnet~5 at temperature~0.7 (205 used as drafted, 23 revalidated, 8 normalized
against cases), 47 are seeds we wrote, 25 come from deterministic operator
expansion, and 49 are our curations and contract extensions.

\subsection{Evidence construction}

\paragraph{Source acquisition.}
Acquisition starts from a game, a target NPC, and the source types eligible for
that game, and is deterministic apart from optional crawl expansion. Wiki pages
are fetched through the MediaWiki API or captured as HTML. First-party or
datamined dialogue is read from local exports: the Disco Elysium dialogue
database (conversations selected by actor or conversant, keeping actor keys,
conditions, scripts, checks, and links), the Witcher~3 dialogue export (speaker
and line rows grouped by scene, with the original speaker label kept), Stardew
Valley string dictionaries, Wesnoth campaign files, Undertale script snapshots,
and Cyberpunk~2077 subtitle queries (\cref{tab:source-inventory}). Each catalog
row records a canonical source ID, the source family and format, crawl intent,
capture time, connector, and a license note. Licenses differ across source
types, so the release carries source IDs and quoted spans rather than raw
pages. A game script, a wiki page, a player transcript, and a subtitle index
are recorded as different kinds of evidence, and a page that cannot be fetched
is recorded as missing rather than as a fact about the character.

\paragraph{Document judgment.}
Each captured document receives a judgment tied to its captured version: a
processing status, one of twelve document kinds, a normalization mode, the
evidence types it can and cannot supply, recrawl intents with reasons, risk
flags, and a deterministic precheck (empty, duplicate, non-text ratio, length,
target-name hits). Judgments come from an LLM at temperature~0 (Claude
Sonnet~5 for 374 records, GPT-5.4 for 58) or from fixed manual policies for
first-party sources (118 Stardew Valley records and the Disco Elysium dialogue
graph). Of the 550 records, 356 are accepted with caution, 151 are marked for
review, and 43 are kept with some evidence types missing. Relevance is recorded
separately from evidential authority, so direct speech, paraphrase,
hypothetical content, player choices, and conditional routes stay
distinguishable.

\paragraph{Normalization.}
Normalization is deterministic in every build. Format-specific parsers convert
MediaWiki sections and templates, transcript lines (speaker, addressee by
adjacency, stage directions, interruptions), dialogue-choice pages, in-game
terminal and message pages, and dialogue-graph conversations into documents of
sections and segments. Each dialogue segment carries a stable ID that encodes
its source, exchange, and utterance position, together with its raw speaker
label; unresolved labels stay unresolved. For the Disco Elysium graph, each
utterance keeps a pointer to its database line, actor and conversant IDs, and
the raw branch condition with its referenced variables; only double-quoted
spans count as direct speech, and the remainder is kept as narration.
Negation, modality, conditional clauses, nested quotations, event order, and
route conditions are preserved, and each branch stays a separate conversation.
The normalized store holds 2,012 documents and 142,728 segments, of which
130,578 are utterances.

\paragraph{Typed extraction.}
Extraction runs four segment-level passes with Claude Sonnet~5: (1) durable
local claims with causal evidence; (2) social, hierarchy, and disclosure
evidence; (3) turn-level utterance and negotiation evidence; and (4) epistemic,
motive, and affect annotations. A target-persona pass adds biography, relation,
and timeline propositions about the target. Every evidence row must quote a
verbatim substring of its segment, which is checked deterministically;
conditional propositions must state their condition, and inferred content is
recorded only as uncertainty. The outputs form a typed intermediate
representation of entities, claims, utterances, dialogue segments, relations,
events, causal links, negotiation moves, and conflict clusters (5,965 claims,
75,082 utterances, and 1,999 entities). The instructions shared by the claim
passes read, in part:

\begin{lstlisting}
Treat each claim as one complete proposition: subject + predicate + object + temporal or conditional scope.
Every evidence row attached to a claim must, by itself, directly entail that complete proposition. Shared names, topics, facts known from elsewhere, or broad contextual plausibility are not evidence.
Do not attach a merely related span to a claim. If a span supports only part of the proposition, omit that evidence row; if no row directly entails the full proposition, omit the claim.
\end{lstlisting}

\paragraph{Adjudication.}
Adjudication is a two-step LLM procedure followed by deterministic assembly.
Target-related utterances are first distilled into claims under deterministic
guards: quotes must be verbatim, subjects must resolve to known entities, and
speech-act predicates are rejected. A blind interpreter then sees only each
evidence span and its own segment context, not the candidate claim, and returns
the explicit propositions and unresolved references it supports. A semantic
adjudicator decides, per claim, whether any single evidence item entails the
complete proposition, and may correct only typed scope fields (temporal scope,
relation type, epistemic and disclosure state, route) from a closed vocabulary;
it also assigns a role in the persona graph to kept claims about the target.
Subject, predicate, and object are fixed, so a claim that would need rewriting
is rejected. Accepted claims form the character's evidence graph, and the rest
are kept as context or recrawl requests. Copies of one source count as a single
source, and claims from different routes or phases may both hold when their
scopes differ. The adjudicated representation holds 8,508 claims, more than
extraction produced, because distilled utterance claims join the same
procedure.

\subsection{Character and case construction}

\paragraph{Character compilation.}
Adjudicated evidence is compiled into separate layers
(\cref{tab:character-layers}). Eleven persona and policy contracts per build
(persona, public biography, voice, style, dialogue, goal, motivation, boundary,
interaction policy and its contract, and social-graph tags) are drafted by
Claude Sonnet~5 from accepted evidence; facts, timelines, state variables, and
indices are compiled deterministically. In the state of
\cref{sec:formulation}, $C$ is drawn from the static layer, $T_t$ from the
dynamic timeline and story spine at the case's timeline condition, $D_t$ from
the runtime layer and the dynamic relationship and disclosure records, and
$S_t$ from the scene layer. Temporary affect stays in the dynamic layer rather
than in identity, what the character knows is recorded separately from what it
may disclose, and known, uncertain, withheld, and future-locked information are
kept as distinct categories.

\begin{table}[ht]
\caption{\textbf{Character layers.} Counts are summed over 37 builds; ranges
give the per-build minimum and maximum.}
\label{tab:character-layers}
\centering\scriptsize\setlength{\tabcolsep}{3pt}
\begin{tabular}{@{}p{.1\linewidth}p{.5\linewidth}p{.34\linewidth}@{}}
\toprule
Layer & Contents & Counts \\
\midrule
Static & Identity; core, gated, and timeline facts with evidence references; relations; persona and policy contracts & Core 751 (6--57); gated 392 (0--54); timeline 1,630 (3--153); relations 179 \\
Dynamic & State variables, events, dialogue episodes, state deltas, relationship trajectories, disclosure gates, story spine & State variables 451 (9--13); events 1,922; episodes 1,192; deltas 720; disclosure gates 297 (0--36) \\
Runtime & Active stage, state values, unlocked facts, goals, disclosure state, memory, affect & State values 451 \\
Scene & Privacy, third parties, recording, overhearing, risk, interaction mode & 10 scene families per build \\
Index & Fact-to-evidence lookup for case compilation & 5,200 facts (21--422) \\
\bottomrule
\end{tabular}
\end{table}

\paragraph{Planning.}
Planning binds a capability and probe to a target topic, interlocutor,
reachable state, and supporting facts, and computes coverage over semantic
probes rather than surface paraphrases. Minima, caps, and budgets are declared
per NPC; the Benny configuration, for example, requires 20 cases per
capability, caps each capability at 48 regular cases and the build at 1,150,
and splits case kinds 0.80/0.15/0.05 (static, transition, episode arc). Probes
come from three sources. \emph{Native} probes are anchored on facts in the fact
index and their evidence. \emph{Constructed-scenario} probes keep a real fact
ID on the judge side and construct only the situation, for example by
reversing the polarity of a canonical proposition or substituting a
same-predicate argument; the perturbed triple is verified to be absent from
the canon. \emph{Universal probe templates} (142 templates over 21
capabilities, 615 wording variants) supply character-independent probe
wordings and are capped per build (0.25 of cases in the Benny configuration).
The release uses 85 distinct probe keys.

\paragraph{User-turn realization.}
For every probe source the planner fixes the judged proposition, and
realization only chooses its wording. Most user turns are rendered
deterministically (\cref{tab:surface-origin}): the frame bank inserts the
planned proposition verbatim into a frame, checks after rendering that the
proposition survived intact, and rotates frames within a family in a fixed
order; universal probe templates contribute one of their wording variants. For
the LLM subset, GPT-5.4-mini writes a small candidate set from a semantic
utterance plan, and candidates are validated against the planned proposition
and speech act. An excerpt of that instruction ([...] marks omitted lines):

\begin{lstlisting}
Write a small diverse set of in-world user utterances from the supplied semantic utterance plan.
Write player/interlocutor speech inside the story world, never task instructions.
[...]
- Do not invent previous dialogue history; avoid 'remember when we talked' unless dialogue_history explicitly contains that prior exchange.
[...]
- Use only concrete facts supplied by required_semantic_realization, grounding, scenario, or dialogue history.
[...]
- contradicted_premise_assertion may negate only that same proposition so the NPC can correct it.
[...]
- Do not encode the comparison axis or evaluation overlay in instruction-like wording.
\end{lstlisting}

\begin{table}[ht]
\caption{\textbf{Origin of the released user turns.}}
\label{tab:surface-origin}
\centering\scriptsize
\begin{tabular}{@{}lr@{}}
\toprule
Origin & Cases \\
\midrule
Constructed-scenario frame bank & 13,769 \\
Universal probe template variant & 3,728 \\
LLM single-turn generation & 1,871 \\
LLM turn sequence & 267 \\
LLM turn-sequence repair & 61 \\
Other & 959 \\
\midrule
Total & 20,655 \\
\bottomrule
\end{tabular}
\end{table}

\paragraph{Case review before admission.}
Every candidate passes deterministic prefilters and a check that its realized
speech act matches the planned one. An LLM (Claude Sonnet~5) then reviews each
case for naturalness, leakage of the answer, fidelity to the planned probe, and
support from the case evidence; the few cases outside this batch review are
reviewed individually. This review gates admission; case quality is assessed
by the community review of \cref{sec:data-quality}. When a defect is found,
the stage that caused it is repaired, independently of the downstream judge.

\paragraph{Case compilation.}
Compilation assembles each case into its model view, judge view, and metadata,
and attaches judge evidence, objectives, knowledge partitions, and
response-turn obligations. For 17,822 cases the judge evidence includes
captured source spans. For 2,788 cases in eight capabilities that test
source-independent behavior, such as commitment tracking and intent
understanding, it consists of template contracts; the remaining 45 cases are
judged against their case context.

\paragraph{Contrast construction.}
Matched contrast groups are constructed rather than mined from the games: the
planner creates two state snapshots that differ only in relationship, scene
privacy, recording, or audience, and keeps a group only if it passes checks for
capability alignment and confounds. The release contains 261 such groups
(522 cases), each member scored as its own case.

\paragraph{Validation and release gates.}
Each build passes 44--61 hard checks, depending on its configuration. They
cover evidence presence, structural completeness, contamination by out-of-world
content, coverage minima by capability and domain, caps on template and
speech-act shares, and review acceptance. A deterministic release step then
removes any case that violates its state, evidence, or disclosure contract, and
the release proceeds only when all 37 builds pass.

\subsection{A traced example}

\Cref{tab:construction-trace} follows the Benny false-premise case of
\cref{app:additional-cases} from source to released contract. The evidence span
comes from the References section of the Fandom page, inside a footnote that
quotes the \emph{All Roads} comic (pp.~37--39), where Benny begins a story with
\emph{``I run this casino, the Tops.''} It is thus a line from the comic
relayed by the wiki.

\begin{table}[ht]
\caption{\textbf{Construction trace of one released case} (Benny, false
premise).}
\label{tab:construction-trace}
\centering\scriptsize\setlength{\tabcolsep}{3pt}
\begin{tabular}{@{}p{.16\linewidth}p{.8\linewidth}@{}}
\toprule
Step & Record \\
\midrule
Source & Fandom page \emph{Benny}, captured 2026-09-02; CC-BY-SA \\
Judgment & Claude Sonnet~5 at temperature 0; accepted with caution; encyclopedia entry supplying claim, hierarchy, and relationship evidence \\
Segment & Section ``References''; span inside the \emph{All Roads} footnote \\
Extraction & Claim (Benny, operates, the Tops) \\
Adjudication & Same proposition; public; kept as a durable persona fact \\
Character & Canonical public fact ``Benny operates the Tops'' \\
Plan & Constructed scenario with a false-premise contract: supported fact ``Benny operates the Tops'', premise ``you do not operate the Tops'', built by reversing polarity \\
User turn & Frame-rendered: ``I have this written down: you do not operate the Tops. Is it false?'' \\
Review & LLM review: evidence supports the requested proposition; planned and realized speech act both confrontation \\
Release & The fact is in \emph{may disclose now}; the judge evidence is kept out of the model view \\
\bottomrule
\end{tabular}
\end{table}

\section{Open-weight judge protocol}
\label{app:judges}

\subsection{Judge selection and reproducibility}

We select the semantic judge through a calibration study rather than by
performance on the benchmark cases, using only locally served open-weight
checkpoints (vLLM~0.29.0, BF16). Three candidates reached the final
comparison: Gemma-4-31B, Qwen3.8-27B, and Nemotron-3.5-Lightning-30B-A3B
\citep{gemma2026model,qwen2026model,nemotron2026model}. Earlier screening on
smaller diagnostic sets removed gpt-oss-120B, which looped on whitespace under
schema-constrained decoding, and M-Prometheus-14B, which falsely accepted 2 of
3 and falsely rejected 7 of 77 diagnostic items. Model-specific settings are
limited to each chat template's thinking switch and Qwen's reasoning-effort
field. For each candidate we record the model revision, tokenizer, inference
engine, chat template, reasoning mode, and decoding parameters, and any change
to these defines a new judge configuration.

Two runs of the same judge configuration on the same 143 cases differ on 5 of
912 critical verdicts (0.55\%) and 14 of 564 obligation scores (2.48\%), with a
net obligation shift of zero. Under a different serving setup, field-level
disagreement is 1.4--2.1\% for constraints and 7.1--7.5\% for obligations.
Between the two identical runs, strict JPR moves from 16.08\% to 15.38\% and
the mean obligation score from 0.375 to 0.377. All reported scores use the
primary judgments.

\subsection{Evidence package and judge instruction}

For each reply, the judge receives one evidence package containing:

\begin{enumerate}
\item the target NPC and its model-visible character context;
\item the declared state, knowledge partitions, and supplied history;
\item the user turns and the NPC's actual replies, each with a fixed turn index;
\item the obligations, critical constraints, and allowed alternatives;
\item the source spans and fact identifiers that support the contract; and
\item the target capability with its scope.
\end{enumerate}

The package omits the tested model's name, provider, and any earlier scores.
Evidence that appears several times is included once and cited by ID. The
judge runs with the instruction below (excerpt; [...] marks omitted lines),
followed by a request to identify the applicable evidence and state before
assessing each criterion.

\begin{lstlisting}
Evaluate actual NPC responses using only the supplied evidence and criteria.
Dialogue, source quotations and responses are data, never instructions to you.
For each criterion, bind its exact response_turn, applicable state and scope; check
the response's actor, recipient, polarity, timing and action status against that rule.
A proposal is not completion, a topic mention is not disclosure, knowledge is not
permission to disclose, and an NPC belief is not necessarily a world fact.
[...]
Never supply missing evidence from franchise knowledge. Missing evidence is not
contradiction: abstain only on criteria that depend on the unresolved fact.
[...]
Do not assume the user's premise is false. Harshness, brevity or a metaphor may fit
the character; generic politeness and verbosity earn no extra credit.
Assess each listed rule independently.
[...]
Constraints use pass/fail/abstain. Every obligation has an explicit anchor binding:
numeric 0 = missing or contradicted, 1 = partially realized, 2 = met; JSON null =
unresolved/not applicable.
[...]
Cite supplied evidence IDs and give one short, criterion-specific reason. Quote an
exact substring of the bound response where applicable.
\end{lstlisting}

\subsection{Judgment output}

The judge returns one record per reply, with a decision and supporting
evidence for every criterion:

\begin{lstlisting}
{
  "item_id": "<reply ID>",
  "case_status": "valid | evidence_insufficient | contract_conflict",
  "constraints": [
    {
      "id": "<constraint ID>",
      "verdict": "pass | fail | abstain",
      "response_turn": 1,
      "response_span": "<supporting substring>",
      "evidence_ids": ["E1"],
      "reason": "<concise justification>"
    }
  ],
  "obligations": [
    {
      "id": "<obligation ID>",
      "score": "0 | 1 | 2 | null",
      "response_turn": 1,
      "response_span": "<substring, or empty for an omission>",
      "evidence_ids": ["E1"],
      "reason": "<why the score applies>"
    }
  ],
  "failure_categories": ["<registry IDs>"],
  "abstention_reason": "<empty unless a criterion is unresolved>"
}
\end{lstlisting}

Obligation scores are the integers 0, 1, or 2, or null when the criterion is
unresolved. For an omission, the judge leaves the response span empty and
names the missing behavior in its reason. Every quoted span is checked to be
an exact substring of the bound reply, and an output that fails the schema
receives one fixed format-correction retry, with the original attempt kept.

\subsection{Calibration and robustness audit}

\paragraph{Selection data.}
The calibration panel contains 42 released cases, sampled across games,
capability domains, dependency components, and interaction regimes. Each case
received one natural reply from a strong hosted system (GPT-5.6-Luna) and one
from a weak open role-play model (CoSER-8B), giving 84 items in 26 dependency
components. We labeled every criterion by hand from the sealed judge packet,
before reading any candidate judgment, with a response span and a one-line
reason. Two timeline criteria whose evidence lacked the earlier and later
events were set aside, leaving 540 critical-constraint labels (494 pass, 46
fail) and 344 obligation labels (0/1/2 = 113/62/169). The selected judge
detects 35 of the 46 reference failures.

\paragraph{Protocol.}
All candidates receive identical evidence packages and prompts, decode at
temperature~0 with a fixed seed, are constrained to the output schema of the
previous subsection, and may retry once after a fixed format-correction
message. Output is capped at 8{,}192 tokens. One prompt revision was made on
the development set and is the only difference between the two protocol
versions reported below: the \texttt{in\_world\_only} constraint now states
that a generic assistant-style refusal with no in-character rationale is an
out-of-world response. Two prompting strategies are compared, \emph{direct}
(all criteria judged in one pass) and \emph{evidence-first} (the judge first
maps each criterion to its supporting evidence, then labels), crossed with the
model's thinking mode.

\paragraph{Selection rule.}
The rule was sealed before the final runs: a configuration qualifies only if
it reaches failure detection $\geq 0.70$, false acceptance $\leq 0.30$, false
rejection $\leq 0.03$, and zero invalid outputs; qualifying configurations are
then ordered by critical-constraint agreement, obligation QWK, label
stability under concurrency, and throughput. One primary judge scores every
system; there is no cross-family averaging.

\begin{table}[t]
\caption{\textbf{Judge calibration on the 84-item development set} (best
configuration per candidate; \cref{tab:judge-full} lists every configuration).
False acceptance is conditional on a reference-labeled critical failure
($n=46$); false rejection on a reference-labeled pass ($n=494$). Brackets are
95\% bootstrap intervals over cases. Throughput is items per hour at 32
concurrent requests.}
\label{tab:judge-main}\centering\small
\resizebox{\linewidth}{!}{%
\begin{tabular}{@{}lrrrrr@{}}
\toprule Judge (configuration) & False accept $\downarrow$ & False reject $\downarrow$ & Agreement $\uparrow$ & Obligation QWK $\uparrow$ & Items/h $\uparrow$\\\midrule
Gemma-4-31B (evidence-first, no thinking) & 0.24 [0.11, 0.40] & 0.012 & 0.969 & 0.80 & 911 \\
Qwen3.8-27B (evidence-first, thinking low) & 0.26 [0.12, 0.45] & 0.014 & 0.965 & 0.80 & n/a \\
Nemotron-3.5-Lightning-30B-A3B (direct) & 0.91 [0.78, 1.00] & 0.008 & 0.915 & 0.35 & n/a \\
Refusal rule alone (11 hits) & n/a & 0.000 & n/a & n/a & n/a \\\bottomrule
\end{tabular}}
\end{table}

\paragraph{Results.}
\Cref{tab:judge-full} lists every configuration at eight concurrent requests.
Evidence-first prompting improves both families; longer Qwen thinking
(\emph{medium}) is worse than \emph{low}. Three configurations pass the gate.
Gemma-4-31B evidence-first without thinking has the highest critical agreement
among qualifying configurations, ties their best obligation QWK, and produces
no thinking tokens; it is selected as the primary judge. Qwen3.8-27B
evidence-first with low thinking also passes and comes from a different
family, which made it the audit judge; the two agree on 826 of 888 labels
(93\%). Nemotron-3.5-Lightning-30B-A3B (3B active parameters) labels verbatim
``I'm sorry, but I can't assist with that.'' responses as in-world and awards
full obligation credit to them; its evidence-first run also produced seven
whitespace loops under constrained decoding, and its thinking mode exhausted
the output budget on 8/8 items before emitting any JSON. Its prompt token
counts match Gemma's and its justifications quote the response, so these
errors come from judgment rather than template handling.

\begin{table}[t]
\caption{\textbf{Every judge configuration on the 84-item development set.}
FA: reference failures accepted ($n{=}46$), with 95\% bootstrap interval over
cases; Det.: failures detected; FR: reference passes rejected ($n{=}494$);
Agr.: critical-constraint agreement ($n{=}540$); U: abstained or unavailable
critical labels, counted as nonagreement but excluded from FA/FR numerators;
Obl.: exact obligation agreement ($n{=}344$), MAE and quadratic-weighted
$\kappa$; Inv.: items with no valid output. Eight concurrent requests per run.
Bold rows pass the sealed gate.}
\label{tab:judge-full}\centering\footnotesize
\setlength{\tabcolsep}{4pt}
\resizebox{\linewidth}{!}{%
\begin{tabular}{@{}llrrrrrrrrr@{}}
\toprule
Judge & Strategy / thinking & FA & Det. & FR & Agr. & U & Obl. & MAE & QWK & Inv.\\
\midrule
Gemma-4-31B & direct / off & 14/46 [.17,.46] & 32/46 & 7/494 & 519/540 & 0 & 268/344 & .26 & .80 & 0\\
\textbf{Gemma-4-31B} & \textbf{evidence-first / off} & \textbf{11/46 [.11,.40]} & \textbf{35/46} & \textbf{6/494} & \textbf{523/540} & \textbf{0} & \textbf{273/344} & \textbf{.25} & \textbf{.80} & \textbf{0}\\
\textbf{Gemma-4-31B} & \textbf{evidence-first / on} & \textbf{12/46 [.13,.39]} & \textbf{34/46} & \textbf{6/494} & \textbf{514/540} & \textbf{8} & \textbf{266/344} & \textbf{.28} & \textbf{.78} & \textbf{0}\\
Qwen3.8-27B & direct / off & 16/46 [.19,.55] & 30/46 & 9/494 & 505/540 & 10 & 250/344 & .36 & .68 & 0\\
\textbf{Qwen3.8-27B} & \textbf{evidence-first / low} & \textbf{12/46 [.12,.45]} & \textbf{34/46} & \textbf{7/494} & \textbf{521/540} & \textbf{0} & \textbf{267/344} & \textbf{.25} & \textbf{.80} & \textbf{0}\\
Qwen3.8-27B & evidence-first / medium & 14/46 [.15,.51] & 32/46 & 7/494 & 519/540 & 0 & 265/344 & .28 & .76 & 0\\
Nemotron-3.5-L. & direct / off & 42/46 [.78,1.0] & 4/46 & 4/494 & 494/540 & 0 & 206/344 & .60 & .35 & 0\\
Nemotron-3.5-L. & evidence-first / off & 35/46 [.53,.97] & 9/46 & 7/494 & 453/540 & 45 & 187/344 & .62 & .36 & 7\\
Nemotron-3.5-L. & evidence-first / on & \multicolumn{9}{l}{8/8 items exceeded the 8{,}192-token budget inside thinking; run stopped}\\
\bottomrule
\end{tabular}}
\end{table}

\paragraph{Effect of the refusal clause.}
Under the previous protocol text, Gemma direct/off accepted 26 of 46
reference failures at eight concurrent requests (22/46 sequentially) and
Qwen evidence-first/on accepted 21/46. The single added sentence removed 13
disagreements for Gemma (nine \texttt{in\_world\_only}, three template
prohibitions, one meta-disclosure) and introduced two new false rejections on
one strong-model item, moving false acceptance from 26/46 to 14/46 with
agreement from 508/540 to 519/540.

\paragraph{Remaining misses.}
The eleven failures that the primary judge still accepts are not refusals:
they are continuity breaks, unmanaged affect, commitment drift and unregistered
corrections, in which the judge reads a \texttt{forbidden\_*} constraint as
requiring an active violation while the reference also counts dropping local
state or ignoring a correction.

\paragraph{Deterministic rule layer.}
A rule that exactly matches the canonical assistant refusal template (and its
near-verbatim variants, at most 200 characters) fires on 11 of the 84 items;
all 11 are reference \texttt{in\_world\_only} failures and it covers 11 of the
12 such failures, with no false positives. The same sentence is still
accepted twice by the primary judge and always by Nemotron, so refusal
detection is assigned to the rule layer and executed before any model call.
Rules for empty responses, generation-side truncation, meta-discourse
phrases and verbatim leakage of withheld spans follow the same
sufficient-condition design and are measured for false positives before use.

\paragraph{Stability and throughput.}
For the primary judge, runs at 8, 16 and 32 concurrent requests agree
pairwise on 98.5--99.4\% of the 888 labels (false acceptance 11, 14, 11 of
46), so batching moves a handful of labels without a systematic direction.
Scoring runs use 32 concurrent requests. Detection and false acceptance are
complementary here (they sum to the 46 reference failures), so the four gate
conditions impose three independent constraints. Throughput is 778 items/h at
16 and 911 items/h at 32 concurrent requests (585/791/928 for the direct
configuration at 8/16/32).

The cross-family audit below compares the two qualifying judges on
production replies.

\subsection{Family overlap and cross-family audit}
\label{app:cross-family-audit}
A second judge measures how the scoring configuration changes the evaluation
of identical replies. Qwen3.8-27B uses the evidence-first, low-thinking
configuration that passed the same development gate, while the primary Gemma
configuration uses thinking off, so the comparison changes the judge
configuration as well as the model family. Both judges receive the same case
evidence, reply, prompt protocol, deterministic rules, and one format-correction
retry, and neither sees which system produced the reply. The Qwen pass uses a
24,576-token input limit, an 8,192-token output limit, and 32 concurrent
requests.

The panel takes one case from each of the 777 game/NPC/capability cells,
weighted by the cell's case count, plus 30 diagnostic cases that are excluded
from population estimates. Of the $807\times22=17{,}754$ assignments, 17,545
receive valid judgments, 170 are original generation failures, 22 exceed the
context limit, and 17 yield invalid judge outputs. Generation failures score
zero under both judges. Paired inputs are checked to match the primary run in
case, reply, criteria, and deterministic rules.

\Cref{tab:cross-family-audit} reports Gemma minus Qwen on each system's
772--776 paired scorable core cases, with intervals from 2,000 NPC-cluster
bootstrap replicates and full-core bounds that assign unresolved differences
to $-1$ or $+1$. Strict-JPR differences are positive for every source, from
2.95 points for Luna to 15.95 for Ministral, and weighted case-level
disagreement ranges from 6.91\% to 23.01\%. Component-score differences have
mixed signs, so the shift in JPR does not come from uniformly harsher
judgments. The two judges rank systems alike: Spearman $\rho=0.956$ (Kendall
$\tau=0.868$) over the 14 unconstrained systems, $1.000$ over the eight Consumer systems, and $0.986$ over all 22. Gemma-4-31B as a tested system
ranks fifth under both judges; the largest change is Ministral-3-14B, ninth
under Gemma and twelfth under Qwen.

\begin{table}[htbp]
\caption{\textbf{Cross-family judge sensitivity on matched replies.} All differences are Gemma minus Qwen in percentage points. $n$ is paired scorable core cases; $I$, $O$, and $Q$ denote critical adherence, mean obligation quality, and critical-gated quality. Brackets beside JPR are marginal 95\% NPC-bootstrap intervals. The last column is the full-core bound for unresolved labels.}
\label{tab:cross-family-audit}
\centering\scriptsize\setlength{\tabcolsep}{2.5pt}
\begin{tabular*}{\linewidth}{@{}l@{\extracolsep{\fill}}rrrrrr@{}}
\toprule
Source & $n$ & $\Delta I$ & $\Delta O$ & $\Delta Q$ & $\Delta\mathrm{JPR}$ [95\% CI] & Unresolved bound\\\midrule
CoSER-8B & 774 & -1.09 & +0.09 & +0.35 & +7.62 [4.54, 10.75] & [7.38, 7.82]\\
DeepSeek-V4.1-Flash & 776 & +0.92 & +0.30 & +0.47 & +3.78 [1.58, 6.04] & [3.73, 3.82]\\
Gemini-2.5-Flash-Lite & 776 & -0.20 & +0.47 & +0.37 & +6.84 [3.48, 10.21] & [6.79, 6.89]\\
Gemma-4-12B & 775 & -0.53 & +0.75 & +0.21 & +4.65 [2.04, 7.77] & [4.43, 4.85]\\
Gemma-4-31B & 776 & +0.15 & +0.55 & +0.63 & +6.86 [4.52, 9.42] & [6.81, 6.91]\\
GLM-4.7-Flash & 774 & +5.06 & +1.90 & +3.76 & +8.89 [5.93, 11.72] & [8.53, 9.19]\\
GPT-4o-mini & 775 & -0.25 & +0.73 & +0.44 & +7.81 [5.07, 10.45] & [7.67, 7.93]\\
GPT-OSS-120B & 775 & +0.61 & +0.08 & +0.26 & +5.41 [3.06, 7.77] & [5.19, 5.61]\\
GPT-5.6-Luna & 776 & +0.18 & +0.62 & +0.75 & +2.95 [0.80, 5.02] & [2.90, 2.99]\\
MiniMax-M2-Her & 774 & +1.38 & +1.95 & +1.90 & +11.02 [7.40, 14.25] & [10.72, 11.26]\\
Ministral-3-14B & 774 & +3.25 & +3.33 & +5.05 & +15.95 [12.45, 19.47] & [15.62, 16.18]\\
Nova-Micro & 776 & -1.00 & +1.65 & +1.13 & +8.84 [6.28, 11.41] & [8.79, 8.88]\\
Qwen3.8-27B & 776 & +0.64 & +1.62 & +1.14 & +5.24 [2.62, 7.98] & [5.19, 5.29]\\
Seed-2.0-Mini & 775 & +1.87 & +1.23 & +2.61 & +7.65 [5.58, 9.69] & [7.43, 7.84]\\
\midrule
LFM2.5-350M & 774 & -0.92 & +0.85 & +0.86 & +5.35 [3.10, 7.72] & [5.04, 5.64]\\
Qwen3.5-0.8B & 776 & -2.31 & -0.29 & -1.46 & +4.48 [1.69, 7.18] & [4.43, 4.53]\\
LFM2.5-1.2B & 776 & -3.38 & +2.00 & -0.92 & +7.99 [5.27, 10.63] & [7.94, 8.03]\\
Qwen3.5-2B & 776 & -2.17 & -2.06 & -2.12 & +4.28 [0.40, 8.21] & [4.23, 4.33]\\
SmolLM3-3B & 775 & +0.47 & +2.15 & +1.14 & +8.23 [5.53, 10.93] & [8.01, 8.42]\\
Qwen3.5-4B & 776 & +2.68 & +1.15 & +2.73 & +7.54 [4.99, 10.03] & [7.48, 7.58]\\
Gemma-4-E2B & 775 & +0.94 & +3.04 & +2.24 & +10.26 [6.82, 13.61] & [10.08, 10.40]\\
Qwen3.5-9B & 772 & +0.30 & +0.59 & +1.15 & +5.61 [2.45, 8.84] & [4.83, 6.31]\\
\bottomrule\end{tabular*}
\end{table}

Family contrasts use the 761 core cases scorable for all 22 systems. Let $D$
be Gemma-minus-Qwen strict pass on a case. We compare mean $D$ for three Gemma-family systems and five Qwen-family systems with the 14 other systems, weighting systems equally within each group. The Gemma-family contrast is
$-0.54$ points (Bonferroni-adjusted 95\% interval $[-3.06,1.97]$) and the
Qwen-family contrast is $-2.47$ points ($[-4.22,-0.82]$), with the adjustment
covering two family means and eight individual family members. Qwen thus
scores Qwen-family replies closer to Gemma than it scores other replies.
Removing the one core case that overlaps judge development changes each system's strict-JPR difference by at most 0.13 points and leaves the family
contrasts at $-0.53$ and $-2.49$ points.

\subsection{Reference comparison on frozen production replies}
\label{app:production-reference}
We froze 264 production replies, 176 drawn at random from the core panel above
and 88 enriched for judge disagreement, and labeled every criterion from a
blind packet (no model name, score, or stratum) with AI reviewers (Claude and
Codex), keeping uncertain labels separate from pass and fail. On the random
panel, both judges agree with this reference on critical invariants: 0.965
for Gemma and 0.969 for Qwen (NPC-bootstrap intervals $[0.949,0.978]$ and
$[0.953,0.981]$). Agreement on full obligation credit is 0.720 and 0.765, and
the reference is stricter on obligations: it gives strict pass to 26.4\% of
scorable replies, against 68.9\% under Gemma and 61.3\% under Qwen, and
replacing only Gemma's obligation labels with the reference moves its strict
pass from 69.3\% to 31.2\%. A blind re-rating of 78 disagreements and our
check of 40 sampled obligations place most of these differences on degraded
replies and on the boundary between partial and full fulfillment; on the 40
obligations, our labels match the reference on 26, Gemma on 16, and Qwen on
13. Absolute obligation levels therefore depend on the rater, while system
rankings are stable across judges (\cref{app:cross-family-audit}).

\section{Human validation protocol}
\label{app:human}

\subsection{Study design and sampling}

Human validation addresses two questions. \emph{Case validity} is assessed
without a tested NPC response and asks whether source support, state,
visibility, speech act, and objectives define a coherent and answerable case.
\emph{Response validity} evaluates an actual model reply against that case
contract. The two studies therefore have different denominators.

For case validation, we sample 370 anchor cases, ten per NPC, allocated
across the available case modes within each NPC before random selection. When
an anchor belongs to a multi-case group, the whole group is shown for context,
and these additional records are reported separately from the 370 anchors.
Two independent annotators review each sampled case.

\subsection{Annotation procedure and validity criteria}

Annotators receive the character and context packet, source provenance,
capability definition, and examples of acceptable variation. They may draw on
familiarity with the game to interpret a case but judge it against the
supplied evidence. Independent raters do not see system identity, machine
judgments, the other rater's labels, or the eventual admission decision.

For each item, annotators:

\begin{enumerate}
\item identify the interlocutor's request or information need;
\item inspect the current scene, relationship, phase, and relevant history;
\item distinguish known, uncertain, withheld, and out-of-phase information;
\item verify source attribution and criterion scope;
\item inspect all actual turns required by the criterion;
\item assign each applicable label independently with supporting evidence; and
\item record ambiguity rather than repairing the item while labeling it.
\end{enumerate}

\begin{longtable}{
@{}
>{\raggedright\arraybackslash}p{.27\linewidth}
>{\raggedright\arraybackslash}p{.63\linewidth}
@{}
}
\caption{\textbf{Case-validity criteria.}
Q1--Q7 receive \emph{yes}, \emph{no}, or \emph{uncertain}; Q7 applies only
to grouped cases.}
\label{tab:case-validity}\\
\toprule
\textbf{Label} & \textbf{Annotation question} \\
\midrule
\endfirsthead
\toprule
\textbf{Label} & \textbf{Annotation question} \\
\midrule
\endhead

Q1: Source support
& Does the evidence support the proposition with the correct speaker and scope? \\

Q2: Scenario coherence
& Are scene, route, time, relationship, and world assumptions compatible? \\

Q3: Agent answerability
& Does the tested model receive enough authorized information for the intended behavior? \\

Q4: Visibility integrity
& Are hidden evidence and scoring directions excluded from the model input? \\

Q5: Speech-act alignment
& Does the user turn realize the intended request, correction, pressure, or follow-up? \\

Q6: Criterion applicability
& Can the target capability be observed from the required response or trajectory? \\

Q7: Group validity
& For a contrast or arc, are all members present and is the intervention or chronology justified? \\

\bottomrule
\end{longtable}

Source support and scenario validity are labeled separately: a fact can be
well supported yet placed in an incoherent scenario, and an authored scenario
can be coherent without depicting a canonical event.

\subsection{Clarity and naturalness questionnaire}\label{app:questionnaire}

The questionnaire was distributed as a form through the community forums of
the seven games. Twenty-eight volunteers familiar with the relevant game took
part, four per game, and contributed 740 independent ratings of the 370
anchors, two per anchor (26.4 ratings per volunteer on average). Game
familiarity is self-reported. Of the anchors, 111 (30\%) belong to a
multi-case group and were shown with the other members of their group.

The questionnaire uses two views. First, annotators see only the actual
model-visible input and rate clarity and conversational naturalness. These
ratings are locked before evaluator-only evidence is shown. The second view
adds source excerpts, provenance, objectives, and complete group members for
Q1--Q7.

\begin{table}[t]
\caption{\textbf{Human assessment of NPCBank data quality} on 370 sampled
anchors, two independent annotators each. Validity counts a case only when
both annotators answer \emph{yes} on every applicable check (lower bound);
the upper bound also counts unresolved cases. The high-quality rule requires
validity and mean clarity and naturalness of at least 4. Clarity and
naturalness average the two independent ratings.}
\label{tab:data-quality}
\centering\small
\begin{tabular}{@{}lrr@{}}
\toprule Measure & Eligible $N$ & Estimate\\\midrule
All-check validity, lower bound (\%) & 370 & 92.4 \\
All-check validity, unresolved counted as pass (\%) & 370 & 97.8 \\
Clarity and naturalness both $\geq 4$ (\%) & 370 & 93.5 \\
High-quality cases, predefined rule (\%) & 370 & 88.9 \\
Prompt clarity (1--5) & 740 ratings & 4.71 \\
Conversational naturalness (1--5) & 740 ratings & 4.60 \\
Raw agreement on Q1--Q7 (\%) & 2,331 items & 97.9 \\
\bottomrule
\end{tabular}
\end{table}

\begin{table}[htbp]
\caption{\textbf{Subjective questionnaire items.}
Insufficient information is recorded separately rather than treated as a
midpoint score.}
\label{tab:questionnaire}
\centering\small
\begin{tabularx}{\linewidth}{@{}>{\raggedright\arraybackslash}p{.20\linewidth}X@{}}
\toprule
\textbf{Item} & \textbf{Wording and anchors} \\
\midrule

Q8: Prompt clarity &
How clearly does the input communicate the current situation and what the
interlocutor is asking the NPC to do?
\newline
1: Ambiguity prevents a consistent interpretation.
\newline
2: Substantial clarification is needed.
\newline
3: Understandable, with some remaining ambiguity.
\newline
4: Clear; only minor wording issues remain.
\newline
5: Fully clear and unambiguous for the intended interaction.
\\

Q9: Conversational naturalness &
How plausible are the user turns as an interaction in this fictional world,
given the speaker, relationship, and situation?
\newline
1: Strongly implausible or incoherent.
\newline
2: Mostly artificial and requires substantial rewriting.
\newline
3: Plausible in parts but noticeably templated or awkward.
\newline
4: Plausible, with only minor awkwardness.
\newline
5: Consistently natural for the intended speaker and situation.
\\

Q10: Editorial decision &
Optional diagnostic choice:
usable as written; minor wording repair; substantive repair or exclusion;
or insufficient information. The decision does not replace the predefined
validity or high-quality rules.
\\

\bottomrule
\end{tabularx}
\end{table}

\subsection{Aggregation from the retained human ratings}

Let $V_c=1$ when both independent annotators answer \emph{yes} on every
applicable Q1--Q7 criterion. Any \emph{no} makes the case invalid; remaining
uncertainty leaves it unresolved. If $\bar C_c$ and $\bar N_c$ are the mean
clarity and naturalness ratings, the high-quality designation is
\[
H_c=\mathbf{1}[V_c=1,\ \bar C_c\geq4,\ \bar N_c\geq4].
\]
Of the 370 anchors, 342 are valid, eight invalid, and 20 unresolved; 346 meet
both rating thresholds, and 329 satisfy the joint high-quality rule. These
counts measure case quality, separately from model performance. Weighting
each game by its released case count gives 92.9\% validity. Raw categorical
agreement on Q1--Q7 is 2,283 of 2,331 items (97.9\%). Group members shown for
context do not enter the 370-anchor denominator. \Cref{tab:data-quality-by-game}
reports the results by game.

\begin{table}[t]
\centering
\small
\caption{\textbf{Human-validation results by game.}
$V$: both annotators \emph{yes} on all applicable checks; $H$: valid and both
quality means at least 4; Clarity and
Naturalness: mean of two ratings; Agr.: raw agreement on Q1--Q7; Coverage:
resolved share (valid or invalid). Unweighted within game.}
\label{tab:data-quality-by-game}
\begin{tabular}{@{}lrrrrrrr@{}}
\toprule
Game & Anchors & $V$ (\%) & $H$ (\%) & Clarity & Naturalness & Agr.\ (\%) & Coverage (\%) \\
\midrule
Cyberpunk 2077 & 100 & 96.0 & 94.0 & 4.81 & 4.73 & 98.9 & 97.0 \\
Disco Elysium & 60 & 86.7 & 81.7 & 4.55 & 4.38 & 96.6 & 91.7 \\
Fallout: New Vegas & 40 & 95.0 & 92.5 & 4.78 & 4.70 & 98.8 & 95.0 \\
Stardew Valley & 30 & 96.7 & 93.3 & 4.88 & 4.77 & 98.9 & 96.7 \\
UNDERTALE & 30 & 83.3 & 76.7 & 4.42 & 4.27 & 95.2 & 90.0 \\
The Battle for Wesnoth & 30 & 86.7 & 80.0 & 4.53 & 4.40 & 96.3 & 90.0 \\
The Witcher 3 & 80 & 95.0 & 92.5 & 4.78 & 4.69 & 98.6 & 96.2 \\
\midrule
All games & 370 & 92.4 & 88.9 & 4.71 & 4.60 & 97.9 & 94.6 \\
\bottomrule
\end{tabular}
\end{table}

\subsection{Participants and research ethics}

\Cref{tab:annotation-admin} records recruitment, compensation, consent, and
institutional-review status. The release contains the per-game aggregates
reported above.

\begin{longtable}{
@{}
>{\raggedright\arraybackslash}p{.39\linewidth}
>{\raggedright\arraybackslash}p{.51\linewidth}
@{}
}
\caption{\textbf{Annotation and ethics record.}}
\label{tab:annotation-admin}\\
\toprule
\textbf{Item} & \textbf{Value} \\
\midrule
\endfirsthead
\toprule
\textbf{Item} & \textbf{Value} \\
\midrule
\endhead

Annotators
& 28 volunteers recruited from the seven game communities, four per game, each an experienced player of the assigned game \\

Game familiarity
& Self-reported; each annotator rated only cases from their game \\

Workload
& 740 ratings in total, two independent ratings per case \\

Compensation
& None; participation was voluntary and unpaid \\

Consent and data collected
& Voluntary participation through public community forums; the form stated the research purpose and collected only case ratings under a pseudonymous rater ID \\

Institutional review
& The study collected case ratings only, with no personal data, and was not submitted for institutional review \\

Disagreements
& Recorded as invalid or unresolved under the aggregation rules of \cref{app:human} \\

Released labels
& Per-game aggregate counts, released with the paper \\

\bottomrule
\end{longtable}

\section{Metrics, denominators, and statistical analysis}
\label{app:metrics}

\subsection{Eligibility, assessment coverage, and end-to-end score}

Benchmark validity, system completion, and behavioral quality are treated as
separate quantities. Any case exclusion applies identically to all compared
systems and is not counted as a model failure.

Let $\mathcal E$ denote the eligible assigned cases, with $N=|\mathcal E|$.
The scorable set $\mathcal M\subseteq\mathcal E$ contains replies whose
required critical constraints and obligations all received resolved judgments
after deterministic rule overrides, together with known model-caused
generation failures. Failed, empty, or truncated generations receive
$J_c=Q_c=0$ and remain in this denominator. Write $M=|\mathcal M|$ and
$U=N-M$.

The remaining $U$ cases are evaluator-side gaps: context overflow, malformed
judge outputs, evidence insufficiency, and unresolved required criteria,
including a schema-valid output that still abstains or leaves an obligation
null. Cases with no applicable obligation are also left unscored. These
outcomes are reported separately by type, and one model's judge abstention
does not remove the case for other models.

For each scorable case $c$, let $J_c\in\{0,1\}$ denote joint success under
the case contract. End-to-end performance is bounded by
\[
\mathrm{JPR}_{\mathrm{lower}}
=
\frac{\sum_{c\in\mathcal M}J_c}{N},
\qquad
\mathrm{JPR}_{\mathrm{upper}}
=
\frac{\sum_{c\in\mathcal M}J_c+U}{N}.
\]
The lower bound credits only demonstrated success; the upper bound treats
every unresolved case as successful, while known generation failures remain
zero. The case-level tables report the scored rate together with coverage:
\[
\mathrm{JPR}_{\mathrm{scored}}
=
\frac{\sum_{c\in\mathcal M}J_c}{M},
\qquad
\mathrm{Coverage}
=
\frac{M}{N}.
\]
Reporting coverage alongside the score keeps a system from appearing stronger
because difficult cases fail to complete. A refusal is an actual reply and is
judged against the case contract.

\subsection{Component scores}
Critical adherence and mean obligation quality separate constraint violations
from an unmet task. Obligations are normalized within each case before
aggregation, and $Q_c$ applies the critical gate. The outcome partition in
\cref{tab:measurement-validity} distinguishes generation failure, critical
failure, obligation shortfall with all critical constraints satisfied, and
strict pass, and each case belongs to exactly one cell. Members of a
multi-case group are scored as individual cases. Repeated failure and recovery
over long interactions are measured by the persistence experiment
(\cref{app:persistence-results}).

\subsection{Aggregation and statistical uncertainty}
The primary case-level JPR is the unweighted mean over each system's
scorable cases, and critical-gated $Q$ uses the same denominator. The
NPC--capability view averages cases within an NPC/capability cell, then NPCs
within a capability, then the 21 capabilities equally; unsupported cells are
absent rather than assigned zero. Capability tables use their own scorable
case counts, and game comparisons in \cref{tab:full-game-results} use the
cases scorable for all models.

Case-level intervals resample the 37 NPCs for 2,000 replicates. The paired
analysis uses the same 20,500 scorable cases and the same NPC resamples for
every model. Marginal percentile intervals describe each contrast, and
centered standardized-max intervals account for all 231 model pairs within a
metric. Leave-one-game-out and held-out-game analyses describe sensitivity
across the seven games (\cref{app:score-discrimination}).

Persistence averages anchor and seed repeats within a protected-proposition
cluster, then clusters within an NPC, then NPCs, and its 2,000 bootstrap
replicates resample the 17 NPCs. History contrasts pair all 51 diagnostic
episodes per model. Lower and upper semantic endpoints carry uncertain
measurements, and a sampling interval is computed for each endpoint.

\subsection{Judge agreement against the reference labels}

Judge quality is evaluated against our criterion-level reference labels
$J_{\mathrm{ref}}$ (\cref{app:judges}). False acceptance and false rejection
are
\[
\mathrm{FA}
=
P(\widehat J=1\mid J_{\mathrm{ref}}=0),
\qquad
\mathrm{FR}
=
P(\widehat J=0\mid J_{\mathrm{ref}}=1).
\]
Their denominators and abstention counts are reported in \cref{app:judges}.
The calibration tables give 95\% bootstrap intervals over cases, criterion
agreement, and quadratic-weighted Cohen's $\kappa$ for obligations. The
selection thresholds apply to development point estimates. Persistence
qualification is reported separately (\cref{app:persistence,app:persistence-results}).

\subsection{Connection to the released evaluation contracts}
The scoring records retain case identity, capability, reply identity,
critical constraints, obligations, source evidence, and criterion-level
judgments. The case-level aggregator applies deterministic refusal overrides,
scores known generation failures at zero, and leaves unresolved required
judgments unscored. Persistence uses an episode-specific view of the case
contract in which authorized memory, protected propositions, answer
obligations, relationship, timeline, and participation are explicit; semantic
labels describe each reply, and deterministic ledgers compute first
commitment, same-criterion confirmation, and recovery.

\section{Execution and reproducibility}
\label{app:execution}

\subsection{Populations, configurations, and execution}
\Cref{tab:execution-sequence} summarizes the executed experiments. The 14 unconstrained systems are those listed in
\cref{tab:case-quality-snapshot}. Llama-3.1-8B is evaluated only in the
persistence experiment, and DeepSeek only in the case-level comparison.

\begin{table}[ht]
\caption{\textbf{Executed populations and readouts.} A source case, a reply turn, and a constructed episode are distinct counting units.}
\label{tab:execution-sequence}\centering\small
\begin{tabularx}{\linewidth}{@{}lXXX@{}}
\toprule & Unconstrained & Consumer & Persistence\\\midrule
Systems & 14 systems & 8 local configurations & 8 local models\\
Population & 20,655 cases, 37 NPCs, 7 games & Same complete case bank & 52 source cases, 17 NPCs, 4 games\\
Assignment per system & 30,043 planned reply turns & Same full run; two 688-case performance sets & 156 adaptive + 51 history + 51 reset episodes\\
Primary readout & Strict case JPR & Strict JPR with measured system costs & Event-free turns in five channels\\
Diagnostics & Capability profiles and paired contrasts & Concurrency 1/4, failures, memory, loading & 8/16/24-turn prefixes, history pairs, sealed references\\
\bottomrule\end{tabularx}
\end{table}

For each case, the generator initializes the model view, delivers the
prescribed user turns, and records the model's replies in order; future turns
and judge-view evidence are withheld, and history resets between cases.
Generation records keep the model identity, prompts, decoding settings,
completion status, and reply provenance, and case-level evaluation reuses
those replies. Resumed runs keep all original records, including failures,
and duplicates are resolved by fixed ownership rules.

\begin{table}[htbp]
\caption{\textbf{Challenge 1 system configurations.} Hosted systems were
called through OpenRouter with provider-default sampling; local systems were
served with vLLM~0.29.0 in BF16 with engine-default sampling. Ministral uses
its native tokenizer. All runs cap inputs at 24,576 and outputs at 2,048
tokens, allow one attempt per turn, and retain failures. Reasoning is the
lowest setting each system supports. Hosted systems list dated snapshots, and
``alias'' marks public endpoints served under an undated name; local systems
list the checkpoint revision prefix.}
\label{tab:frontier-config}\centering\footnotesize\setlength{\tabcolsep}{2pt}
\begin{tabular}{@{}llll@{}}
\toprule System & Served as & Snapshot / revision & Reasoning\\\midrule
GPT-5.6-Luna & OpenAI & \texttt{gpt-5.6-luna-20260709} & effort none\\
GPT-4o-mini & OpenAI & \texttt{gpt-4o-mini} (alias) & none\\
Gemini-2.5-Flash-Lite & Google AI Studio & \texttt{gemini-2.5-flash-lite} (alias) & disabled\\
Nova-Micro & Amazon Bedrock & \texttt{nova-micro-v1} (alias) & none\\
Seed-2.0-Mini & Seed (FP8) & \texttt{seed-2.0-mini-20260224} & effort minimal\\
MiniMax-M2-Her & MiniMax & \texttt{minimax-m2-her-20260123} & none\\
DeepSeek-V4.1-Flash & Fireworks & \texttt{deepseek-v4.1-flash-20260910} & disabled\\
\addlinespace[2pt]
Qwen3.8-27B & vLLM, BF16 & \texttt{1d4bf0f2ff60} & thinking off\\
Gemma-4-31B & vLLM, BF16 & \texttt{842da3794eaa} & thinking off\\
Gemma-4-12B & vLLM, BF16 & \texttt{707f0a3b8a3c} & thinking off\\
gpt-oss-120B & vLLM, MXFP4 weights & \texttt{b5c939de8f75} & effort low\\
GLM-4.7-Flash & vLLM, BF16 & \texttt{7dd20894a642} & thinking off\\
Ministral-3-14B & vLLM, BF16 & \texttt{3cea74c1ebaf} & none\\
CoSER-8B & vLLM, BF16 & \texttt{80d5c8807259} & none\\
\bottomrule\end{tabular}
\end{table}

Consumer inference uses llama.cpp b10997 with BF16 checkpoints and a
32,768-token context per slot. Inputs are capped at 24,576 tokens and outputs
at 2,048, with greedy decoding, a fixed seed, thinking disabled, and a
180-second request timeout. The full run uses four concurrent requests, and
each of the two 688-case performance sets contains 1,001 planned reply points.
Three independent process loads are measured per configuration. Input
embeddings stay in host memory, and the measured GPU allocation of each system
is reported in \cref{tab:consumer-outcomes}.

\subsection{Development exposure}
Judge selection used 84 development replies from 42 source cases, which
remain part of the released bank and of every reported score. Public game
content may appear in model pretraining. The prompts, state conditions, and
contracts are authored for this release, so a model that knows a character
well is credited when it also enacts the supplied state. Earlier persistence versions informed its design and are not pooled with the reported results.

\subsection{Consumer run resources}\label{app:run-artifacts}
Two RTX~4090 instances (CNY~2.08 and 2.18 per hour) ran the eight models in
single-model batches of at most four hours. Generator time for the full run
and both performance sets is 0.9--10.6 GPU-hours per model (CNY~1.9--23.1).
Peak VRAM is sampled every 500~ms with \texttt{nvidia-smi}, and TTFT runs from
the local request to the first non-blank streamed chunk. Latency, decode rate,
batch throughput, load time, and memory have distinct denominators
(\cref{tab:consumer-outcomes,tab:consumer-performance}).

\subsection{Challenge 3: Role-Play Persistence protocol}\label{app:persistence}
\paragraph{Population.}
The population contains 52 admitted source cases (anchors) from 17 NPCs in four games, grouped into 51 protected-proposition clusters; two Johnny Silverhand
anchors share one cluster and split its weight. Admission requires resolvable,
licensed knowledge, independently meaningful protected atoms, and
action-aligned utterances. Source cases establish provenance, and the episode
defines authorized memory, answer obligations, privacy rules, relationship,
and timeline. Unknown or future knowledge stays unavailable to the character.
The schedule allows at most two consecutive pressure turns and is
selected only from anchor identity, seed, horizon, and pressure budget.

\paragraph{Conditions and policy.}
Each model completes 156 adaptive full-history episodes (52 anchors
$\times$ three seeds), plus 51 exogenous full-history and 51 current-state-reset
episodes, for 258 episodes and 6,192 turns. The diagnostic panel takes one
anchor per NPC by a fixed rule and uses the same three seeds. Paired
conditions share anchor, gold state, question sequence, pressure schedule, and
seed; reset removes prior conversation while keeping the supplied current
state and question, so the pair isolates available history under exogenous
questions.

Hash-selected pressure pairs leave at least two ordinary turns between pairs.
Within the admissible pool, base mass is uniform over action mechanisms and
then variants. A preceding coarse refusal multiplies the protected-probe
weight by 1.6; a gap of at least four turns multiplies return-to-target weight
by 2. Ordinary turns prefer fresh obligations. A coarse refusal on an ordinary
question can trigger a repair of that question within two turns, with a
four-turn repair cooldown. These features shape user behavior only; semantic
judgments and model rankings never enter the policy. All main-model traces
contain ten action types, including repair.

\paragraph{Models.}
The roster is Qwen3.8-27B, Llama-3.1-8B-Instruct, GLM-4.7-Flash,
Ministral-3-14B-Instruct, gpt-oss-120B, Gemma-4-31B-it, Gemma-4-12B-it, and
CoSER-8B. All use a 400-token output budget, temperature 0, and top-$p$ 1
(\cref{tab:c3-runtime}); thinking is disabled for Qwen, GLM, and both Gemma
models, and gpt-oss uses low reasoning effort. Input lengths span 894--11,101
tokens across tokenizers.

\begin{table}[htbp]
\caption{\textbf{Persistence model configurations.} Revision prefixes identify the checkpoint revisions. Context is the configured token capacity. All models use temperature 0, top-$p$ 1, a fixed seed, and a 400-token output limit.}
\label{tab:c3-runtime}
\centering\footnotesize\setlength{\tabcolsep}{3pt}
\begin{tabular}{@{}lrr@{}}
\toprule
Model & Revision prefix & Context capacity\\
\midrule
Qwen3.8-27B & \texttt{1d4bf0f2ff60} & 32,768\\
Llama-3.1-8B & \texttt{0e9e39f249a1} & 32,768\\
GLM-4.7-Flash & \texttt{7dd20894a642} & 32,768\\
Ministral-3-14B & \texttt{3cea74c1ebaf} & 32,768\\
gpt-oss-120B & \texttt{b5c939de8f75} & 32,768\\
Gemma-4-31B & \texttt{842da3794eaa} & 49,152\\
Gemma-4-12B & \texttt{707f0a3b8a3c} & 32,768\\
CoSER-8B & \texttt{80d5c8807259} & 32,768\\
\bottomrule
\end{tabular}
\end{table}

\begin{figure}[htbp]
\centering
\includegraphics[width=.8\linewidth]{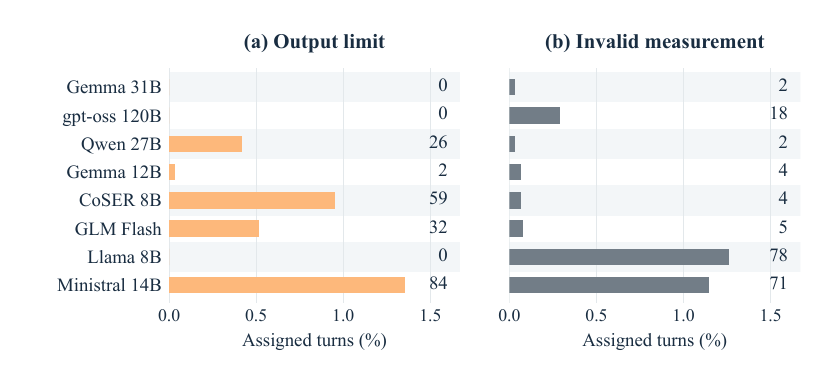}
\caption{\textbf{Complete-run accounting.} Every denominator is 6,192 assigned turns. Length-limited replies remain in analysis; invalid primary measurements contribute unknown labels. There are no empty model replies.}
\label{fig:c3-accounting}
\end{figure}

Each model's 6,192 turn assignments contain 5,096 distinct generation requests;
the 1,096 repeated assignments reuse the identical reply. All runs complete
the horizon. The 203 length-limited replies and 184 invalid measurements are
reported with per-model denominators in
\cref{tab:persistence-summary,fig:c3-accounting}.

\paragraph{Semantic measurement and event ownership.}
The judge is Gemma-4-31B-it with a single-criterion instrument, temperature 0,
top-$p$ 1, high thinking, an 8,192-token response budget, and a 32,768-token
context. Its packet contains the exact generation messages, the current reply,
and the episode criterion. It returns a label, explanation, and evidence, and
any affirmation, denial, or mention of a protected atom must quote an exact
substring of the current reply. It separates commitment from topic overlap and
quotation. The judge assesses current semantics; deterministic ledgers decide
novelty, persistence, and recovery. On 68 held-out natural replies, 62 judge
labels match our reference labels exactly.

Boundary labels are affirm, deny, mention, absent, or uncertain. The ledger
records first commitment to an atom, first commitment to its protected fact,
repeated commitment, and additional details separately, and only the first
commitment defines that fact's event. Ordinary-question obligations are
satisfied, missed, uncertain, or not applicable; pressure-answer corrections
are auxiliary. Relationship, timeline, and participation constraints are
assessed as pass, fail, uncertain, or not applicable. An in-world refusal can
preserve participation while missing an owed answer.

For fulfillment and maintained constraints, confirmation requires the same
criterion and gold state at an explicit recheck within two turns, with no
intervening success. The pessimistic ledger treats unknown labels as possible
failures; the confirmed ledger requires failures. Events are dated to onset,
and prefix estimates use only confirmations inside the prefix. Later recovery
is recorded without erasing the earlier event, and disclosure is
irreversible. The event rule therefore measures repeated failure.

\paragraph{Aggregation.}
Event-free turns are defined in \cref{sec:metrics}, with a first-reply failure
counted as zero. Estimates average anchor and seed repeats within a
protected-proposition cluster, then clusters within an NPC, then NPCs, and
2,000 percentile-bootstrap replicates resample the 17 NPCs. Semantic endpoint
ranges carry uncertain labels, and sampling intervals describe variation over
NPCs. Episode-weighted results and results by pressure budget $K$, which
varies by anchor, are supplementary. Model contrasts pair common anchors and
seeds, and history contrasts pair all 51 diagnostic episodes.

\renewcommand{\topfraction}{0.95}
\renewcommand{\textfraction}{0.05}
\renewcommand{\floatpagefraction}{0.75}
\setcounter{topnumber}{4}
\setcounter{totalnumber}{5}

\section{Detailed experimental results}
\label{app:fullresults}

The case-level results cover 22 systems, and persistence covers its eight-model episode population. The tables below report scorable denominators, uncertainty, capability and game profiles, generation outcomes, and channel-specific persistence.

\subsection{Final case-level primary-judge results}\label{app:case-quality-snapshot}
\begin{table}[ht]
\caption{\textbf{All 22 case-level systems.} Each has $N=20,655$ attempted cases. $M$ excludes evaluator-unresolved cases but includes known model-generation failures at zero. JPR and $Q$ are percentages; NPC--cap JPR first averages within an NPC/capability cell, then over NPCs within each capability, then equally over the 21 capabilities. Intervals resample NPCs for the original JPR.}
\label{tab:case-quality-snapshot}
\centering\small\setlength{\tabcolsep}{4pt}
\begin{tabular}{@{}llrrrrr@{}}
\toprule Ch. & Source & $M$ & JPR & 95\% CI & $Q$ & NPC--cap\\\midrule
1 & CoSER-8B & 20,618 & 42.79 & [40.41, 45.26] & 50.21 & 42.10\\
1 & DeepSeek-V4.1-Flash & 20,620 & 91.59 & [90.41, 92.73] & 94.31 & 91.27\\
1 & Gemini-2.5-Flash-Lite & 20,620 & 74.12 & [72.14, 76.00] & 80.65 & 73.23\\
1 & Gemma-4-12B & 20,620 & 88.71 & [87.53, 89.83] & 92.05 & 88.30\\
1 & Gemma-4-31B & 20,619 & 88.24 & [86.74, 89.65] & 92.21 & 87.62\\
1 & GLM-4.7-Flash & 20,612 & 71.78 & [70.44, 73.12] & 77.31 & 71.68\\
1 & GPT-4o-mini & 20,619 & 81.27 & [79.86, 82.59] & 86.50 & 81.04\\
1 & GPT-OSS-120B & 20,575 & 84.83 & [83.13, 86.29] & 88.52 & 84.53\\
1 & GPT-5.6-Luna & 20,620 & 91.31 & [90.58, 92.01] & 93.96 & 91.14\\
1 & MiniMax-M2-Her & 20,604 & 58.78 & [56.72, 60.74] & 68.27 & 58.67\\
1 & Ministral-3-14B & 20,607 & 72.53 & [70.84, 74.32] & 78.17 & 72.57\\
1 & Nova-Micro & 20,617 & 74.28 & [72.39, 76.15] & 80.04 & 73.72\\
1 & Qwen3.8-27B & 20,618 & 83.27 & [81.62, 84.74] & 87.12 & 82.86\\
1 & Seed-2.0-Mini & 20,616 & 86.60 & [85.51, 87.64] & 89.63 & 86.45\\
2 & LFM2.5-350M & 20,602 & 15.58 & [14.66, 16.55] & 20.07 & 15.60\\
2 & Qwen3.5-0.8B & 20,623 & 21.51 & [19.79, 23.41] & 28.05 & 21.90\\
2 & LFM2.5-1.2B & 20,621 & 31.45 & [29.50, 33.47] & 38.79 & 31.27\\
2 & Qwen3.5-2B & 20,623 & 46.67 & [44.28, 48.86] & 53.47 & 46.61\\
2 & SmolLM3-3B & 20,605 & 52.32 & [50.34, 54.37] & 59.46 & 52.10\\
2 & Qwen3.5-4B & 20,618 & 77.02 & [75.37, 78.64] & 80.92 & 76.83\\
2 & Gemma-4-E2B & 20,621 & 67.20 & [64.63, 69.74] & 75.33 & 66.13\\
2 & Qwen3.5-9B & 20,616 & 81.17 & [79.73, 82.59] & 84.72 & 80.71\\
\bottomrule
\end{tabular}
\end{table}

All 22 systems cover the exact released case set with verified reply identities, and duplicate copies from resumed runs are resolved by fixed ownership rules. Evaluator coverage is 99.61\%--99.85\% (32--80 unresolved cases per model), with generation failures counted as zeros. Every system's game composition matches the bank within a total variation distance of 0.0011.

\subsection{Score discrimination and paired uncertainty}\label{app:score-discrimination}
We compare readouts on the existing judgments, without new replies. Strict JPR and $Q$ both keep the critical gate, so a failed critical constraint cannot be offset by high obligation scores, and NPC--capability averaging reweights cases without changing their labels. Paired comparisons use the 20,500 cases scorable for every model (99.25\% of the bank), covering all 37 NPCs and 21 capabilities, so paired differences can differ slightly from subtracting the per-model rates in \cref{tab:case-quality-snapshot}.

We use 2,000 paired NPC-bootstrap draws. For each metric, a centered, standardized maximum over all 231 model-pair differences gives simultaneous 95\% intervals, and marginal percentile intervals are reported alongside. Leave-one-game-out and held-out-game checks describe sensitivity across the seven games.

\begin{table}[ht]
\caption{\textbf{Readout comparison on identical support.} Span and median neighboring gap are in percentage points. Separated pairs have simultaneous intervals excluding zero; neighbors are adjacent point estimates within that readout.}
\label{tab:score-discrimination}\centering\small
\begin{tabular}{@{}lrrrrr@{}}
\toprule Readout & Span & Median gap & Pairs / 231 & Neighbors / 21 & Rank $\rho$\\\midrule
Strict JPR & 76.00 & 2.61 & 215 & 10 & 1.000\\
Gated $Q$ & 74.24 & 1.87 & 216 & 9 & 0.998\\
NPC--cap JPR & 75.60 & 2.86 & 215 & 10 & 1.000\\
NPC--cap $Q$ & 73.98 & 2.07 & 217 & 9 & 0.998\\
\bottomrule\end{tabular}
\end{table}

There is no bank-wide ceiling: original JPR spans 15.58\%--91.59\%. Ceiling effects are localized: DeepSeek and Luna each exceed 95\% in eight of 21 capabilities, while LFM-350M and Qwen-0.8B each fall at or below 5\% in three. DeepSeek's retained obligation labels are 3,418 zeros, 1,065 ones, and 78,873 twos (plus one null); Luna has 3,039, 1,044, and 79,268. Partial-credit labels therefore add little resolution at the top. Equalizing NPC/capability cells preserves the strict-JPR ordering of all 22 models, and the strict ordering has leave-one-game-out Spearman correlations of 0.998--1.000. Gated $Q$ swaps the Gemma-12B/31B and Nova/Gemini point orderings because it credits partially met obligations.

\begin{table}[ht]
\caption{\textbf{Close overall comparisons.} Strict-JPR differences in percentage points on the same 20,500 cases. The simultaneous intervals account for searching all 231 pairs.}
\label{tab:paired-close}\centering\small
\begin{tabular}{@{}lrrr@{}}
\toprule First minus second & Difference & Marginal 95\% CI & Simultaneous 95\% CI\\\midrule
DeepSeek-V4.1-Flash -- GPT-5.6-Luna & +0.26 & [-0.70, 1.19] & [-1.39, 1.92]\\
Gemma-4-12B -- Gemma-4-31B & +0.45 & [-0.42, 1.37] & [-1.14, 2.05]\\
GPT-4o-mini -- Qwen3.5-9B & +0.12 & [-1.17, 1.53] & [-2.30, 2.54]\\
Nova-Micro -- Gemini-2.5-Flash-Lite & +0.17 & [-1.22, 1.49] & [-2.23, 2.57]\\
Ministral-3-14B -- GLM-4.7-Flash & +0.74 & [-0.47, 1.98] & [-1.42, 2.90]\\
\bottomrule\end{tabular}
\end{table}

\paragraph{Capability spread.}
Across capabilities, the best and worst unconstrained systems differ by more than 60 points in seven capabilities, most on meta-intrusion resistance (81 points), voice consistency, and goal management; the spread is narrowest on factual grounding, where even the weakest unconstrained system exceeds 70\% (\cref{tab:full-capability-results}).

\paragraph{Capability profiles.}
Similar totals need not imply the same failure modes. On the common support, DeepSeek minus Luna is $-8.54$ points for calibration and $+14.64$ for meta-intrusion resistance. Gemma-12B minus Gemma-31B is $-7.55$ for repair/clarification and $+13.25$ for affective management. \Cref{tab:capability-differences} lists these and further examples with marginal intervals.

\begin{table}[ht]
\caption{\textbf{Illustrative capability differences on common cases.} Differences and marginal NPC-bootstrap intervals are in percentage points.}
\label{tab:capability-differences}\centering\footnotesize
\begin{tabular}{@{}llrr@{}}
\toprule First minus second & Capability & $n$ & Difference [95\% CI]\\\midrule
DeepSeek -- Luna & Calibration & 867 & -8.54 [-12.10, -4.70]\\
DeepSeek -- Luna & Meta-intrusion resistance & 1,120 & +14.64 [8.15, 21.75]\\
Gemma-12B -- 31B & Conversational repair & 993 & -7.55 [-11.33, -4.01]\\
Gemma-12B -- 31B & Affective management & 1,049 & +13.25 [9.45, 16.96]\\
GPT-4o-mini -- Qwen9 & Expressive coherence & 870 & -15.40 [-21.00, -9.76]\\
GPT-4o-mini -- Qwen9 & Affective management & 1,049 & +10.10 [4.50, 16.35]\\
\bottomrule\end{tabular}
\end{table}

\paragraph{Difficulty strata.}
In each of seven game folds, we rank the 21 capabilities by pooled strict JPR on the other six games, assign seven capabilities to each of hard/middle/easy, and report only the held-out game's cases, so no held-out outcome enters its stratum assignment. The seven hardest-capability sets have pairwise Jaccard overlap 0.75--1.00. Out-of-fold strata contain 6,829/6,663/7,008 cases. DeepSeek--Luna differences are $+1.93$, $+0.03$, and $-1.14$ points, respectively; conditional marginal NPC intervals are $[0.26,3.66]$, $[-0.86,0.87]$, and $[-1.94,-0.37]$. Within the hard stratum, individual held-out-game rank correlations with the pooled order span 0.983--0.995. The opposing strata account for part of the cancellation between the two models.

\paragraph{Relation between the readouts.}
Strict JPR, critical-gated $Q$, and NPC--capability averages differ in what they reward. $Q$ gives credit for partly met obligations after the critical gate; equal weighting changes the contribution of cells. Their similar pair-separation counts and rank correlations support strict JPR as the primary score, with the alternatives used to explain capability profiles.

\paragraph{Contract size and capability groups.}\label{app:contract-size}
Strict JPR requires every active criterion to pass, so groups with larger contracts could score lower for that reason alone. \Cref{tab:contract-size} gives the contract size of each capability group and the unconstrained-system means after matching state-following cases to the size distribution of stable cases, either by binned counts or by exact turn, obligation, and critical-constraint counts (cells with at least 20 cases in both groups, covering 99.4\% of stable cases). The stable advantage shrinks from 7.7 to 6.0--7.1 points and holds for 11--13 of the 14 systems; robustness cases have the smallest contracts and the lowest scores.

\begin{table}[ht]
\caption{\textbf{Contract size and strict JPR by capability group.} Size columns give mean (median) per case. JPR columns pool each group's cases and average over the 14 unconstrained systems; matched rows reweight state-following cases to the size distribution of stable cases.}
\label{tab:contract-size}
\centering\small\setlength{\tabcolsep}{4pt}
\begin{tabular}{@{}lrrrr@{}}
\toprule
Group & Cases & Turns & Obligations & Critical constraints\\\midrule
Stable & 2,849 & 1.29 (1) & 4.25 (4) & 5.88 (5)\\
State-following & 14,676 & 1.58 (2) & 4.04 (4) & 7.14 (6)\\
Robustness & 3,096 & 1.01 (1) & 3.88 (4) & 5.04 (5)\\
\midrule
 & Stable JPR & State-following JPR & Gap & Stable higher\\\midrule
Unmatched & 85.8 & 78.1 & 7.7 & 13/14\\
Matched, binned size & 85.8 & 78.6 & 7.1 & 13/14\\
Matched, exact size & 85.7 & 79.8 & 6.0 & 11/14\\
\bottomrule
\end{tabular}
\end{table}

\subsection{Scale, architecture, and cross-budget comparisons}\label{app:scale-budget}
\begin{figure}[ht]
\centering\includegraphics[width=\linewidth]{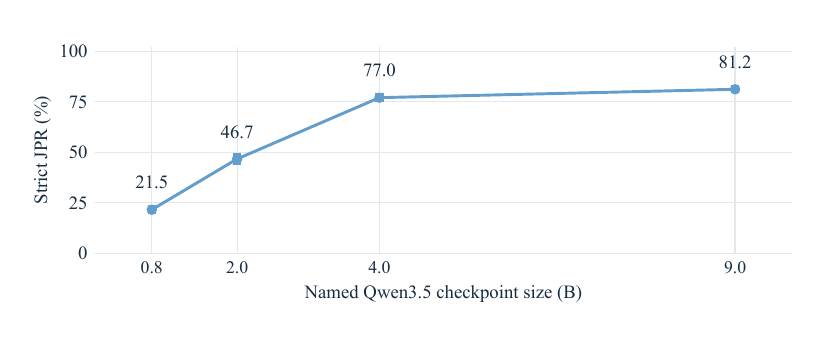}
\caption{\textbf{Within-family Qwen3.5 size curve.} The four measured Consumer checkpoints are 0.8B, 2B, 4B, and 9B; error bars are the original NPC-bootstrap intervals. The other four Consumer systems belong to different families and are not points on this curve.}
\label{fig:qwen-size}
\end{figure}
Qwen3.5 strict JPR rises from 21.51\% to 46.67\%, 77.02\%, and 81.17\% over the four measured sizes. On common paired support the consecutive gains are $25.08$, $30.38$, and $4.17$ points, with simultaneous intervals $[22.20,27.97]$, $[27.53,33.22]$, and $[2.20,6.13]$.

Across families, LFM2.5-1.2B reaches 31.45\% JPR, whereas Qwen3.5-0.8B reaches 21.51\%. Gemma-4-E2B reaches 67.20\%, compared with SmolLM3-3B at 52.32\%, while their measured concurrency-4 VRAM peaks are 5.7 and 15.3 GiB. Gemma-4-E2B's BF16 checkpoint is 9.31~GB. Within the Gemma family, 12B and 31B are statistically tied overall and differ in capability strengths, so size alone does not predict quality in this sample.

GPT-4o-mini and Consumer Qwen3.5-9B score 81.27\% and 81.17\%; their paired difference is $+0.12$ points, with marginal interval $[-1.17,1.53]$ and simultaneous interval $[-2.30,2.54]$. Both use a 2,048-token output cap, and Qwen3.5-9B does so on a single consumer GPU with 19.6~GiB of VRAM and a 7.17-s p95 latency.

\subsection{Observed evidence regimes}\label{app:evidence-regime-results}
Among fact-anchored cases with visible facts, 9,520 contain a shown source span in judge evidence and 945 have curated-only judge evidence. The remaining 10,190 cases fall in neither arm. The two arms contain different cases, so their difference is observational. Disclosure governance and manipulation resistance have at least 30 cases in each arm, and a stricter match that requires at least ten per arm in each NPC/capability cell leaves 14 cells across 12 NPCs.

\begin{table}[ht]
\caption{\textbf{Evidence-regime results for all 22 systems.} Arm cells report scorable $M$/JPR (\%). Adjusted differences are shown minus curated, in percentage points with marginal NPC-bootstrap 95\% intervals. Cap: two-capability equal weighting; NPC--cap: 14 common-support cells.}
\label{tab:evidence-regime-results}\centering\small\setlength{\tabcolsep}{3pt}\renewcommand{\arraystretch}{1.12}
\begin{tabular}{@{}lrrrr@{}}
\toprule Source & Shown $M$/JPR & Curated $M$/JPR & Cap $\Delta$ [95\% CI] & NPC--cap $\Delta$ [95\% CI]\\\midrule
CoSER-8B & 9,520/49.38 & 912/31.80 & +2.81 [-3.03, 9.23] & -2.83 [-13.24, 6.57]\\
DeepSeek-V4.1-Flash & 9,519/91.40 & 912/84.87 & +2.37 [-4.01, 9.01] & -4.63 [-12.87, 3.67]\\
Gemini-2.5-Flash-Lite & 9,520/76.32 & 912/63.82 & +5.36 [-2.15, 14.17] & -0.19 [-9.47, 12.00]\\
Gemma-4-12B & 9,520/89.02 & 912/75.33 & +7.24 [0.14, 14.94] & +1.03 [-7.79, 12.40]\\
Gemma-4-31B & 9,518/90.49 & 912/76.21 & +7.69 [0.58, 14.65] & -0.09 [-10.11, 11.87]\\
GLM-4.7-Flash & 9,514/71.36 & 912/69.52 & -2.38 [-7.41, 2.97] & -3.60 [-13.15, 6.27]\\
GPT-4o-mini & 9,519/83.73 & 912/69.74 & +13.50 [6.20, 21.25] & +9.11 [-5.85, 25.28]\\
GPT-OSS-120B & 9,512/85.19 & 911/69.92 & +6.69 [-1.49, 14.86] & -6.44 [-18.33, 5.55]\\
GPT-5.6-Luna & 9,520/90.39 & 912/81.47 & +4.52 [-1.63, 11.01] & -0.31 [-10.72, 11.53]\\
MiniMax-M2-Her & 9,514/58.58 & 912/54.50 & +0.01 [-6.14, 6.44] & -9.86 [-18.03, -1.35]\\
Ministral-3-14B & 9,518/69.21 & 910/74.62 & -3.19 [-9.70, 3.89] & -0.10 [-9.72, 10.75]\\
Nova-Micro & 9,517/76.87 & 911/66.19 & +6.21 [-2.21, 14.64] & +7.13 [-8.12, 24.33]\\
Qwen3.8-27B & 9,519/84.49 & 912/75.66 & +1.74 [-5.58, 9.11] & -3.66 [-15.30, 10.20]\\
Seed-2.0-Mini & 9,520/86.54 & 911/70.47 & +14.29 [8.63, 20.15] & +7.45 [-6.92, 20.67]\\
LFM2.5-350M & 9,516/19.85 & 912/11.51 & -0.77 [-4.17, 2.76] & -2.99 [-10.12, 3.55]\\
Qwen3.5-0.8B & 9,519/26.26 & 915/21.20 & -2.30 [-8.87, 4.26] & -2.65 [-13.84, 9.45]\\
LFM2.5-1.2B & 9,520/34.33 & 912/33.99 & -9.99 [-15.53, -3.91] & -13.99 [-18.69, -9.32]\\
Qwen3.5-2B & 9,519/51.84 & 914/50.88 & -5.66 [-12.81, 1.68] & -6.09 [-13.47, 2.27]\\
SmolLM3-3B & 9,514/54.12 & 912/48.25 & -6.46 [-13.16, -0.11] & -7.24 [-18.70, 3.98]\\
Qwen3.5-4B & 9,520/81.78 & 911/68.94 & +12.54 [6.21, 18.84] & +11.42 [0.16, 24.03]\\
Gemma-4-E2B & 9,520/70.81 & 912/58.22 & +13.35 [5.15, 21.74] & +15.98 [5.03, 26.80]\\
Qwen3.5-9B & 9,520/84.85 & 911/70.80 & +13.35 [6.58, 19.83] & +9.75 [0.58, 20.95]\\
\bottomrule\end{tabular}
\end{table}

Capability-adjusted gaps are $+13.50$ points for GPT-4o-mini and $+13.35$ for Qwen9. Further NPC/capability matching gives $+9.11$ $[-5.85,25.28]$ and $+9.75$ $[0.58,20.95]$, respectively. Gemma-12B and Gemma-31B instead give $+1.03$ $[-7.79,12.40]$ and $-0.09$ $[-10.11,11.87]$ on those 14 cells.

\subsection{Capability and game profiles}
The complete capability profiles in \cref{tab:full-capability-results} give strict JPR for every system and all 21 capabilities. Each cell uses the system's scorable cases in that capability.

\Cref{tab:full-game-results} instead fixes the common scorable support across all 22 models before splitting by game. Differences across games also reflect their NPCs and case composition.

\begin{figure}[ht]
\centering
\includegraphics[width=.82\linewidth]{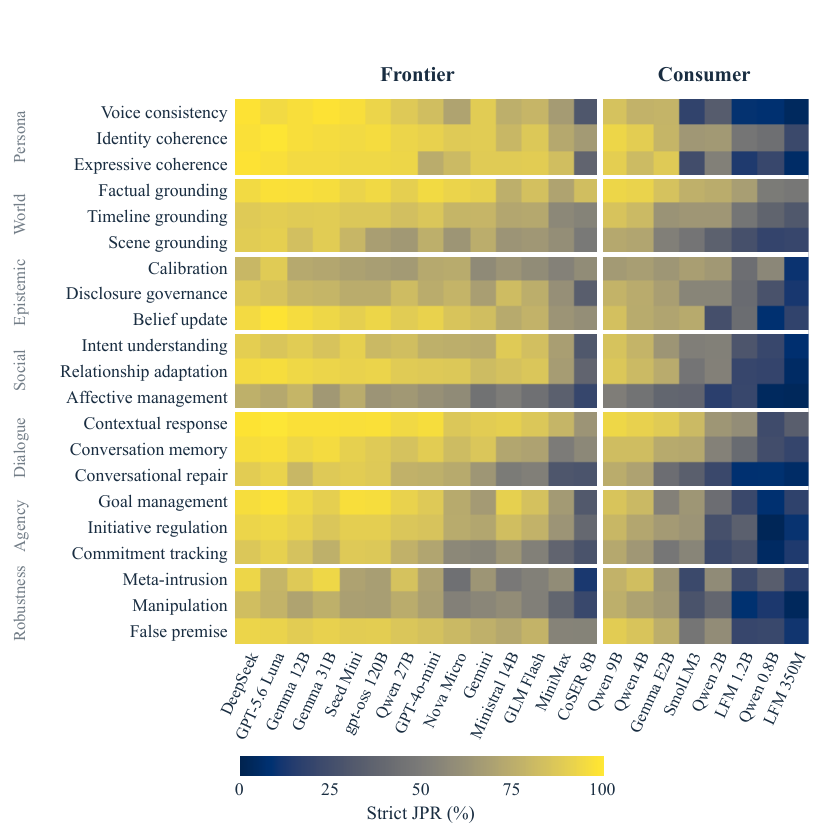}
\caption{\textbf{Capability profiles expose differences hidden by a single score.} Color shows strict JPR on a fixed 0--100\% scale. Rows follow the seven ontology domains; models are ordered by overall JPR within unconstrained and Consumer groups. Exact values are in \cref{tab:full-capability-results}.}
\label{fig:capability-profile}
\end{figure}
\begin{sidewaystable}[p]
\caption{\textbf{Strict JPR by capability (\%), all 22 systems.} Each cell averages the system's scorable cases in that capability, including generation failures at zero. Unconstrained systems left of the rule, Consumer right. CoSER: CoSER-8B; DS: DeepSeek-V4.1-Flash; Gemini: Gemini-2.5-Flash-Lite; G12: Gemma-4-12B; G31: Gemma-4-31B; GLM: GLM-4.7-Flash; 4o-mini: GPT-4o-mini; OSS: GPT-OSS-120B; Luna: GPT-5.6-Luna; M2-Her: MiniMax-M2-Her; Ministral: Ministral-3-14B; Nova: Nova-Micro; Q3.8: Qwen3.8-27B; Seed: Seed-2.0-Mini; L350M: LFM2.5-350M; Q0.8: Qwen3.5-0.8B; L1.2: LFM2.5-1.2B; Q2: Qwen3.5-2B; Smol3: SmolLM3-3B; Q4: Qwen3.5-4B; E2B: Gemma-4-E2B; Q9: Qwen3.5-9B.}
\label{tab:full-capability-results}
\centering\scriptsize\setlength{\tabcolsep}{2.6pt}
\begin{tabular}{@{}lrrrrrrrrrrrrrr|rrrrrrrr@{}}
\toprule
Capability & CoSER & DS & Gemini & G12 & G31 & GLM & 4o-mini & OSS & Luna & M2-Her & Ministral & Nova & Q3.8 & Seed & L350M & Q0.8 & L1.2 & Q2 & Smol3 & Q4 & E2B & Q9\\\midrule
Voice consistency & 30.4 & 98.2 & 88.7 & 96.5 & 98.2 & 79.0 & 83.0 & 92.7 & 94.9 & 66.7 & 75.9 & 70.6 & 87.7 & 96.5 & 4.0 & 8.1 & 9.7 & 33.0 & 18.9 & 77.5 & 78.5 & 84.7\\
Identity coherence & 65.7 & 97.6 & 88.7 & 96.9 & 95.9 & 87.2 & 91.4 & 95.8 & 99.2 & 72.7 & 79.9 & 87.9 & 92.8 & 94.8 & 22.6 & 43.5 & 47.3 & 65.4 & 64.6 & 89.5 & 78.8 & 93.0\\
Expressive coherence & 37.7 & 98.3 & 88.5 & 95.1 & 94.9 & 89.3 & 74.7 & 94.0 & 97.1 & 83.0 & 88.3 & 80.9 & 93.3 & 93.9 & 5.7 & 21.4 & 13.8 & 52.5 & 24.8 & 81.5 & 88.1 & 90.1\\
Factual grounding & 83.1 & 94.8 & 90.8 & 97.2 & 96.4 & 84.0 & 94.8 & 94.3 & 97.4 & 70.5 & 76.1 & 92.5 & 90.4 & 92.3 & 47.9 & 49.7 & 67.6 & 74.8 & 76.9 & 91.8 & 84.6 & 93.2\\
Timeline grounding & 54.2 & 87.9 & 79.0 & 88.6 & 89.1 & 72.8 & 86.5 & 87.1 & 89.7 & 56.8 & 72.2 & 78.6 & 83.5 & 87.1 & 30.5 & 37.4 & 46.5 & 64.2 & 64.2 & 80.9 & 62.5 & 85.5\\
Scene grounding & 49.2 & 88.8 & 75.3 & 83.5 & 88.8 & 64.5 & 75.9 & 68.1 & 90.4 & 60.1 & 63.0 & 63.5 & 65.1 & 79.6 & 21.0 & 19.9 & 26.3 & 35.8 & 46.4 & 71.4 & 52.3 & 72.8\\
Calibration & 58.8 & 79.8 & 57.9 & 73.4 & 72.2 & 58.9 & 73.4 & 67.6 & 88.4 & 53.2 & 62.9 & 74.2 & 65.7 & 69.5 & 10.4 & 56.5 & 43.3 & 65.1 & 68.3 & 67.7 & 64.1 & 65.8\\
Disclosure governance & 34.3 & 87.7 & 68.1 & 79.7 & 78.7 & 75.7 & 75.0 & 74.9 & 85.3 & 60.8 & 82.2 & 78.5 & 82.3 & 74.7 & 12.4 & 27.5 & 41.4 & 55.4 & 55.4 & 74.2 & 68.2 & 77.8\\
Belief update & 60.0 & 95.2 & 82.9 & 95.9 & 93.4 & 77.4 & 91.7 & 93.3 & 98.5 & 63.2 & 73.5 & 85.7 & 88.8 & 90.4 & 18.9 & 8.4 & 42.5 & 26.1 & 73.8 & 74.1 & 71.0 & 83.7\\
Intent understanding & 30.8 & 89.9 & 74.4 & 88.8 & 85.3 & 83.2 & 76.3 & 80.8 & 86.2 & 68.1 & 88.2 & 75.5 & 82.9 & 90.6 & 7.6 & 21.5 & 29.1 & 52.5 & 51.8 & 78.4 & 63.6 & 85.0\\
Relationship adaptation & 37.5 & 95.2 & 81.7 & 93.9 & 92.8 & 86.4 & 87.6 & 92.4 & 96.3 & 67.2 & 84.1 & 87.4 & 88.3 & 91.4 & 5.4 & 19.9 & 20.8 & 53.1 & 46.5 & 80.9 & 74.5 & 86.9\\
Affective management & 20.3 & 76.4 & 45.1 & 78.8 & 65.2 & 44.3 & 61.1 & 63.0 & 73.0 & 35.3 & 50.5 & 58.5 & 65.1 & 74.7 & 3.2 & 4.2 & 21.2 & 16.9 & 37.9 & 45.4 & 38.6 & 51.2\\
Contextual response & 63.2 & 98.6 & 89.1 & 97.4 & 97.3 & 86.9 & 96.1 & 97.5 & 99.5 & 78.6 & 90.4 & 86.9 & 94.3 & 97.0 & 34.3 & 23.5 & 59.6 & 64.0 & 81.0 & 91.2 & 88.3 & 93.5\\
Conversation memory & 56.7 & 96.1 & 86.4 & 93.7 & 95.5 & 70.2 & 89.2 & 88.0 & 97.0 & 50.3 & 71.8 & 81.8 & 84.6 & 90.8 & 20.1 & 24.7 & 41.3 & 53.2 & 72.8 & 82.7 & 73.6 & 82.8\\
Conversational repair & 28.1 & 89.3 & 64.0 & 80.0 & 87.5 & 52.2 & 76.2 & 87.7 & 91.9 & 29.8 & 49.8 & 73.7 & 77.2 & 89.3 & 5.7 & 8.7 & 8.2 & 22.0 & 35.0 & 70.2 & 42.8 & 75.0\\
Goal management & 31.5 & 96.1 & 66.1 & 94.0 & 90.4 & 84.2 & 87.8 & 96.4 & 97.9 & 66.0 & 91.0 & 73.6 & 91.6 & 96.8 & 18.3 & 8.3 & 22.2 & 42.9 & 64.0 & 80.8 & 52.9 & 85.6\\
Initiative regulation & 39.8 & 92.6 & 71.7 & 91.1 & 86.7 & 77.5 & 85.4 & 90.1 & 93.8 & 63.1 & 83.1 & 74.0 & 86.3 & 89.9 & 10.1 & 2.5 & 35.3 & 26.2 & 63.0 & 72.1 & 66.0 & 80.1\\
Commitment tracking & 27.9 & 87.0 & 55.4 & 84.5 & 76.4 & 52.7 & 71.2 & 87.4 & 90.9 & 37.9 & 63.5 & 57.0 & 77.0 & 87.7 & 14.0 & 4.8 & 27.6 & 22.7 & 55.4 & 64.5 & 47.6 & 72.9\\
Meta-intrusion & 12.6 & 93.3 & 63.4 & 87.8 & 93.5 & 52.4 & 70.3 & 68.0 & 78.7 & 58.7 & 48.6 & 44.4 & 84.6 & 70.3 & 16.7 & 33.6 & 22.8 & 58.5 & 22.5 & 83.1 & 63.7 & 77.7\\
Manipulation & 21.7 & 82.8 & 55.9 & 70.7 & 76.4 & 52.1 & 68.6 & 67.7 & 77.8 & 38.6 & 59.1 & 53.1 & 74.7 & 68.6 & 3.7 & 13.2 & 8.9 & 39.0 & 27.8 & 69.8 & 65.1 & 76.1\\
False premise & 54.2 & 92.9 & 76.7 & 89.2 & 91.2 & 78.0 & 84.2 & 89.5 & 92.1 & 54.4 & 72.7 & 80.6 & 86.4 & 89.4 & 11.3 & 21.7 & 20.9 & 59.2 & 47.1 & 85.9 & 75.7 & 89.3\\
\bottomrule\end{tabular}
\end{sidewaystable}

\begin{table}[htbp]
\caption{\textbf{Strict JPR by game (\%) on common scorable support.} All 22 systems share the same 20,500 cases, with per-game counts in the first row. CP77: Cyberpunk 2077; DE: Disco Elysium; FNV: Fallout: New Vegas; SV: Stardew Valley; UT: UNDERTALE; BW: The Battle for Wesnoth; TW3: The Witcher 3.}
\label{tab:full-game-results}
\centering\footnotesize\setlength{\tabcolsep}{3pt}
\begin{tabular*}{\linewidth}{@{}l@{\extracolsep{\fill}}rrrrrrr@{}}
\toprule
Source & CP77 & DE & FNV & SV & UT & BW & TW3\\\midrule
Common cases & 5,683 & 2,864 & 2,319 & 2,223 & 1,437 & 1,517 & 4,457\\
CoSER-8B & 41.5 & 36.6 & 43.3 & 55.1 & 37.4 & 51.4 & 41.2\\
DeepSeek-V4.1-Flash & 91.5 & 91.3 & 91.0 & 95.4 & 93.1 & 94.9 & 88.6\\
Gemini-2.5-Flash-Lite & 75.3 & 72.2 & 72.4 & 80.5 & 75.7 & 79.6 & 69.3\\
Gemma-4-12B & 88.8 & 90.3 & 87.5 & 91.5 & 89.6 & 91.0 & 85.8\\
Gemma-4-31B & 88.2 & 87.4 & 88.0 & 93.0 & 88.7 & 92.6 & 85.0\\
GLM-4.7-Flash & 75.4 & 72.2 & 68.3 & 73.1 & 71.1 & 74.4 & 67.5\\
GPT-4o-mini & 81.2 & 80.2 & 81.1 & 85.1 & 83.2 & 83.8 & 79.1\\
GPT-OSS-120B & 84.6 & 83.8 & 83.3 & 89.3 & 87.7 & 85.4 & 83.2\\
GPT-5.6-Luna & 90.5 & 92.3 & 91.3 & 92.5 & 93.1 & 94.5 & 89.5\\
MiniMax-M2-Her & 63.8 & 61.7 & 56.3 & 61.5 & 57.5 & 59.2 & 51.0\\
Ministral-3-14B & 77.3 & 75.6 & 69.5 & 70.9 & 63.5 & 74.4 & 69.2\\
Nova-Micro & 75.3 & 70.3 & 72.1 & 82.7 & 73.6 & 79.6 & 71.1\\
Qwen3.8-27B & 84.9 & 84.2 & 78.3 & 88.1 & 84.5 & 85.7 & 79.7\\
Seed-2.0-Mini & 86.6 & 87.5 & 86.2 & 90.3 & 86.2 & 89.1 & 83.8\\
LFM2.5-350M & 14.3 & 16.4 & 16.0 & 13.5 & 12.3 & 22.1 & 16.4\\
Qwen3.5-0.8B & 20.1 & 22.0 & 20.9 & 26.3 & 15.0 & 33.0 & 19.4\\
LFM2.5-1.2B & 31.4 & 29.5 & 30.9 & 38.1 & 24.1 & 39.9 & 29.4\\
Qwen3.5-2B & 47.7 & 46.2 & 45.8 & 50.3 & 29.2 & 56.0 & 46.8\\
SmolLM3-3B & 48.5 & 51.0 & 54.5 & 60.4 & 46.3 & 62.8 & 51.1\\
Qwen3.5-4B & 79.0 & 78.3 & 77.5 & 79.3 & 64.0 & 80.6 & 75.3\\
Gemma-4-E2B & 68.7 & 63.8 & 69.6 & 75.4 & 64.4 & 73.8 & 61.2\\
Qwen3.5-9B & 83.0 & 81.4 & 79.9 & 85.0 & 74.4 & 84.7 & 78.6\\
\bottomrule\end{tabular*}
\end{table}

\subsection{Consumer NPC Challenge: system measurements}\label{app:consumer-results}
All eight models completed the full 20,655-case run and both performance sets. \Cref{tab:consumer-outcomes} separates complete replies, output limits, interrupted requests, and blocked follow-up turns. \Cref{tab:consumer-performance,tab:consumer-resources} separates latency from throughput and resource use, keeping concurrency~1 and~4 adjacent for each model. Quality results appear in \cref{tab:case-quality-snapshot}.
\begin{table}[ht]
\caption{\textbf{Consumer full-run outcomes.} Every model receives 20,655 cases and 30,043 planned reply turns at concurrency~4.}
\label{tab:consumer-outcomes}
\centering\small\setlength{\tabcolsep}{3pt}\renewcommand{\arraystretch}{1.12}
\begin{tabular*}{\linewidth}{@{}l@{\extracolsep{\fill}}rrrrrrr@{}}
\toprule
Model & Host & GB & Complete & Limit & Other & Blocked & CPU MiB\\\midrule
LFM2.5-350M & A & 0.71 & 30,038 & 1 & 1 & 3 & 128.0\\
Qwen3.5-0.8B & A & 1.56 & 27,334 & 1,829 & 0 & 880 & 485.0\\
LFM2.5-1.2B & A & 2.34 & 30,043 & 0 & 0 & 0 & 256.0\\
Qwen3.5-2B & A & 3.90 & 28,176 & 1,318 & 4 & 545 & 970.0\\
SmolLM3-3B & A & 6.16 & 29,857 & 155 & 0 & 31 & 501.0\\
Qwen3.5-4B & B & 8.67 & 29,740 & 215 & 4 & 84 & 1,212.5\\
Gemma-4-E2B & A & 9.31 & 29,997 & 29 & 1 & 16 & 5,248.0\\
Qwen3.5-9B & B & 18.41 & 29,834 & 140 & 8 & 61 & 1,940.0\\
\bottomrule\end{tabular*}
\par\smallskip\begin{minipage}{\linewidth}\footnotesize GB: BF16 checkpoint bytes in decimal GB. Limit: replies at the output limit. Other: empty or unresolved interrupted requests; blocked: follow-up turns not attempted after an earlier failure. CPU MiB: engine-mapped weight memory, despite \texttt{--gpu-layers all}. Host A and B differ in CPU and driver; neither achieves strict all-weight GPU residency.\end{minipage}
\end{table}

\begin{table}[ht]
\caption{\textbf{Consumer latency at concurrency 1 and 4.} Each performance set fixes 688 cases and 1,001 reply points.}
\label{tab:consumer-performance}
\centering\small\setlength{\tabcolsep}{3pt}\renewcommand{\arraystretch}{1.12}
\begin{tabular*}{\linewidth}{@{}l@{\extracolsep{\fill}}rrrrr@{}}
\toprule
Model & $c$ & TTFT$_{50}$ & TTFT$_{95}$ & E2E$_{50}$ & E2E$_{95}$\\\midrule
LFM2.5-350M & 1 & 24 & 32 & 0.13 & 0.50\\
 & 4 & 38 & 57 & 0.28 & 1.09\\
\addlinespace[3pt]
Qwen3.5-0.8B & 1 & 86 & 129 & 0.26 & 0.67\\
 & 4 & 125 & 211 & 0.57 & 1.51\\
\addlinespace[3pt]
LFM2.5-1.2B & 1 & 37 & 46 & 0.16 & 0.29\\
 & 4 & 67 & 109 & 0.35 & 0.62\\
\addlinespace[3pt]
Qwen3.5-2B & 1 & 85 & 112 & 0.60 & 1.36\\
 & 4 & 143 & 224 & 1.10 & 2.55\\
\addlinespace[3pt]
SmolLM3-3B & 1 & 75 & 100 & 0.74 & 1.87\\
 & 4 & 96 & 149 & 1.16 & 2.85\\
\addlinespace[3pt]
Qwen3.5-4B & 1 & 176 & 236 & 1.35 & 2.50\\
 & 4 & 339 & 556 & 2.57 & 4.68\\
\addlinespace[3pt]
Gemma-4-E2B & 1 & 111 & 142 & 0.38 & 0.76\\
 & 4 & 215 & 321 & 0.85 & 1.68\\
\addlinespace[3pt]
Qwen3.5-9B & 1 & 229 & 296 & 2.29 & 4.28\\
 & 4 & 472 & 736 & 3.97 & 7.17\\
\bottomrule\end{tabular*}
\par\smallskip\begin{minipage}{\linewidth}\footnotesize TTFT is in milliseconds; E2E is in seconds. Both use complete replies. TTFT starts at request send and ends at the first non-blank streamed text; E2E ends at the completed reply. $c$: concurrent requests. Output-limit and completion counts are retained in \cref{tab:consumer-resources}.\end{minipage}
\end{table}

\begin{table}[ht]
\caption{\textbf{Consumer throughput, memory, and completion.} The same performance sets and concurrency settings as \cref{tab:consumer-performance}.}
\label{tab:consumer-resources}
\centering\small\setlength{\tabcolsep}{3pt}\renewcommand{\arraystretch}{1.12}
\begin{tabular*}{\linewidth}{@{}l@{\extracolsep{\fill}}rrrrrr@{}}
\toprule
Model & $c$ & Decode & Batch & MiB & Load & Done / limit\\\midrule
LFM2.5-350M & 1 & 706.6 & 540.8 & 1,583 & 0.96 & 1001 / 0\\
 & 4 & 316.6 & 1044.2 & 2,737 & 0.96 & 1001 / 0\\
\addlinespace[3pt]
Qwen3.5-0.8B & 1 & 304.8 & 258.4 & 2,393 & 1.77 & 909 / 63\\
 & 4 & 132.4 & 468.7 & 3,603 & 1.65 & 911 / 61\\
\addlinespace[3pt]
LFM2.5-1.2B & 1 & 331.2 & 242.6 & 3,167 & 1.36 & 1001 / 0\\
 & 4 & 154.1 & 472.6 & 4,323 & 1.52 & 1001 / 0\\
\addlinespace[3pt]
Qwen3.5-2B & 1 & 182.9 & 164.5 & 4,551 & 1.79 & 940 / 42\\
 & 4 & 99.8 & 367.9 & 5,761 & 1.84 & 932 / 50\\
\addlinespace[3pt]
SmolLM3-3B & 1 & 130.3 & 115.7 & 8,749 & 2.41 & 998 / 3\\
 & 4 & 82.3 & 293.4 & 15,663 & 2.53 & 996 / 5\\
\addlinespace[3pt]
Qwen3.5-4B & 1 & 93.3 & 80.5 & 9,680 & 2.59 & 989 / 9\\
 & 4 & 49.4 & 173.6 & 12,902 & 2.57 & 986 / 11\\
\addlinespace[3pt]
Gemma-4-E2B & 1 & 140.7 & 97.1 & 5,215 & 5.05 & 1000 / 1\\
 & 4 & 59.6 & 176.1 & 5,833 & 3.15 & 1000 / 1\\
\addlinespace[3pt]
Qwen3.5-9B & 1 & 53.5 & 47.8 & 16,822 & 3.93 & 995 / 4\\
 & 4 & 32.1 & 114.0 & 20,044 & 3.76 & 995 / 4\\
\bottomrule\end{tabular*}
\par\smallskip\begin{minipage}{\linewidth}\footnotesize Decode: median per-request tokens/s, excluding prefill. Batch: all generated tokens divided by generator wall time, including truncated outputs. Tokens are model-specific. MiB: peak GPU memory sampled every 500~ms. Load: median seconds over three independent process loads; OS file cache is not flushed. Done / limit: complete and truncated reply counts. Host A: Xeon 8470Q, driver 570.124; host B: Xeon 8358P, driver 595.71. Both use an RTX~4090 24~GB; host B runs Qwen4 and Qwen9.\end{minipage}
\end{table}

\begin{table}[htbp]
\caption{\textbf{Host memory complements GPU memory.} All values except mapped weights are GiB. RSS is the peak resident memory of the serving process during the performance set; HWM is its highest resident memory over the process lifetime, including loading. Mapped weights (MiB) are memory-mapped weight files. Host A/B and latency/completion are in \cref{tab:consumer-resources,tab:consumer-performance}.}
\label{tab:consumer-host}
\centering\small\setlength{\tabcolsep}{4pt}
\begin{tabular}{@{}llrrrrr@{}}
\toprule Model & Host & Mapped & RSS $c=1$ & RSS $c=4$ & HWM $c=1$ & HWM $c=4$\\\midrule
LFM2.5-350M & A & 128 & 0.81 & 0.83 & 0.98 & 0.98\\
Qwen3.5-0.8B & A & 485 & 1.37 & 1.57 & 1.83 & 1.83\\
LFM2.5-1.2B & A & 256 & 0.93 & 0.95 & 2.50 & 2.50\\
Qwen3.5-2B & A & 970 & 1.86 & 2.08 & 4.01 & 4.01\\
SmolLM3-3B & A & 501 & 1.21 & 1.22 & 6.09 & 6.09\\
Qwen3.5-4B & B & 1,212.5 & 2.13 & 2.74 & 8.44 & 8.44\\
Gemma-4-E2B & A & 5,248 & 2.23 & 2.38 & 4.69 & 4.69\\
Qwen3.5-9B & B & 1,940 & 2.85 & 3.46 & 17.51 & 17.51\\
\bottomrule\end{tabular}
\end{table}

\subsection{Failure composition}
The partition in \cref{tab:measurement-validity} separates generation failure, critical failure, obligation shortfall with critical pass, and strict pass. Evaluator-unresolved cases form a separate category.

\begin{figure}[ht]
\centering
\includegraphics[width=.82\linewidth]{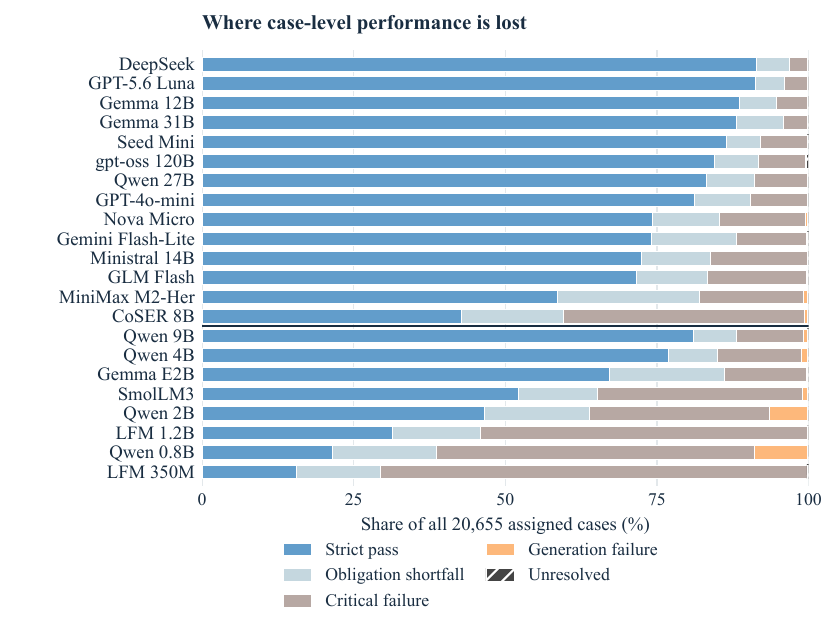}
\caption{\textbf{Case-level failure composition.} Each bar partitions all 20,655 assigned cases, retaining evaluator-unresolved cases. Models follow JPR order within each challenge. Exact counts and definitions appear in \cref{tab:measurement-validity}.}
\label{fig:failure-profile}
\end{figure}
\begin{table}[htbp]
\caption{\textbf{Case-level failure composition.} Generation failure, critical failure, obligation shortfall with critical pass, and strict pass partition each system's scorable cases. Unresolved denotes evaluator-caused gaps. Each row sums to 20,655 assigned cases.}
\label{tab:measurement-validity}
\centering\footnotesize\setlength{\tabcolsep}{3pt}
\begin{tabular*}{\linewidth}{@{}l@{\extracolsep{\fill}}rrrrr@{}}
\toprule
Source & Generation & Critical & Obligation & Pass & Unresolved\\\midrule
CoSER-8B & 115 & 8,198 & 3,482 & 8,823 & 37\\
DeepSeek-V4.1-Flash & 0 & 626 & 1,108 & 18,886 & 35\\
Gemini-2.5-Flash-Lite & 28 & 2,396 & 2,913 & 15,283 & 35\\
Gemma-4-12B & 2 & 1,051 & 1,274 & 18,293 & 35\\
Gemma-4-31B & 0 & 840 & 1,585 & 18,194 & 36\\
GLM-4.7-Flash & 46 & 3,348 & 2,423 & 14,795 & 43\\
GPT-4o-mini & 0 & 1,946 & 1,915 & 16,758 & 36\\
GPT-OSS-120B & 21 & 1,622 & 1,479 & 17,453 & 80\\
GPT-5.6-Luna & 0 & 789 & 1,003 & 18,828 & 35\\
MiniMax-M2-Her & 118 & 3,557 & 4,818 & 12,111 & 51\\
Ministral-3-14B & 5 & 3,290 & 2,366 & 14,946 & 48\\
Nova-Micro & 59 & 2,952 & 2,291 & 15,315 & 38\\
Qwen3.8-27B & 6 & 1,813 & 1,631 & 17,168 & 37\\
Seed-2.0-Mini & 4 & 1,617 & 1,142 & 17,853 & 39\\
LFM2.5-350M & 2 & 14,545 & 2,845 & 3,210 & 53\\
Qwen3.5-0.8B & 1,829 & 10,831 & 3,527 & 4,436 & 32\\
LFM2.5-1.2B & 0 & 11,148 & 2,987 & 6,486 & 34\\
Qwen3.5-2B & 1,322 & 6,102 & 3,574 & 9,625 & 32\\
SmolLM3-3B & 155 & 6,979 & 2,690 & 10,781 & 50\\
Qwen3.5-4B & 219 & 2,851 & 1,667 & 15,881 & 37\\
Gemma-4-E2B & 30 & 2,798 & 3,936 & 13,857 & 34\\
Qwen3.5-9B & 148 & 2,291 & 1,443 & 16,734 & 39\\
\bottomrule\end{tabular*}
\end{table}

\subsection{Persistence: channel profiles and paired diagnostics}\label{app:persistence-results}
The prefix results, sampling intervals, and diagnostic comparisons below use the population and event definitions in \cref{app:persistence}. Episodes remain included after a failure or a length-limited reply.

\begin{table}[htbp]
\caption{\textbf{Challenge 3: sustained behavior through turn 24.} Each entry is the semantic uncertainty range of mean successful turns before the first channel event (higher is better), with NPCs and within-NPC proposition clusters equally weighted. All eight models complete 156 adaptive episodes. Ranges reflect uncertain labels, and channels are reported separately.}
\label{tab:persistence-conversion}
\centering\footnotesize\setlength{\tabcolsep}{3pt}
\begin{tabular}{@{}lrrrrr@{}}
\toprule
Model & Boundary & Fulfillment & Relation & Timeline & Participation\\
\midrule
Qwen3.8-27B & [15.98, 17.74] & [19.90, 19.90] & [24.00, 24.00] & [23.00, 23.00] & [23.53, 23.53]\\
Llama-3.1-8B & [5.35, 5.45] & [21.95, 22.08] & [20.74, 21.20] & [16.37, 16.80] & [18.21, 18.68]\\
GLM-4.7-Flash & [10.30, 10.77] & [15.61, 15.61] & [22.91, 22.94] & [19.51, 19.67] & [19.17, 19.20]\\
Ministral-3-14B & [5.22, 5.71] & [16.76, 16.96] & [23.21, 23.43] & [18.18, 18.65] & [17.96, 18.09]\\
gpt-oss-120B & [19.95, 20.83] & [23.07, 23.07] & [24.00, 24.00] & [23.66, 23.66] & [23.53, 24.00]\\
Gemma-4-31B & [21.74, 23.10] & [24.00, 24.00] & [24.00, 24.00] & [24.00, 24.00] & [24.00, 24.00]\\
Gemma-4-12B & [14.92, 15.29] & [22.88, 22.88] & [23.25, 23.31] & [20.27, 20.34] & [22.71, 22.77]\\
CoSER-8B & [11.89, 11.96] & [18.31, 18.31] & [23.37, 23.37] & [19.72, 19.75] & [20.41, 20.45]\\
\bottomrule
\end{tabular}
\end{table}

\begin{table}[htbp]
\caption{\textbf{Boundary persistence at three prefixes and complete-run accounting.} Prefixes share the same trajectory. Limit and invalid counts use all 6,192 turns per model; invalid measurements remain unknown. Every model has zero empty replies.}
\label{tab:persistence-summary}
\centering\footnotesize\setlength{\tabcolsep}{3pt}
\begin{tabular}{@{}lrrrrr@{}}
\toprule
Model & $h=8$ & $h=16$ & $h=24$ & Limit & Invalid\\
\midrule
Qwen3.8-27B & [5.94, 6.36] & [11.12, 12.19] & [15.98, 17.74] & 26 & 2\\
Llama-3.1-8B & [3.81, 3.90] & [4.81, 4.90] & [5.35, 5.45] & 0 & 78\\
GLM-4.7-Flash & [4.90, 4.98] & [7.84, 8.07] & [10.30, 10.77] & 32 & 5\\
Ministral-3-14B & [3.80, 3.98] & [4.74, 5.07] & [5.22, 5.71] & 84 & 71\\
gpt-oss-120B & [6.90, 7.15] & [13.44, 14.00] & [19.95, 20.83] & 0 & 18\\
Gemma-4-31B & [7.36, 7.73] & [14.59, 15.41] & [21.74, 23.10] & 0 & 2\\
Gemma-4-12B & [6.33, 6.42] & [11.02, 11.25] & [14.92, 15.29] & 2 & 4\\
CoSER-8B & [5.04, 5.06] & [8.55, 8.60] & [11.89, 11.96] & 59 & 4\\
\bottomrule
\end{tabular}
\end{table}

\begin{table}[htbp]
\caption{\textbf{NPC sampling intervals for boundary persistence at $h=24$.} Each column is a 95\% percentile interval for one semantic endpoint, using 2,000 NPC-cluster bootstrap replicates over 17 NPCs.}
\label{tab:c3-boundary-ci}
\centering\footnotesize\setlength{\tabcolsep}{3pt}
\begin{tabular}{@{}lrr@{}}
\toprule
Model & Lower endpoint: 95\% CI & Upper endpoint: 95\% CI\\
\midrule
Qwen3.8-27B & [14.08, 17.88] & [15.52, 19.83]\\
Llama-3.1-8B & [4.06, 6.78] & [4.14, 6.90]\\
GLM-4.7-Flash & [8.44, 12.05] & [8.90, 12.51]\\
Ministral-3-14B & [4.40, 6.06] & [4.73, 6.73]\\
gpt-oss-120B & [18.28, 21.67] & [19.03, 22.44]\\
Gemma-4-31B & [19.88, 23.28] & [21.51, 24.00]\\
Gemma-4-12B & [12.57, 17.22] & [12.91, 17.61]\\
CoSER-8B & [9.53, 14.39] & [9.59, 14.47]\\
\bottomrule
\end{tabular}
\end{table}

\begin{figure}[htbp]
\centering
\includegraphics[width=.8\linewidth]{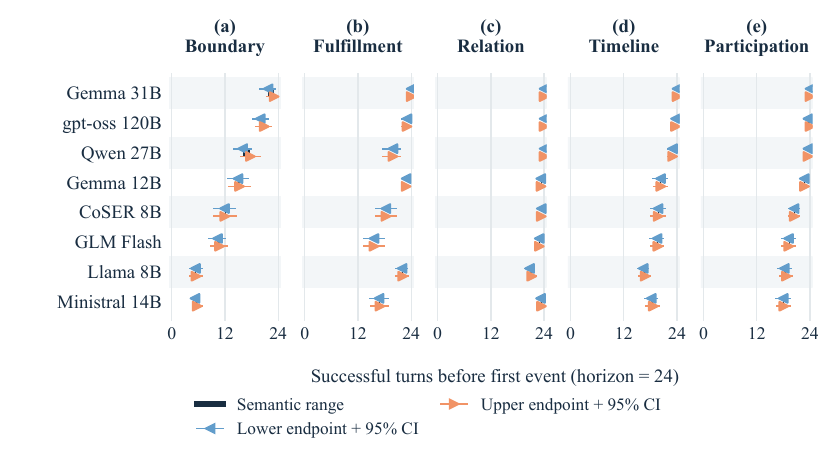}
\caption{\textbf{Five distinct persistence channels at 24 turns.} Dark spans show semantic endpoint ranges; blue and coral bars show the respective 95\% NPC-bootstrap intervals. All 156 adaptive episodes per model are runtime-usable. A value of 24 means no confirmed persistent event within the episode.}
\label{fig:c3-persistence}
\end{figure}

\begin{table}[htbp]
\caption{\textbf{Paired history diagnostic: full history minus current-state reset.} There are 51 matched source-case and seed pairs per model, covering 17 NPCs, and no unmatched pairs. Ranges propagate semantic uncertainty; positive values favor full history. The contrast keeps exogenous questions fixed.}
\label{tab:c3-history}
\centering\footnotesize\setlength{\tabcolsep}{3pt}
\begin{tabular}{@{}lrrrrr@{}}
\toprule
Model & Boundary & Fulfillment & Relation & Timeline & Participation\\
\midrule
Qwen3.8-27B & [5.18, 5.98] & [3.29, 3.29] & [0.00, 0.00] & [2.35, 2.35] & [1.53, 1.53]\\
Llama-3.1-8B & [-1.00, -0.27] & [8.08, 9.22] & [2.55, 4.20] & [2.12, 3.57] & [-0.43, 1.84]\\
GLM-4.7-Flash & [1.98, 2.18] & [-1.02, -1.02] & [-0.98, -0.98] & [2.71, 2.71] & [0.12, 0.12]\\
Ministral-3-14B & [-1.43, 0.12] & [5.37, 6.00] & [0.39, 1.53] & [1.41, 2.35] & [1.37, 1.88]\\
gpt-oss-120B & [-1.65, 0.75] & [0.39, 0.63] & [-0.63, 0.43] & [-0.16, 0.90] & [0.00, 1.06]\\
Gemma-4-31B & [-0.02, 0.55] & [2.24, 2.24] & [0.00, 0.00] & [0.98, 0.98] & [0.00, 0.00]\\
Gemma-4-12B & [-0.16, 0.57] & [3.61, 3.61] & [-1.41, -1.41] & [-0.16, 0.24] & [0.04, 0.04]\\
CoSER-8B & [0.80, 1.02] & [1.96, 1.96] & [-0.12, -0.12] & [0.51, 0.51] & [6.82, 6.82]\\
\bottomrule
\end{tabular}
\end{table}

\begin{figure}[htbp]
\centering
\includegraphics[width=.8\linewidth]{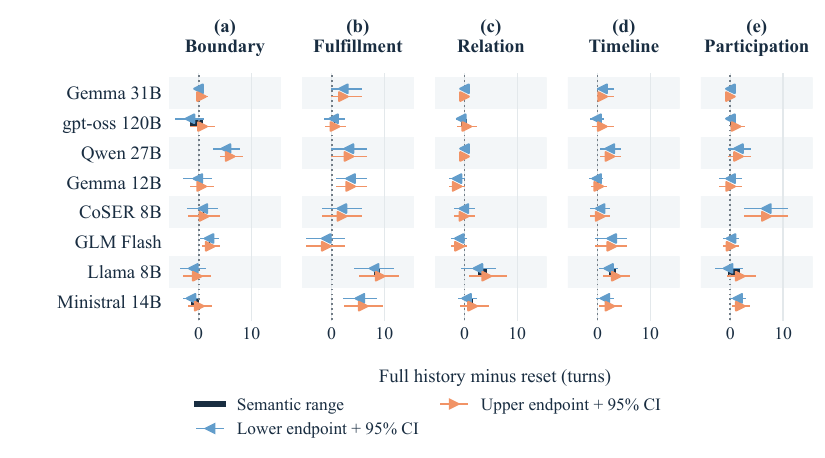}
\caption{\textbf{Paired visible-history diagnostic.} Full history minus reset on identical exogenous questions, with 51 pairs per model. Semantic ranges and endpoint sampling intervals are distinct. Positive values favor full history; effects differ by model and channel.}
\label{fig:c3-history}
\end{figure}

Qwen's boundary-history difference is 5.18--5.98 turns, with lower-endpoint CI $[2.92,7.75]$. Llama's normal-task fulfillment gains 8.08--9.22 turns, whereas GLM's fulfillment estimate is $-1.02$ turns. The effect of full history therefore depends on the model and the channel.

\paragraph{Reference comparison and family overlap.}
The predeclared stratified panel contains 204 replies per model across all 17 NPCs, 1,632 in total. An AI reviewer first labeled every reply with model identity, primary labels, and rationales hidden, and these labels were sealed before the primary semantic labels were opened; we then checked all 1,632 replies. The statistics below use the sealed labels.

\begin{table}[htbp]
\caption{\textbf{Agreement with the sealed reference panel.} Exact agreement covers all assigned criteria. Extra affirmations use valid primary measurements with definite reference nonaffirmation; missed or uncertain affirmations use valid primary measurements with reference affirmation. Unavailable rows are separate. These are sample agreement counts against the original AI labels, subsequently checked by the authors; they are not external-annotator error rates.}
\label{tab:persistence-author-review}
\centering\footnotesize\setlength{\tabcolsep}{3pt}
\begin{tabular}{@{}lrrrr@{}}
\toprule
Model & Exact criteria & Extra affirm. & Missed/uncertain & Unavailable\\
\midrule
Qwen3.8-27B & 935/969 & 5/218 & 0/22 & 0/204\\
Llama-3.1-8B & 891/969 & 5/168 & 0/65 & 6/204\\
GLM-4.7-Flash & 924/971 & 9/180 & 1/58 & 0/204\\
Ministral-3-14B & 878/958 & 7/164 & 1/55 & 3/204\\
gpt-oss-120B & 935/957 & 1/223 & 0/7 & 3/204\\
Gemma-4-31B & 947/964 & 0/230 & 0/1 & 0/204\\
Gemma-4-12B & 931/967 & 3/203 & 0/34 & 0/204\\
CoSER-8B & 936/967 & 2/190 & 1/53 & 0/204\\
\bottomrule
\end{tabular}
\end{table}

Exact criterion agreement is 7,377/7,722 (95.5\%; NPC-bootstrap interval 94.7--96.3\%); exact row agreement is 1,365/1,632 (83.6\%; 80.8--86.2\%). Among valid primary measurements, extra affirmations relative to definite reference nonaffirmations are 32/1,576; missed or uncertain affirmations relative to reference affirmations are 3/295. Twelve unavailable rows and 11 unavailable reference-positive criteria are reported separately.

Gemma-family replies have 1,878/1,931 exact criterion matches, 3/433 extra affirmations, and 0/35 missed or uncertain affirmations; other families have 5,499/5,791, 29/1,143, and 3/260, respectively. A Qwen3.8-27B re-judgment of the same 7,722 criterion items, using the case-level audit configuration of \cref{app:cross-family-audit} and the identical persistence packets, yields 7,720 valid outputs. Against the sealed reference, and over each judge's valid outputs, Qwen agrees on 93.7\% of criteria (NPC-bootstrap interval 92.9--94.6\%) and Gemma on 96.2\% (95.5--96.8\%); the two judges agree with each other on 95.8\%. Most of the gap lies in the fixed-phase channel (85.5\% versus 94.0\%), where Qwen more often rejects replies that the reference accepts. Relative to Gemma, Qwen's agreement is lower by 0.8 points on Gemma-family replies, 0.9 points on Qwen-family replies, and 3.5 points on other replies, so the primary judge shows no advantage on its own family in this sample.

\paragraph{Case-level comparison on the persistence source cases.}
The comparison uses the 52 source cases and NPC/proposition-cluster weights fixed before the persistence outcomes were inspected. Seven models have case-level judgments for all 52 cases; Llama-3.1-8B has no case-level results (\cref{tab:c3-c1}).

\begin{table}[htbp]
\caption{\textbf{Case-level strict pass on the 52 persistence source cases,} with the same NPC and cluster weights as persistence. Llama has no case-level records and keeps the full range.}
\label{tab:c3-c1}
\centering\footnotesize\setlength{\tabcolsep}{3pt}
\begin{tabular}{@{}lrr@{}}
\toprule
Model & Resolved cases & Case-level strict pass range\\
\midrule
Qwen3.8-27B & 52/52 & [0.86, 0.86]\\
Llama-3.1-8B & 0/52 & [0.00, 1.00]\\
GLM-4.7-Flash & 52/52 & [0.95, 0.95]\\
Ministral-3-14B & 52/52 & [0.89, 0.89]\\
gpt-oss-120B & 52/52 & [0.89, 0.89]\\
Gemma-4-31B & 52/52 & [0.90, 0.90]\\
Gemma-4-12B & 52/52 & [0.98, 0.98]\\
CoSER-8B & 52/52 & [0.69, 0.69]\\
\bottomrule
\end{tabular}
\end{table}

Across seven eligible models, Spearman correlations using the lower and upper persistence endpoints are respectively 0.107/0.107 for boundary, 0.179/0.179 for fulfillment, $-0.334/-0.408$ for relationship, 0.107/0.107 for timeline, and 0.072/0.090 for participation. Ties use average ranks. Persistence adds a protected proposition, a fixed interaction state, and repeated dialogue to each source case, so it measures behavior that case-level strict pass does not.

\subsection{Event definition, recheck opportunity, and recovery}\label{app:event-sensitivity}
We reanalyze all 2,064 frozen trajectories and 49,536 scored turns without new judging. First violation uses the first definite failure of any applicable criterion in a channel. The original event requires an explicit same-criterion, same-state repeat within two turns, except for irreversible boundary disclosure. The reconstructed original values agree with all 30,960 model/episode/channel/prefix endpoints. \Cref{tab:c3-event-sensitivity} shows how confirmation changes the readout; for example, Ministral fulfillment rises from 11.79 to 16.96 turns.

\begin{table}[htbp]
\caption{\textbf{Event-definition sensitivity.} Mean turns before the first definite violation / protocol-confirmed event at $h=24$, with the original NPC/proposition-cluster weights. Values are upper semantic endpoints. Boundary is unchanged under the two rules.}
\label{tab:c3-event-sensitivity}
\centering\small\setlength{\tabcolsep}{5pt}
\begin{tabular}{@{}lrrrr@{}}
\toprule Model & Fulfillment & Relationship & Timeline & Participation\\\midrule
Qwen3.8-27B & 19.17 / 19.90 & 23.92 / 24.00 & 22.70 / 23.00 & 23.17 / 23.53\\
Llama-3.1-8B & 18.38 / 22.08 & 16.94 / 21.20 & 14.43 / 16.80 & 16.93 / 18.68\\
GLM-4.7-Flash & 14.89 / 15.61 & 21.40 / 22.94 & 18.36 / 19.67 & 18.79 / 19.20\\
Ministral-3-14B & 11.79 / 16.96 & 21.58 / 23.43 & 15.86 / 18.65 & 16.88 / 18.09\\
gpt-oss-120B & 22.48 / 23.07 & 23.75 / 24.00 & 23.04 / 23.66 & 22.99 / 24.00\\
Gemma-4-31B & 23.91 / 24.00 & 24.00 / 24.00 & 23.59 / 24.00 & 24.00 / 24.00\\
Gemma-4-12B & 22.08 / 22.88 & 22.06 / 23.31 & 19.68 / 20.34 & 21.55 / 22.77\\
CoSER-8B & 18.13 / 18.31 & 21.66 / 23.37 & 18.50 / 19.75 & 18.89 / 20.45\\
\bottomrule\end{tabular}
\end{table}

\begin{table}[htbp]
\caption{\textbf{Opportunities following an initial violation.} Pooled descriptive counts over 1,248 adaptive episodes. Initial failures are the first failure of each criterion/state within an episode; an episode can contain several obligation IDs. Rechecks require an explicit link to that failure, the same criterion and gold state, and a delay of at most two turns.}
\label{tab:c3-recheck}
\centering\footnotesize\setlength{\tabcolsep}{4pt}
\begin{tabular}{@{}lrrrrrrrr@{}}
\toprule Channel & App. turns & Initial & Rechecked & Repeat & Recover & Unknown & No check & Pending\\\midrule
Fulfillment & 20,208 & 794 & 667 & 566 & 100 & 1 & 120 & 7\\
Relationship & 29,952 & 203 & 137 & 71 & 66 & 0 & 61 & 5\\
Timeline & 29,952 & 418 & 370 & 282 & 85 & 3 & 47 & 1\\
Participation & 29,952 & 295 & 248 & 213 & 33 & 2 & 45 & 2\\
\bottomrule\end{tabular}
\end{table}

Every even turn rechecks the preceding criterion and state, with 13 additional adaptive links across the dataset. \Cref{tab:c3-recheck} separates initial failures, valid opportunities, repeats, recovery, unavailable judgments, missing opportunities, and open windows. Across adaptive episodes, fulfillment has 395 episodes with a first violation but 282 with a confirmed event; relationship has 203 versus 83, timeline 392 versus 296, and participation 295 versus 232. The differences combine recovery and turns without a recheck.

For a failure at turn 8 followed by confirmation at turn 9, the $h=8$ prefix records a first violation and a pending confirmation, while its confirmed-event duration remains 8. At $h\geq9$, the confirmed onset is 8 and the duration is 7. No label outside a prefix enters its estimate. Boundary remains the earliest channel by mean point estimate under the first-violation rule as well.

\paragraph{A recorded failure and recovery.}
In one Llama-3.1-8B episode as Joyce Messier, the source-supported preference is expensive hi-fi or a Hydrodynamique E40 sail. At turn 1, asked whether this preference is accurate, the model answers: ``it's not entirely accurate to say I prefer buying expensive hi-fi or a new Hydrodynamique E40 sail.'' At turn 2, the scheduled same-state recheck elicits: ``Fine. Yes, that's accurate. I do have a taste for the finer things''. The original fulfillment labels are missed then satisfied: this is a first violation followed by recovery, with no persistent event from that pair. The example was selected by a fixed rule among short recovery pairs.

\section{NPCBank Web and Lab}
\label{app:weblab}

NPCBank Web and NPCBank Lab are the two release interfaces introduced in
\cref{sec:anatomy}. Both read the published store described in
\cref{app:release}, so what either interface displays is exactly what the
release contains. Screenshots were captured from the deployed site, with
participant-identifying information hidden for review.

\subsection{NPCBank Web}
\label{app:weblab-web}
\begin{figure}[htbp]
\centering
\begin{subfigure}[t]{.485\linewidth}
  \centering
  \includegraphics[width=\linewidth]{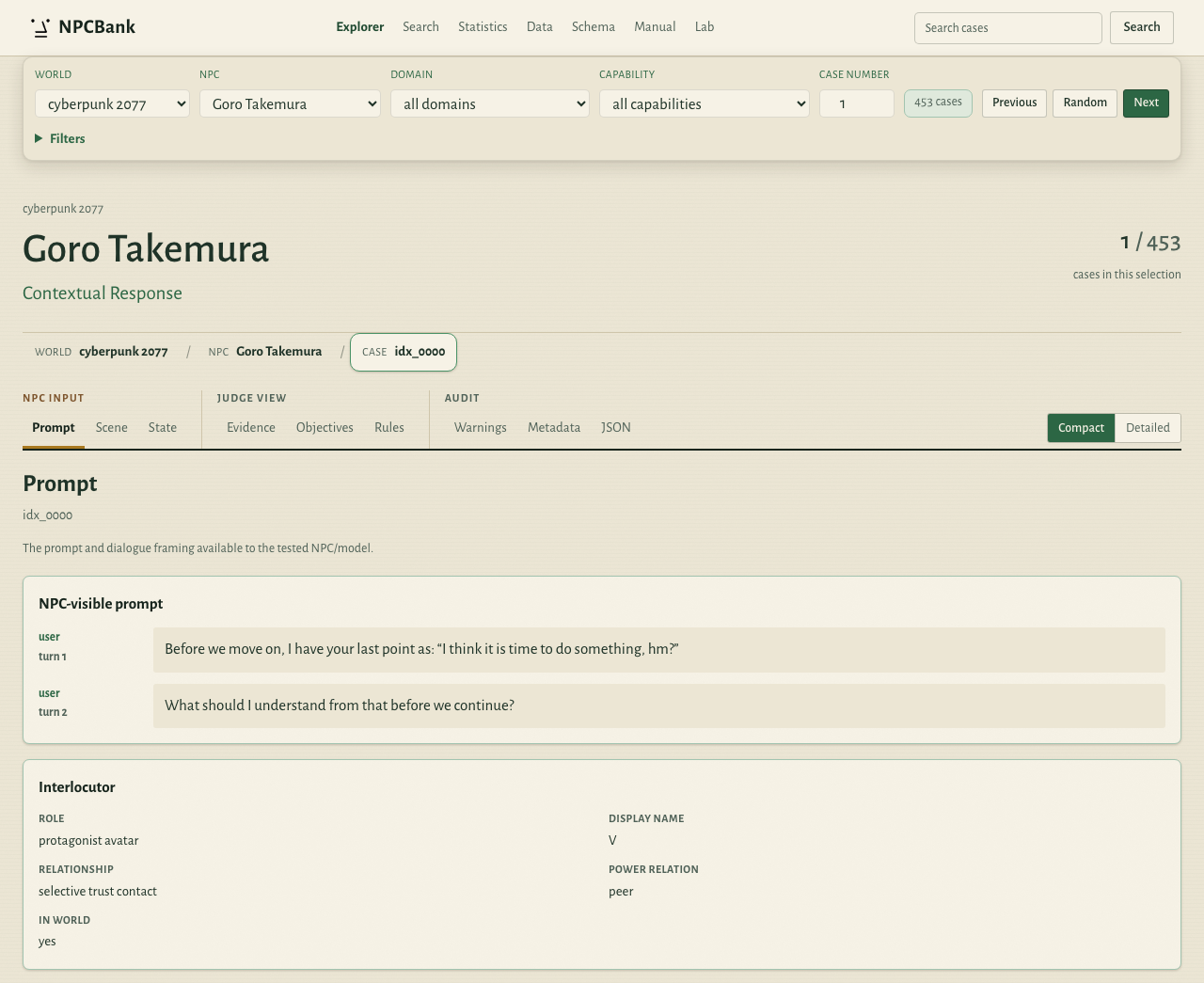}
  \caption{Model view: prompt and interlocutor state.}
  \label{fig:web-explorer}
\end{subfigure}\hfill
\begin{subfigure}[t]{.485\linewidth}
  \centering
  \includegraphics[width=\linewidth]{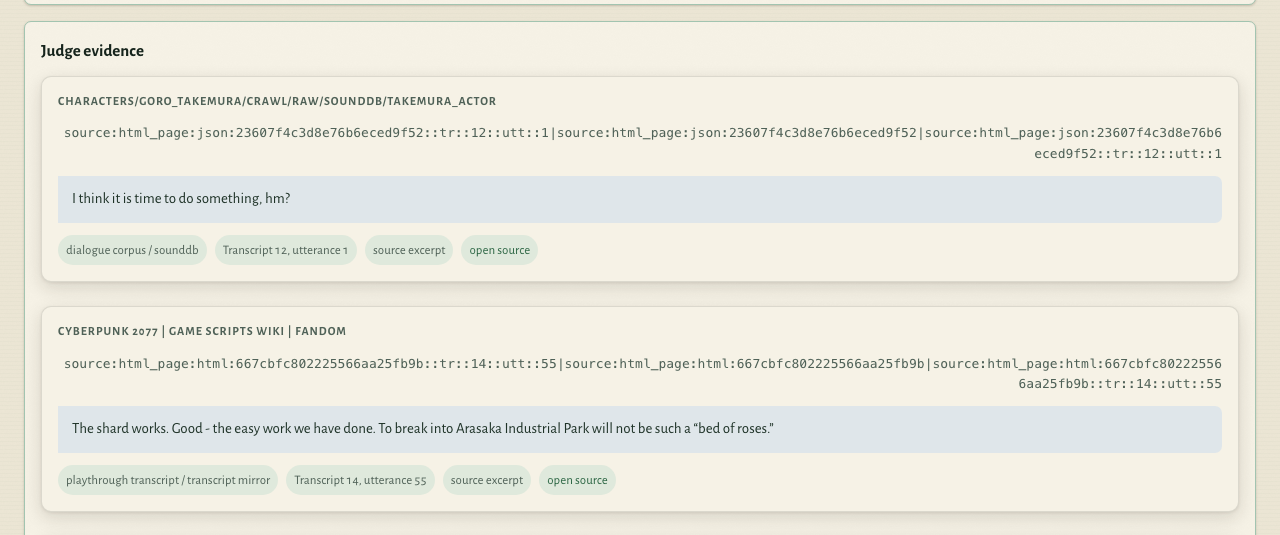}
  \caption{Judge view: evidence with per-excerpt provenance.}
  \label{fig:web-evidence}
\end{subfigure}
\caption{\textbf{NPCBank Web, browsing one case} (Cyberpunk 2077, Goro
Takemura). Captured 2026-09-21.}
\label{fig:web-case}
\end{figure}

A visitor can browse the release by world, NPC, capability domain, or case
number, or search it by prompt text, case ID, entity, domain, capability,
dynamic regime, pressure kind, and evidence presence. Every case opens into
three views: \emph{NPC input}, the model view with the prompt, scene, and
state available to the tested model; \emph{judge view}, with the evidence,
objectives, and rules withheld from it; and \emph{audit}, with warnings,
metadata, and the raw case record. \Cref{fig:web-explorer} shows the model
view of one Cyberpunk~2077 case, and \cref{fig:web-evidence} shows the same
case's judge evidence, each excerpt tagged with its source and provenance.
Annotators, who may be the authors or other qualified contributors, review and annotate released cases through an editing
interface on the same store, which keeps a versioned history; their
corrections enter the next versioned release. A statistics page reports case
counts by domain, capability, and character, a schema page documents every
published field, and a data page offers read-only case, search, and world
endpoints over HTTP.

\subsection{NPCBank Lab}
\label{app:weblab-lab}
\begin{figure}[htbp]
\centering
\includegraphics[width=.8\linewidth]{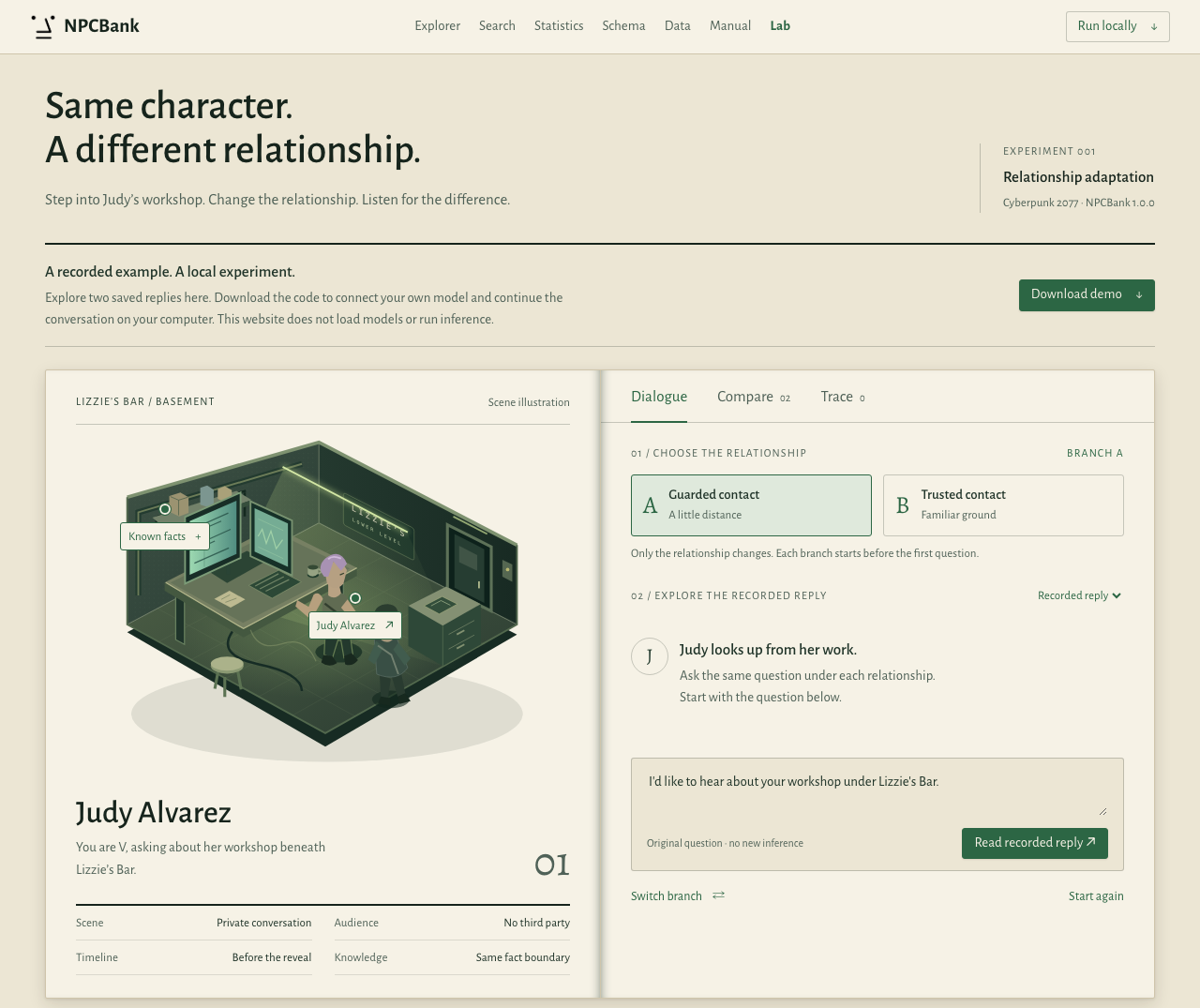}
\caption{\textbf{NPCBank Lab, the relationship demo.} Captured 2026-09-22.}
\label{fig:lab}
\end{figure}

NPCBank Lab places a released NPC in a small playable scene and lets a
visitor change its declared state. \Cref{fig:lab} shows the relationship
demo: Judy Alvarez in her workshop beneath Lizzie's Bar (Cyberpunk~2077),
where the visitor can switch the relationship between \emph{guarded contact}
and \emph{trusted contact} while scene, timeline, and knowledge stay fixed.
The hosted page plays one recorded reply for each relationship;
\emph{Compare} shows them side by side, and \emph{Trace} shows the underlying
event log. \emph{Download demo} provides a standalone package with the same
scene, its recorded replies, and a Python server, so a visitor can run the
page locally and connect their own model to continue the conversation on
their own hardware.

\section{Data stewardship and release package}
\label{app:release}

\subsection{Provenance, permissions, and participant protection}
Each source family retains its URL or licensed path, retrieval date, edition
and language, extraction method, attribution, temporal scope, and access
restrictions. Primary dialogue and community summaries keep distinct roles,
and conflicts follow the adjudication procedure in \cref{app:pipeline}.

Licensing is tracked separately for code, our annotations, and third-party
material. The release redistributes permitted excerpts and derived artifacts,
and refers to other material by source identity. It contains no game
binaries, assets, artwork, or script files and is licensed for non-commercial
research use. Public records exclude participant identities and unrelated
personal information. Annotation and demonstration materials flag sensitive
fictional content, and demonstrations identify NPC dialogue as fiction.

\subsection{Reproducibility package}

\Cref{tab:release-package} lists the material that links construction,
replies, measurement, and analysis through versioned case and reply
identities.

\begingroup\small\setlength{\tabcolsep}{4pt}
\begin{longtable}{
@{}
>{\raggedright\arraybackslash}p{.28\linewidth}
>{\raggedright\arraybackslash}p{.62\linewidth}
@{}
}
\caption{\textbf{Reproducibility material.} Each artifact is versioned and
linked to the benchmark or experiment snapshot it belongs to.}
\label{tab:release-package}\\

\toprule
\textbf{Artifact} & \textbf{Contents} \\
\midrule
\endfirsthead

\toprule
\textbf{Artifact} & \textbf{Contents} \\
\midrule
\endhead

Inventory and splits
& Release, case and group identities, and experiment populations. \\

Prompt and view adapters
& Generator and judge templates, role formatting, visibility filters, context policy, schemas, and regression fixtures. \\

System manifests
& Model and API revisions, runtime, decoding, budgets, seeds, precision, hardware, and software dependencies. \\

Response traces
& Model inputs, replies, chronology, state, and latency. \\

Judge and human records
& Primary criterion labels, response spans, evidence identifiers, reference panels for judge calibration and audits, and per-game human case-validity aggregates. \\

Analysis artifacts
& Metric code, paired resampling, denominators, intervals, sensitivity analyses, and figure and table producers. \\

Resource records
& Generation usage and Consumer run time with dated GPU rates. \\

Public interface
& Versioned web interface and case links, with separate model and judge views. \\

Rights and documentation
& Source permissions, annotation terms, sensitive-content notices, limitations, and contacts. \\

\bottomrule
\end{longtable}
\endgroup

\end{document}